\documentclass[conference]{IEEEtran}

\usepackage{graphicx}
\usepackage{hyperref}
\hypersetup{hidelinks}
\usepackage{url}
\usepackage{amsmath}
\usepackage{amssymb}
\usepackage{booktabs}
\usepackage{placeins}
\usepackage[numbers,sort&compress]{natbib}
\usepackage{comment}
\newtheorem{lemma}{Lemma}
\newtheorem{proposition}{Proposition}
\newtheorem{corollary}{Corollary}
\newtheorem{assumption}{Assumption}

\makeatletter
\newcommand{\Res}[1]{%
  \ifcsname res@#1\endcsname\csname res@#1\endcsname
  \else\GenericError{}{generated.tex: unknown result key '#1'}{}{}\fi}
\makeatother

\makeatletter
\@namedef{res@cons.rescan.corrmin}{1.0000}
\@namedef{res@cons.rescan.maxerr}{\ensuremath{2.3\times10^{-9}}}
\@namedef{res@corl.cql.halfcheetah_medium.mean}{46.07}
\@namedef{res@corl.cql.halfcheetah_medium.pct_of_published}{98\%}
\@namedef{res@corl.cql.halfcheetah_medium_expert.mean}{16.39}
\@namedef{res@corl.cql.halfcheetah_medium_expert.pct_of_published}{17\%}
\@namedef{res@corl.cql.hopper_medium.mean}{79.01}
\@namedef{res@corl.cql.hopper_medium.pct_of_published}{134\%}
\@namedef{res@corl.cql.hopper_medium_expert.mean}{106.48}
\@namedef{res@corl.cql.hopper_medium_expert.pct_of_published}{107\%}
\@namedef{res@corl.iql.halfcheetah_medium.mean}{41.22}
\@namedef{res@corl.iql.halfcheetah_medium.pct_of_published}{85\%}
\@namedef{res@corl.iql.halfcheetah_medium_expert.mean}{71.53}
\@namedef{res@corl.iql.halfcheetah_medium_expert.pct_of_published}{76\%}
\@namedef{res@corl.iql.hopper_medium.mean}{37.72}
\@namedef{res@corl.iql.hopper_medium.pct_of_published}{56\%}
\@namedef{res@corl.iql.hopper_medium_expert.mean}{111.55}
\@namedef{res@corl.iql.hopper_medium_expert.pct_of_published}{104\%}
\@namedef{res@corl.iql.pen_human_v1.mean}{46.89}
\@namedef{res@corl.iql.pen_human_v1.pct_of_published}{60\%}
\@namedef{res@corl.td3bc.halfcheetah_medium.mean}{42.95}
\@namedef{res@corl.td3bc.halfcheetah_medium.pct_of_published}{89\%}
\@namedef{res@corl.td3bc.halfcheetah_medium_expert.mean}{94.31}
\@namedef{res@corl.td3bc.halfcheetah_medium_expert.pct_of_published}{104\%}
\@namedef{res@corl.td3bc.hopper_medium.mean}{99.93}
\@namedef{res@corl.td3bc.hopper_medium.pct_of_published}{166\%}
\@namedef{res@corl.td3bc.hopper_medium_expert.mean}{111.95}
\@namedef{res@corl.td3bc.hopper_medium_expert.pct_of_published}{111\%}
\@namedef{res@deep.certtransfer.corr.k12}{0.36}
\@namedef{res@deep.certtransfer.corr.k20}{0.19}
\@namedef{res@deep.certtransfer.corr.k6}{0.08}
\@namedef{res@deep.certtransfer.n}{19}
\@namedef{res@encodermi.cql.auc}{0.510}
\@namedef{res@encodermi.cql.ci_hi}{0.532}
\@namedef{res@encodermi.cql.ci_lo}{0.489}
\@namedef{res@encodermi.cql.resid_auc}{0.504}
\@namedef{res@encodermi.iql.auc}{0.502}
\@namedef{res@encodermi.iql.ci_hi}{0.523}
\@namedef{res@encodermi.iql.ci_lo}{0.482}
\@namedef{res@encodermi.iql.resid_auc}{0.504}
\@namedef{res@encodermi.td3plusbc.auc}{0.512}
\@namedef{res@encodermi.td3plusbc.ci_hi}{0.533}
\@namedef{res@encodermi.td3plusbc.ci_lo}{0.491}
\@namedef{res@encodermi.td3plusbc.resid_auc}{0.504}
\@namedef{res@equiv.adroit.finetune}{0.14}
\@namedef{res@equiv.adroit.floormult.finetune.boot}{0.25}
\@namedef{res@equiv.adroit.floormult.finetune.featseed}{0.29}
\@namedef{res@equiv.adroit.floormult.influence.boot}{0.09}
\@namedef{res@equiv.adroit.floormult.influence.featseed}{0.10}
\@namedef{res@equiv.adroit.floormult.noop.boot}{0.27}
\@namedef{res@equiv.adroit.floormult.noop.featseed}{0.31}
\@namedef{res@equiv.adroit.floormult.sisa.boot}{9.23}
\@namedef{res@equiv.adroit.floormult.sisa.featseed}{10.73}
\@namedef{res@equiv.adroit.influence}{0.05}
\@namedef{res@equiv.adroit.noop}{0.15}
\@namedef{res@equiv.adroit.sisa}{5.29}
\@namedef{res@equiv.denominator.maxdisagreement}{18}
\@namedef{res@equiv.hc.finetune}{1.36}
\@namedef{res@equiv.hc.floormult.finetune.boot}{19.54}
\@namedef{res@equiv.hc.floormult.finetune.featseed}{1.08}
\@namedef{res@equiv.hc.floormult.influence.boot}{5.99}
\@namedef{res@equiv.hc.floormult.influence.featseed}{0.33}
\@namedef{res@equiv.hc.floormult.noop.boot}{22.31}
\@namedef{res@equiv.hc.floormult.noop.featseed}{1.23}
\@namedef{res@equiv.hc.floormult.sisa.boot}{16.78}
\@namedef{res@equiv.hc.floormult.sisa.featseed}{0.93}
\@namedef{res@equiv.hc.influence}{0.42}
\@namedef{res@equiv.hc.noop}{1.55}
\@namedef{res@equiv.hc.sisa}{1.17}
\@namedef{res@equiv.maze.finetune}{0.15}
\@namedef{res@equiv.maze.floormult.finetune.boot}{1.25}
\@namedef{res@equiv.maze.floormult.finetune.featseed}{0.24}
\@namedef{res@equiv.maze.floormult.influence.boot}{0.50}
\@namedef{res@equiv.maze.floormult.influence.featseed}{0.10}
\@namedef{res@equiv.maze.floormult.noop.boot}{1.25}
\@namedef{res@equiv.maze.floormult.noop.featseed}{0.24}
\@namedef{res@equiv.maze.floormult.sisa.boot}{1.09}
\@namedef{res@equiv.maze.floormult.sisa.featseed}{0.21}
\@namedef{res@equiv.maze.influence}{0.06}
\@namedef{res@equiv.maze.noop}{0.15}
\@namedef{res@equiv.maze.sisa}{0.13}
\@namedef{res@fit.door.d128.rho}{0.03}
\@namedef{res@fit.hcexpert.d128.rho}{0.07}
\@namedef{res@fit.hcmedium.d128.rho}{0.04}
\@namedef{res@fit.hcrandom.d128.rho}{0.00}
\@namedef{res@fit.hopper.d128.rho}{0.27}
\@namedef{res@fit.maze.d128.rho}{0.51}
\@namedef{res@fit.pen.d128.rho}{0.34}
\@namedef{res@frag.corr.ck.trueshift.min}{1.00}
\@namedef{res@frag.dense.corr.ck.distinct}{-0.33}
\@namedef{res@frag.dense.corr.recon.distinct}{0.89}
\@namedef{res@frag.dense.n}{40}
\@namedef{res@frag.human.corr.ck.distinct}{-0.78}
\@namedef{res@frag.human.corr.recon.distinct}{0.85}
\@namedef{res@frag.human.n}{40}
\@namedef{res@frag.mixed.corr.ck.distinct}{0.03}
\@namedef{res@frag.mixed.corr.recon.distinct}{-0.19}
\@namedef{res@frag.mixed.n}{20}
\@namedef{res@frozen.cql.halfcheetah.frozen.ci}{3.41}
\@namedef{res@frozen.cql.halfcheetah.frozen.mean}{4.74}
\@namedef{res@frozen.cql.halfcheetah.frozen_pretrained_disjoint.ci}{16.95}
\@namedef{res@frozen.cql.halfcheetah.frozen_pretrained_disjoint.mean}{30.21}
\@namedef{res@frozen.cql.halfcheetah.full.ci}{1.85}
\@namedef{res@frozen.cql.halfcheetah.full.mean}{46.07}
\@namedef{res@frozen.cql.halfcheetah.pretrratio}{66}
\@namedef{res@frozen.cql.hopper.frozen.ci}{3.02}
\@namedef{res@frozen.cql.hopper.frozen.mean}{4.12}
\@namedef{res@frozen.cql.hopper.frozen_pretrained_disjoint.ci}{18.34}
\@namedef{res@frozen.cql.hopper.frozen_pretrained_disjoint.mean}{80.46}
\@namedef{res@frozen.cql.hopper.full.ci}{16.00}
\@namedef{res@frozen.cql.hopper.full.mean}{79.01}
\@namedef{res@frozen.iql.halfcheetah.frozen.ci}{2.82}
\@namedef{res@frozen.iql.halfcheetah.frozen.mean}{17.28}
\@namedef{res@frozen.iql.halfcheetah.frozen_pretrained_disjoint.ci}{0.33}
\@namedef{res@frozen.iql.halfcheetah.frozen_pretrained_disjoint.mean}{41.65}
\@namedef{res@frozen.iql.halfcheetah.full.ci}{0.36}
\@namedef{res@frozen.iql.halfcheetah.full.mean}{41.22}
\@namedef{res@frozen.iql.hopper.frozen.ci}{6.53}
\@namedef{res@frozen.iql.hopper.frozen.mean}{6.81}
\@namedef{res@frozen.iql.hopper.frozen_pretrained_disjoint.ci}{10.11}
\@namedef{res@frozen.iql.hopper.frozen_pretrained_disjoint.mean}{38.68}
\@namedef{res@frozen.iql.hopper.full.ci}{8.38}
\@namedef{res@frozen.iql.hopper.full.mean}{37.72}
\@namedef{res@frozen.pretr.retainhi}{103}
\@namedef{res@frozen.pretr.retainlo}{66}
\@namedef{res@frozen.stepbudget}{\ensuremath{10^{6}}}
\@namedef{res@frozen.td3plusbc.halfcheetah.frozen.ci}{1.92}
\@namedef{res@frozen.td3plusbc.halfcheetah.frozen.mean}{26.37}
\@namedef{res@frozen.td3plusbc.halfcheetah.frozen_pretrained_disjoint.ci}{0.44}
\@namedef{res@frozen.td3plusbc.halfcheetah.frozen_pretrained_disjoint.mean}{43.53}
\@namedef{res@frozen.td3plusbc.halfcheetah.full.ci}{0.43}
\@namedef{res@frozen.td3plusbc.halfcheetah.full.mean}{42.95}
\@namedef{res@frozen.td3plusbc.hopper.frozen.ci}{9.01}
\@namedef{res@frozen.td3plusbc.hopper.frozen.mean}{15.86}
\@namedef{res@frozen.td3plusbc.hopper.frozen_pretrained_disjoint.ci}{0.21}
\@namedef{res@frozen.td3plusbc.hopper.frozen_pretrained_disjoint.mean}{99.77}
\@namedef{res@frozen.td3plusbc.hopper.full.ci}{0.19}
\@namedef{res@frozen.td3plusbc.hopper.full.mean}{99.93}
\@namedef{res@incompat.alphaknob.dqforget.hi}{68.2}
\@namedef{res@incompat.alphaknob.dqforget.lo}{10.4}
\@namedef{res@incompat.closedloop.hc.cql.critic}{6.62}
\@namedef{res@incompat.closedloop.hc.cql.nseeds}{5}
\@namedef{res@incompat.closedloop.hc.cql.ret}{1.2}
\@namedef{res@incompat.closedloop.hc.cql.sv}{1.06}
\@namedef{res@incompat.closedloop.hc.iql.critic}{16.38}
\@namedef{res@incompat.closedloop.hc.iql.ret}{1.5}
\@namedef{res@incompat.closedloop.hc.iql.sv}{0.94}
\@namedef{res@incompat.closedloop.hc.td3bc.critic}{7.66}
\@namedef{res@incompat.closedloop.hc.td3bc.ret}{1.4}
\@namedef{res@incompat.closedloop.hc.td3bc.sv}{0.97}
\@namedef{res@incompat.closedloop.hopper.cql.critic}{21.06}
\@namedef{res@incompat.closedloop.hopper.cql.ret}{0.9}
\@namedef{res@incompat.closedloop.hopper.cql.sv}{1.00}
\@namedef{res@incompat.closedloop.hopper.iql.critic}{21.78}
\@namedef{res@incompat.closedloop.hopper.iql.ret}{17.4}
\@namedef{res@incompat.closedloop.hopper.iql.sv}{1.10}
\@namedef{res@incompat.closedloop.hopper.td3bc.critic}{12.30}
\@namedef{res@incompat.closedloop.hopper.td3bc.ret}{1.7}
\@namedef{res@incompat.closedloop.hopper.td3bc.sv}{1.07}
\@namedef{res@incompat.closedloop.pen.iql.critic}{18.31}
\@namedef{res@incompat.closedloop.pen.iql.ret}{1.1}
\@namedef{res@incompat.closedloop.pen.iql.sv}{1.00}
\@namedef{res@incompat.construct.hc.cql.alpha}{0.03}
\@namedef{res@incompat.construct.hc.cql.c.hi}{2.12}
\@namedef{res@incompat.construct.hc.cql.c.lo}{1.56}
\@namedef{res@incompat.construct.hc.cql.cresolve}{3}
\@namedef{res@incompat.construct.hc.cql.e.hi}{1.26}
\@namedef{res@incompat.construct.hc.cql.e.lo}{1.20}
\@namedef{res@incompat.construct.hc.cql.eresolve}{0}
\@namedef{res@incompat.construct.hc.cql.noop.c}{0.97}
\@namedef{res@incompat.construct.hc.cql.noop.e}{1.24}
\@namedef{res@incompat.construct.hc.iql.alpha}{0.03}
\@namedef{res@incompat.construct.hc.iql.c.hi}{2.90}
\@namedef{res@incompat.construct.hc.iql.c.lo}{2.81}
\@namedef{res@incompat.construct.hc.iql.cresolve}{3}
\@namedef{res@incompat.construct.hc.iql.e.hi}{1.49}
\@namedef{res@incompat.construct.hc.iql.e.lo}{1.30}
\@namedef{res@incompat.construct.hc.iql.eresolve}{3}
\@namedef{res@incompat.construct.hc.iql.noop.c}{0.98}
\@namedef{res@incompat.construct.hc.iql.noop.e}{0.93}
\@namedef{res@incompat.construct.hc.td3bc.alpha}{0.1}
\@namedef{res@incompat.construct.hc.td3bc.c.hi}{2.47}
\@namedef{res@incompat.construct.hc.td3bc.c.lo}{2.25}
\@namedef{res@incompat.construct.hc.td3bc.ceil.alpha}{10.0}
\@namedef{res@incompat.construct.hc.td3bc.ceil.c.hi}{16.50}
\@namedef{res@incompat.construct.hc.td3bc.ceil.c.lo}{16.15}
\@namedef{res@incompat.construct.hc.td3bc.ceil.cresolve}{3}
\@namedef{res@incompat.construct.hc.td3bc.ceil.e.hi}{4.34}
\@namedef{res@incompat.construct.hc.td3bc.ceil.e.lo}{3.80}
\@namedef{res@incompat.construct.hc.td3bc.ceil.eresolve}{3}
\@namedef{res@incompat.construct.hc.td3bc.cresolve}{3}
\@namedef{res@incompat.construct.hc.td3bc.e.hi}{2.25}
\@namedef{res@incompat.construct.hc.td3bc.e.lo}{1.49}
\@namedef{res@incompat.construct.hc.td3bc.eresolve}{3}
\@namedef{res@incompat.construct.hc.td3bc.noop.c}{1.00}
\@namedef{res@incompat.construct.hc.td3bc.noop.e}{0.95}
\@namedef{res@incompat.construct.hopper.cql.alpha}{0.1}
\@namedef{res@incompat.construct.hopper.cql.c.hi}{1.74}
\@namedef{res@incompat.construct.hopper.cql.c.lo}{1.63}
\@namedef{res@incompat.construct.hopper.cql.cresolve}{2}
\@namedef{res@incompat.construct.hopper.cql.e.hi}{3.39}
\@namedef{res@incompat.construct.hopper.cql.e.lo}{2.30}
\@namedef{res@incompat.construct.hopper.cql.eresolve}{3}
\@namedef{res@incompat.construct.hopper.cql.noop.c}{1.57}
\@namedef{res@incompat.construct.hopper.cql.noop.e}{0.94}
\@namedef{res@incompat.construct.hopper.iql.alpha}{0.03}
\@namedef{res@incompat.construct.hopper.iql.c.hi}{1.59}
\@namedef{res@incompat.construct.hopper.iql.c.lo}{1.52}
\@namedef{res@incompat.construct.hopper.iql.cresolve}{1}
\@namedef{res@incompat.construct.hopper.iql.e.hi}{2.64}
\@namedef{res@incompat.construct.hopper.iql.e.lo}{1.75}
\@namedef{res@incompat.construct.hopper.iql.eresolve}{3}
\@namedef{res@incompat.construct.hopper.iql.noop.c}{1.51}
\@namedef{res@incompat.construct.hopper.iql.noop.e}{1.05}
\@namedef{res@incompat.construct.hopper.td3bc.alpha}{0.1}
\@namedef{res@incompat.construct.hopper.td3bc.c.hi}{1.99}
\@namedef{res@incompat.construct.hopper.td3bc.c.lo}{1.83}
\@namedef{res@incompat.construct.hopper.td3bc.cresolve}{3}
\@namedef{res@incompat.construct.hopper.td3bc.e.hi}{7.23}
\@namedef{res@incompat.construct.hopper.td3bc.e.lo}{1.64}
\@namedef{res@incompat.construct.hopper.td3bc.eresolve}{3}
\@namedef{res@incompat.construct.hopper.td3bc.noop.c}{1.54}
\@namedef{res@incompat.construct.hopper.td3bc.noop.e}{1.03}
\@namedef{res@incompat.construct.ncells}{7}
\@namedef{res@incompat.construct.nresolve.c}{6}
\@namedef{res@incompat.construct.nresolve.e}{6}
\@namedef{res@incompat.construct.pen.iql.alpha}{0.1}
\@namedef{res@incompat.construct.pen.iql.c.hi}{1.57}
\@namedef{res@incompat.construct.pen.iql.c.lo}{1.33}
\@namedef{res@incompat.construct.pen.iql.cresolve}{2}
\@namedef{res@incompat.construct.pen.iql.e.hi}{1.28}
\@namedef{res@incompat.construct.pen.iql.e.lo}{1.07}
\@namedef{res@incompat.construct.pen.iql.eresolve}{2}
\@namedef{res@incompat.construct.pen.iql.noop.c}{1.20}
\@namedef{res@incompat.construct.pen.iql.noop.e}{1.05}
\@namedef{res@incompat.control.critimatch.pct.hi}{3.30}
\@namedef{res@incompat.control.critimatch.pct.lo}{0.25}
\@namedef{res@incompat.control.hc.cql.affine.criticnre}{23.30}
\@namedef{res@incompat.control.hc.cql.affine.offcriticnre}{9.28}
\@namedef{res@incompat.control.hc.cql.affine.selective}{0.038}
\@namedef{res@incompat.control.hc.cql.constant.criticnre}{23.24}
\@namedef{res@incompat.control.hc.cql.constant.offcriticnre}{2.02}
\@namedef{res@incompat.control.hc.cql.constant.selective}{0.000}
\@namedef{res@incompat.control.hc.cql.stateshift.criticnre}{23.24}
\@namedef{res@incompat.control.hc.cql.stateshift.offcriticnre}{13.79}
\@namedef{res@incompat.control.hc.cql.stateshift.selective}{0.064}
\@namedef{res@incompat.control.hc.cql.target.criticnre}{23.34}
\@namedef{res@incompat.control.hc.cql.target.offcriticnre}{14.28}
\@namedef{res@incompat.control.hc.iql.affine.criticnre}{29.25}
\@namedef{res@incompat.control.hc.iql.affine.offcriticnre}{13.66}
\@namedef{res@incompat.control.hc.iql.affine.selective}{0.064}
\@namedef{res@incompat.control.hc.iql.constant.criticnre}{29.24}
\@namedef{res@incompat.control.hc.iql.constant.offcriticnre}{2.29}
\@namedef{res@incompat.control.hc.iql.constant.selective}{0.000}
\@namedef{res@incompat.control.hc.iql.stateshift.criticnre}{29.24}
\@namedef{res@incompat.control.hc.iql.stateshift.offcriticnre}{17.17}
\@namedef{res@incompat.control.hc.iql.stateshift.selective}{0.086}
\@namedef{res@incompat.control.hc.iql.target.criticnre}{29.38}
\@namedef{res@incompat.control.hc.iql.target.offcriticnre}{17.74}
\@namedef{res@incompat.control.hc.td3bc.affine.criticnre}{24.03}
\@namedef{res@incompat.control.hc.td3bc.affine.offcriticnre}{6.27}
\@namedef{res@incompat.control.hc.td3bc.affine.selective}{0.043}
\@namedef{res@incompat.control.hc.td3bc.constant.criticnre}{23.98}
\@namedef{res@incompat.control.hc.td3bc.constant.offcriticnre}{1.09}
\@namedef{res@incompat.control.hc.td3bc.constant.selective}{-0.000}
\@namedef{res@incompat.control.hc.td3bc.stateshift.criticnre}{23.98}
\@namedef{res@incompat.control.hc.td3bc.stateshift.offcriticnre}{10.55}
\@namedef{res@incompat.control.hc.td3bc.stateshift.selective}{0.079}
\@namedef{res@incompat.control.hc.td3bc.target.criticnre}{24.04}
\@namedef{res@incompat.control.hc.td3bc.target.offcriticnre}{11.07}
\@namedef{res@incompat.control.hopper.cql.affine.criticnre}{5.89}
\@namedef{res@incompat.control.hopper.cql.affine.offcriticnre}{3.36}
\@namedef{res@incompat.control.hopper.cql.affine.selective}{-0.036}
\@namedef{res@incompat.control.hopper.cql.constant.criticnre}{5.87}
\@namedef{res@incompat.control.hopper.cql.constant.offcriticnre}{3.11}
\@namedef{res@incompat.control.hopper.cql.constant.selective}{0.000}
\@namedef{res@incompat.control.hopper.cql.stateshift.criticnre}{5.87}
\@namedef{res@incompat.control.hopper.cql.stateshift.offcriticnre}{3.00}
\@namedef{res@incompat.control.hopper.cql.stateshift.selective}{-0.010}
\@namedef{res@incompat.control.hopper.cql.target.criticnre}{5.94}
\@namedef{res@incompat.control.hopper.cql.target.offcriticnre}{3.31}
\@namedef{res@incompat.control.hopper.iql.affine.criticnre}{5.51}
\@namedef{res@incompat.control.hopper.iql.affine.offcriticnre}{3.42}
\@namedef{res@incompat.control.hopper.iql.affine.selective}{-0.026}
\@namedef{res@incompat.control.hopper.iql.constant.criticnre}{5.59}
\@namedef{res@incompat.control.hopper.iql.constant.offcriticnre}{3.09}
\@namedef{res@incompat.control.hopper.iql.constant.selective}{-0.000}
\@namedef{res@incompat.control.hopper.iql.stateshift.criticnre}{5.59}
\@namedef{res@incompat.control.hopper.iql.stateshift.offcriticnre}{3.06}
\@namedef{res@incompat.control.hopper.iql.stateshift.selective}{-0.007}
\@namedef{res@incompat.control.hopper.iql.target.criticnre}{5.78}
\@namedef{res@incompat.control.hopper.iql.target.offcriticnre}{3.85}
\@namedef{res@incompat.control.hopper.td3bc.affine.criticnre}{2.45}
\@namedef{res@incompat.control.hopper.td3bc.affine.offcriticnre}{2.35}
\@namedef{res@incompat.control.hopper.td3bc.affine.selective}{-0.041}
\@namedef{res@incompat.control.hopper.td3bc.constant.criticnre}{2.44}
\@namedef{res@incompat.control.hopper.td3bc.constant.offcriticnre}{1.62}
\@namedef{res@incompat.control.hopper.td3bc.constant.selective}{0.000}
\@namedef{res@incompat.control.hopper.td3bc.stateshift.criticnre}{2.44}
\@namedef{res@incompat.control.hopper.td3bc.stateshift.offcriticnre}{1.63}
\@namedef{res@incompat.control.hopper.td3bc.stateshift.selective}{-0.002}
\@namedef{res@incompat.control.hopper.td3bc.target.criticnre}{2.49}
\@namedef{res@incompat.control.hopper.td3bc.target.offcriticnre}{1.75}
\@namedef{res@incompat.control.pen.iql.affine.criticnre}{6.73}
\@namedef{res@incompat.control.pen.iql.affine.offcriticnre}{6.73}
\@namedef{res@incompat.control.pen.iql.affine.selective}{0.099}
\@namedef{res@incompat.control.pen.iql.constant.criticnre}{6.74}
\@namedef{res@incompat.control.pen.iql.constant.offcriticnre}{7.13}
\@namedef{res@incompat.control.pen.iql.constant.selective}{-0.000}
\@namedef{res@incompat.control.pen.iql.stateshift.criticnre}{6.74}
\@namedef{res@incompat.control.pen.iql.stateshift.offcriticnre}{6.75}
\@namedef{res@incompat.control.pen.iql.stateshift.selective}{0.080}
\@namedef{res@incompat.control.pen.iql.target.criticnre}{6.89}
\@namedef{res@incompat.control.pen.iql.target.offcriticnre}{6.87}
\@namedef{res@incompat.forgetfrac.10}{10}
\@namedef{res@incompat.forgetfrac.20}{20}
\@namedef{res@incompat.lstdbound.door_human.nrows}{220}
\@namedef{res@incompat.lstdbound.hc_medium.nrows}{330}
\@namedef{res@incompat.lstdbound.hc_random.tighttol}{\ensuremath{2.2\times10^{-16}}}
\@namedef{res@incompat.lstdbound.pen_human.tighttol}{\ensuremath{1.1\times10^{-13}}}
\@namedef{res@incompat.necessity.10.hc.iql.trajdeleter.deltaf}{0.171}
\@namedef{res@incompat.necessity.10.hopper.iql.trajdeleter.deltaf}{0.083}
\@namedef{res@incompat.necessity.20.hc.iql.retrain.deltaf}{-0.021}
\@namedef{res@incompat.necessity.20.hc.iql.retrain.deltaf_hi}{-0.013}
\@namedef{res@incompat.necessity.20.hc.iql.retrain.deltaf_lo}{-0.035}
\@namedef{res@incompat.necessity.20.hc.iql.retrain.selective}{-0.035}
\@namedef{res@incompat.necessity.20.hc.td3bc.retrain.deltaf}{0.005}
\@namedef{res@incompat.necessity.20.hc.td3bc.retrain.deltaf_hi}{0.014}
\@namedef{res@incompat.necessity.20.hc.td3bc.retrain.deltaf_lo}{-0.001}
\@namedef{res@incompat.necessity.20.hc.td3bc.retrain.selective}{-0.016}
\@namedef{res@incompat.necessity.20.hopper.iql.retrain.deltaf}{0.030}
\@namedef{res@incompat.necessity.20.hopper.iql.retrain.deltaf_hi}{0.033}
\@namedef{res@incompat.necessity.20.hopper.iql.retrain.deltaf_lo}{0.024}
\@namedef{res@incompat.necessity.20.hopper.iql.retrain.selective}{0.020}
\@namedef{res@incompat.necessity.20.hopper.td3bc.retrain.deltaf}{-0.034}
\@namedef{res@incompat.necessity.20.hopper.td3bc.retrain.deltaf_hi}{-0.025}
\@namedef{res@incompat.necessity.20.hopper.td3bc.retrain.deltaf_lo}{-0.043}
\@namedef{res@incompat.necessity.20.hopper.td3bc.retrain.selective}{-0.028}
\@namedef{res@incompat.regimeb.probe.actionnre}{1.45}
\@namedef{res@incompat.regimeb.probe.actionnre_x1}{1.47}
\@namedef{res@incompat.regimeb.probe.actionnre_x4}{1.46}
\@namedef{res@incompat.regimeb.probe.deltaf}{0.041}
\@namedef{res@incompat.regimeb.probe.strengthmult}{16}
\@namedef{res@learned.hcrandom.meanimprove}{0.0000}
\@namedef{res@learned.hopper.meanimprove}{1.9}
\@namedef{res@learned.pen.meanimprove}{-283.5}
\@namedef{res@mitigation.halfcheetah.delta_k.size1}{0.0579}
\@namedef{res@mitigation.halfcheetah.delta_k.size20}{0.2836}
\@namedef{res@mitigation.halfcheetah.delta_k.size5}{0.1398}
\@namedef{res@mitigation.halfcheetah.delta_k.size50}{0.4337}
\@namedef{res@mitigation.hopper.delta_k.size1}{0.1335}
\@namedef{res@mitigation.hopper.delta_k.size20}{0.3416}
\@namedef{res@mitigation.hopper.delta_k.size5}{0.1772}
\@namedef{res@mitigation.hopper.delta_k.size50}{0.5778}
\@namedef{res@mitigation.maze2d.delta_k.size1}{0.0081}
\@namedef{res@mitigation.maze2d.delta_k.size20}{0.0598}
\@namedef{res@mitigation.maze2d.delta_k.size5}{0.0265}
\@namedef{res@mitigation.maze2d.delta_k.size50}{0.2251}
\@namedef{res@mitigation.pen_human.delta_k.size1}{845.9990}
\@namedef{res@mitigation.pen_human.delta_k.size20}{5256.7257}
\@namedef{res@mitigation.pen_human.delta_k.size5}{3137.9536}
\@namedef{res@mitigation.penhuman.epsilon_at_sigma01_size20}{\ensuremath{2.5\times10^{6}}}
\@namedef{res@priv.trajlira.door.auc}{0.65}
\@namedef{res@priv.trajlira.door.hi}{0.89}
\@namedef{res@priv.trajlira.door.lo}{0.41}
\@namedef{res@priv.trajlira.door.residauc}{0.66}
\@namedef{res@priv.trajlira.halfcheetah.auc}{0.63}
\@namedef{res@priv.trajlira.hopper.auc}{0.57}
\@namedef{res@priv.trajlira.pen.auc}{0.91}
\@namedef{res@priv.trajlira.pen.hi}{1.00}
\@namedef{res@priv.trajlira.pen.lo}{0.76}
\@namedef{res@priv.trajlira.pen.residauc}{0.90}
\@namedef{res@priv.translevel.pen.deployed}{0.71}
\@namedef{res@priv.translevel.pen.exact}{0.51}
\@namedef{res@recon.greybox.hi}{1.00}
\@namedef{res@recon.greybox.lo}{0.69}
\@namedef{res@recon.invertible.sa.cosine}{1.0}
\@namedef{res@recon.whitebox.cosine}{1.0}
\@namedef{res@repro.gamma}{0.99}
\@namedef{res@repro.ridge_lambda}{\ensuremath{10^{-4}}}
\@namedef{res@rq1.door.exacterr}{\ensuremath{8.9\times10^{-15}}}
\@namedef{res@rq1.hcexpert.exacterr}{\ensuremath{7.1\times10^{-14}}}
\@namedef{res@rq1.hcmedium.exacterr}{\ensuremath{9.8\times10^{-15}}}
\@namedef{res@rq1.hcrandom.exacterr}{\ensuremath{1.5\times10^{-16}}}
\@namedef{res@rq1.hopper.exacterr}{\ensuremath{1.6\times10^{-13}}}
\@namedef{res@rq1.maxexacterr}{\ensuremath{4.8\times10^{-12}}}
\@namedef{res@rq1.maze.exacterr}{\ensuremath{2.0\times10^{-14}}}
\@namedef{res@rq1.naiverefit.hi}{131}
\@namedef{res@rq1.naiverefit.lo}{2.4}
\@namedef{res@rq1.pen.exacterr}{\ensuremath{4.8\times10^{-12}}}
\@namedef{res@seq.composeerr.max}{0}
\@namedef{res@seq.door.jointratio.median}{0.92}
\@namedef{res@seq.door.stabratio.max}{33.1}
\@namedef{res@seq.door.stabratio.median}{1.45}
\@namedef{res@seq.hcexpert.jointratio.median}{0.75}
\@namedef{res@seq.hcexpert.stabratio.max}{1.0}
\@namedef{res@seq.hcexpert.stabratio.median}{1.01}
\@namedef{res@seq.hcmedium.jointratio.median}{0.75}
\@namedef{res@seq.hcmedium.stabratio.max}{1.0}
\@namedef{res@seq.hcmedium.stabratio.median}{1.01}
\@namedef{res@seq.hcrandom.jointratio.median}{0.76}
\@namedef{res@seq.hcrandom.stabratio.max}{1.0}
\@namedef{res@seq.hcrandom.stabratio.median}{1.01}
\@namedef{res@seq.maze.jointratio.median}{0.79}
\@namedef{res@seq.maze.stabratio.max}{1.0}
\@namedef{res@seq.maze.stabratio.median}{1.00}
\@namedef{res@seq.pen.jointratio.median}{0.86}
\@namedef{res@seq.pen.stabratio.max}{153.0}
\@namedef{res@seq.pen.stabratio.median}{1.42}
\@namedef{res@sharding.adroit.confined}{1.07}
\@namedef{res@sharding.adroit.confined_balanced}{1.38}
\@namedef{res@sharding.hc.confined}{0.02}
\@namedef{res@sharding.hc.confined_balanced}{0.01}
\@namedef{res@sharding.maze.confined}{0.03}
\@namedef{res@sharding.maze.confined_balanced}{0.02}
\makeatother

\input{macros/final_audit}
\input{macros/revision}
\input{macros/final_pass_v4}
\makeatletter
\@namedef{res@satmlrev.p1.hc.cql.delta}{0.0234}
\@namedef{res@satmlrev.p1.hc.cql.delta.lo}{0.0187}
\@namedef{res@satmlrev.p1.hc.cql.delta.hi}{0.0293}
\@namedef{res@satmlrev.p1.hc.cql.sel}{-0.0095}
\@namedef{res@satmlrev.p1.hc.cql.sel.lo}{-0.0156}
\@namedef{res@satmlrev.p1.hc.cql.sel.hi}{-0.0035}
\@namedef{res@satmlrev.p1.hc.iql.delta}{-0.0060}
\@namedef{res@satmlrev.p1.hc.iql.delta.lo}{-0.0081}
\@namedef{res@satmlrev.p1.hc.iql.delta.hi}{-0.0041}
\@namedef{res@satmlrev.p1.hc.iql.sel}{-0.0118}
\@namedef{res@satmlrev.p1.hc.iql.sel.lo}{-0.0132}
\@namedef{res@satmlrev.p1.hc.iql.sel.hi}{-0.0105}
\@namedef{res@satmlrev.p1.hc.td3bc.delta}{0.0041}
\@namedef{res@satmlrev.p1.hc.td3bc.delta.lo}{0.0005}
\@namedef{res@satmlrev.p1.hc.td3bc.delta.hi}{0.0079}
\@namedef{res@satmlrev.p1.hc.td3bc.sel}{-0.0009}
\@namedef{res@satmlrev.p1.hc.td3bc.sel.lo}{-0.0069}
\@namedef{res@satmlrev.p1.hc.td3bc.sel.hi}{0.0050}
\@namedef{res@satmlrev.p1.hopper.cql.delta}{-0.0613}
\@namedef{res@satmlrev.p1.hopper.cql.delta.lo}{-0.0716}
\@namedef{res@satmlrev.p1.hopper.cql.delta.hi}{-0.0508}
\@namedef{res@satmlrev.p1.hopper.cql.sel}{-0.0570}
\@namedef{res@satmlrev.p1.hopper.cql.sel.lo}{-0.0673}
\@namedef{res@satmlrev.p1.hopper.cql.sel.hi}{-0.0466}
\@namedef{res@satmlrev.p1.hopper.iql.delta}{-0.0070}
\@namedef{res@satmlrev.p1.hopper.iql.delta.lo}{-0.0094}
\@namedef{res@satmlrev.p1.hopper.iql.delta.hi}{-0.0048}
\@namedef{res@satmlrev.p1.hopper.iql.sel}{-0.0082}
\@namedef{res@satmlrev.p1.hopper.iql.sel.lo}{-0.0107}
\@namedef{res@satmlrev.p1.hopper.iql.sel.hi}{-0.0058}
\@namedef{res@satmlrev.p1.hopper.td3bc.delta}{0.0109}
\@namedef{res@satmlrev.p1.hopper.td3bc.delta.lo}{-0.0026}
\@namedef{res@satmlrev.p1.hopper.td3bc.delta.hi}{0.0245}
\@namedef{res@satmlrev.p1.hopper.td3bc.sel}{0.0145}
\@namedef{res@satmlrev.p1.hopper.td3bc.sel.lo}{0.0026}
\@namedef{res@satmlrev.p1.hopper.td3bc.sel.hi}{0.0262}
\@namedef{res@satmlrev.p1.pen.iql.delta}{0.3999}
\@namedef{res@satmlrev.p1.pen.iql.delta.lo}{0.3840}
\@namedef{res@satmlrev.p1.pen.iql.delta.hi}{0.4218}
\@namedef{res@satmlrev.p1.pen.iql.sel}{0.3920}
\@namedef{res@satmlrev.p1.pen.iql.sel.lo}{0.3746}
\@namedef{res@satmlrev.p1.pen.iql.sel.hi}{0.4141}

\@namedef{res@satmlrev.exact.audit.datasets}{6}
\@namedef{res@satmlrev.exact.audit.deletions}{352}
\@namedef{res@satmlrev.exact.audit.suppress}{225}
\@namedef{res@satmlrev.exact.audit.increase}{127}
\@namedef{res@satmlrev.exact.exactness.datasets}{7}
\@namedef{res@satmlrev.exact.exactness.deletions}{56}

\@namedef{res@satmlrev.claim2.move.lo}{2.4}
\@namedef{res@satmlrev.claim2.move.hi}{4.8}
\@namedef{res@satmlrev.claim2.hopper.close.lo}{7.0}
\@namedef{res@satmlrev.claim2.hopper.close.hi}{9.2}

\@namedef{res@satmlrev.expa.action.noop}{2.40}
\@namedef{res@satmlrev.expa.action.noop.lo}{2.28}
\@namedef{res@satmlrev.expa.action.noop.hi}{2.69}
\@namedef{res@satmlrev.expa.visit.noop}{5.04}
\@namedef{res@satmlrev.expa.visit.noop.lo}{4.87}
\@namedef{res@satmlrev.expa.visit.noop.hi}{5.20}
\@namedef{res@satmlrev.expa.action.ratio.lo}{0.957}
\@namedef{res@satmlrev.expa.action.ratio.hi}{0.971}
\@namedef{res@satmlrev.expa.visit.ratio.lo}{1.018}
\@namedef{res@satmlrev.expa.visit.ratio.hi}{1.097}
\@namedef{res@satmlrev.expa.retainaction.ratio.lo}{1.307}
\@namedef{res@satmlrev.expa.retainaction.ratio.hi}{1.362}
\@namedef{res@satmlrev.expa.critic.ratio.lo}{0.794}
\@namedef{res@satmlrev.expa.critic.ratio.hi}{0.804}
\@namedef{res@satmlrev.expa.criticcenter.ratio.lo}{0.689}
\@namedef{res@satmlrev.expa.criticcenter.ratio.hi}{0.701}
\@namedef{res@satmlrev.expa.noop.return}{10680}
\@namedef{res@satmlrev.expa.td.return.lo}{10367}
\@namedef{res@satmlrev.expa.td.return.hi}{11635}
\@namedef{res@satmlrev.expa.retrain.return.lo}{5044}
\@namedef{res@satmlrev.expa.retrain.return.hi}{5145}
\@namedef{res@satmlrev.expa.retrain.delta.lo}{2.124}
\@namedef{res@satmlrev.expa.retrain.delta.hi}{2.152}
\@namedef{res@satmlrev.expa.td.delta.lo}{0.421}
\@namedef{res@satmlrev.expa.td.delta.hi}{0.442}
\@namedef{res@satmlrev.exact.hcm.pos}{58}
\@namedef{res@satmlrev.exact.hcm.neg}{8}
\@namedef{res@satmlrev.exact.hopper.pos}{38}
\@namedef{res@satmlrev.exact.hopper.neg}{28}
\@namedef{res@satmlrev.exact.maze.pos}{47}
\@namedef{res@satmlrev.exact.maze.neg}{19}
\@namedef{res@satmlrev.exact.hcrand.pos}{0}
\@namedef{res@satmlrev.exact.hcrand.neg}{66}
\@namedef{res@satmlrev.exact.door.pos}{44}
\@namedef{res@satmlrev.exact.door.neg}{0}
\@namedef{res@satmlrev.exact.pen.pos}{38}
\@namedef{res@satmlrev.exact.pen.neg}{6}

\@namedef{res@satmlrev.p2.hc.iql.rho15}{-0.65}
\@namedef{res@satmlrev.p2.hc.iql.rho5}{-0.60}
\@namedef{res@satmlrev.p2.hc.iql.actorlo}{1.027}
\@namedef{res@satmlrev.p2.hc.iql.actorhi}{0.978}
\@namedef{res@satmlrev.p2.hc.iql.criticmax}{5.75}
\@namedef{res@satmlrev.p2.hc.td.rho15}{-0.20}
\@namedef{res@satmlrev.p2.hc.td.rho5}{-0.40}
\@namedef{res@satmlrev.p2.hc.td.actorlo}{1.046}
\@namedef{res@satmlrev.p2.hc.td.actorhi}{0.984}
\@namedef{res@satmlrev.p2.hc.td.criticmax}{8.30}
\@namedef{res@satmlrev.p2.hop.iql.rho15}{-0.33}
\@namedef{res@satmlrev.p2.hop.iql.rho5}{-0.50}
\@namedef{res@satmlrev.p2.hop.iql.actorlo}{0.994}
\@namedef{res@satmlrev.p2.hop.iql.actorhi}{0.970}
\@namedef{res@satmlrev.p2.hop.iql.criticmax}{1.11}
\@namedef{res@satmlrev.p2.hop.td.rho15}{-0.31}
\@namedef{res@satmlrev.p2.hop.td.rho5}{-0.40}
\@namedef{res@satmlrev.p2.hop.td.actorlo}{1.000}
\@namedef{res@satmlrev.p2.hop.td.actorhi}{0.976}
\@namedef{res@satmlrev.p2.hop.td.criticmax}{1.13}

\makeatother

\input{macros/whole_source_dose}
\makeatletter
\@namedef{res@postb.retainonly.retainedupdates}{2,000}
\@namedef{res@postb.retainonly.forgottenupdates}{0}
\@namedef{res@postb.default.delta.lo}{0.421}
\@namedef{res@postb.default.delta.hi}{0.442}
\@namedef{res@postb.default.retainedupdates}{6,000}
\@namedef{res@postb.default.forgottenupdates}{4,000}
\@namedef{res@postb.x4.retainedupdates}{18,000}
\@namedef{res@postb.x4.forgottenupdates}{16,000}
\@namedef{res@postb.x8.delta.lo}{2.402}
\@namedef{res@postb.x8.delta.hi}{2.435}
\@namedef{res@postb.x8.gaction.lo}{0.313}
\@namedef{res@postb.x8.gaction.hi}{0.344}
\@namedef{res@postb.x8.gvisited.lo}{0.787}
\@namedef{res@postb.x8.gvisited.hi}{0.790}
\@namedef{res@postb.x8.gvisitednovel.lo}{0.800}
\@namedef{res@postb.x8.gvisitednovel.hi}{0.803}
\@namedef{res@postb.x8.gvisitedfixed.lo}{0.833}
\@namedef{res@postb.x8.gvisitedfixed.hi}{0.836}
\@namedef{res@postb.x8.pagg.lo}{0.236}
\@namedef{res@postb.x8.pagg.hi}{0.273}
\@namedef{res@postb.x8.criticratio.lo}{0.336}
\@namedef{res@postb.x8.criticratio.hi}{0.361}
\@namedef{res@postb.x8.retainedupdates}{34,000}
\@namedef{res@postb.x8.forgottenupdates}{32,000}
\@namedef{res@postb.x16.delta.lo}{2.676}
\@namedef{res@postb.x16.delta.hi}{2.709}
\@namedef{res@postb.x16.gaction.lo}{0.078}
\@namedef{res@postb.x16.gaction.hi}{0.191}
\@namedef{res@postb.x16.gvisited.lo}{0.865}
\@namedef{res@postb.x16.gvisited.hi}{0.884}
\@namedef{res@postb.x16.gvisitednovel.lo}{0.872}
\@namedef{res@postb.x16.gvisitednovel.hi}{0.891}
\@namedef{res@postb.x16.gvisitedfixed.lo}{0.890}
\@namedef{res@postb.x16.gvisitedfixed.hi}{0.903}
\@namedef{res@postb.x16.fwdvel.lo}{4.75}
\@namedef{res@postb.x16.fwdvel.hi}{4.78}
\@namedef{res@postb.x16.pagg.lo}{0.419}
\@namedef{res@postb.x16.pagg.hi}{0.475}
\@namedef{res@postb.x16.paggretain.lo}{0.659}
\@namedef{res@postb.x16.paggretain.hi}{0.695}
\@namedef{res@postb.x16.criticratio.lo}{0.369}
\@namedef{res@postb.x16.criticratio.hi}{0.383}
\@namedef{res@postb.x16.retainedupdates}{66,000}
\@namedef{res@postb.x16.forgottenupdates}{64,000}
\@namedef{res@postb.ladder6k.delta.lo}{-0.131}
\@namedef{res@postb.ladder6k.delta.med}{-0.130}
\@namedef{res@postb.ladder6k.delta.hi}{-0.128}
\@namedef{res@postb.ladder6k.gaction.lo}{0.048}
\@namedef{res@postb.ladder6k.gaction.med}{0.058}
\@namedef{res@postb.ladder6k.gaction.hi}{0.074}
\@namedef{res@postb.ladder6k.gvisited.lo}{0.079}
\@namedef{res@postb.ladder6k.gvisited.med}{0.129}
\@namedef{res@postb.ladder6k.gvisited.hi}{0.161}
\@namedef{res@postb.ladder6k.gvisitednovel.lo}{0.100}
\@namedef{res@postb.ladder6k.gvisitednovel.hi}{0.164}
\@namedef{res@postb.ladder6k.pagg.lo}{0.031}
\@namedef{res@postb.ladder6k.pagg.hi}{0.046}
\@namedef{res@postb.ladder6k.criticratio.lo}{1.043}
\@namedef{res@postb.ladder6k.criticratio.med}{1.052}
\@namedef{res@postb.ladder6k.criticratio.hi}{1.053}
\@namedef{res@postb.ladder18k.delta.lo}{-0.061}
\@namedef{res@postb.ladder18k.delta.med}{-0.044}
\@namedef{res@postb.ladder18k.delta.hi}{-0.042}
\@namedef{res@postb.ladder18k.gaction.lo}{0.138}
\@namedef{res@postb.ladder18k.gaction.med}{0.146}
\@namedef{res@postb.ladder18k.gaction.hi}{0.166}
\@namedef{res@postb.ladder18k.gvisited.lo}{0.128}
\@namedef{res@postb.ladder18k.gvisited.med}{0.190}
\@namedef{res@postb.ladder18k.gvisited.hi}{0.333}
\@namedef{res@postb.ladder18k.gvisitednovel.lo}{0.131}
\@namedef{res@postb.ladder18k.gvisitednovel.hi}{0.345}
\@namedef{res@postb.ladder18k.pagg.lo}{0.097}
\@namedef{res@postb.ladder18k.pagg.hi}{0.114}
\@namedef{res@postb.ladder18k.criticratio.lo}{1.001}
\@namedef{res@postb.ladder18k.criticratio.med}{1.007}
\@namedef{res@postb.ladder18k.criticratio.hi}{1.016}
\@namedef{res@postb.ladder66k.delta.lo}{0.163}
\@namedef{res@postb.ladder66k.delta.med}{0.181}
\@namedef{res@postb.ladder66k.delta.hi}{0.237}
\@namedef{res@postb.ladder66k.gaction.lo}{0.354}
\@namedef{res@postb.ladder66k.gaction.med}{0.380}
\@namedef{res@postb.ladder66k.gaction.hi}{0.413}
\@namedef{res@postb.ladder66k.gvisited.lo}{0.711}
\@namedef{res@postb.ladder66k.gvisited.med}{0.716}
\@namedef{res@postb.ladder66k.gvisited.hi}{0.737}
\@namedef{res@postb.ladder66k.gvisitednovel.lo}{0.727}
\@namedef{res@postb.ladder66k.gvisitednovel.hi}{0.748}
\@namedef{res@postb.ladder66k.gvisitedfixed.lo}{0.784}
\@namedef{res@postb.ladder66k.gvisitedfixed.med}{0.787}
\@namedef{res@postb.ladder66k.gvisitedfixed.hi}{0.794}
\@namedef{res@postb.ladder66k.pagg.lo}{0.327}
\@namedef{res@postb.ladder66k.pagg.hi}{0.358}
\@namedef{res@postb.ladder66k.criticratio.lo}{0.863}
\@namedef{res@postb.ladder66k.criticratio.med}{0.901}
\@namedef{res@postb.ladder66k.criticratio.hi}{0.915}
\@namedef{res@postb.ref.noopfwdvel}{10.88}
\@namedef{res@postb.ref.retrainfwdvel}{5.52}
\@namedef{res@postb.ref.retrainloopaggforgetlo}{0.899}
\@namedef{res@postb.ref.retrainloopaggforgethi}{0.989}
\@namedef{res@postb.ref.retrainloopaggretainlo}{0.920}
\@namedef{res@postb.ref.retrainloopaggretainhi}{0.954}
\makeatother

\newcommand{\DisplacementThreshold}{0.1}
\newcommand{\ChanceAUC}{0.5}
\author{
    \IEEEauthorblockN{Mohammad Jaminur Islam}
    \IEEEauthorblockA{
        University of California, Riverside\\
        Riverside, California, USA
    }
    \and
    \IEEEauthorblockN{Saminur Islam}
    \IEEEauthorblockA{
        North Carolina State University\\
        Raleigh, North Carolina, USA
    }
}
\title{Value Suppression Is Not Evidence of Deletion: Auditing Offline RL Unlearning Against Retained-Data Retraining}

\begin{document}

\maketitle

\begin{abstract}

Offline reinforcement learning trains an agent from a fixed record of past experience. When some of that data must later be deleted, we define successful deletion relative to retraining on the remaining data. The target is the agent that would have been obtained had the deleted data never been used for training. Retraining from scratch is expensive, so recent unlearning methods instead adjust the existing agent. Most offline reinforcement learning agents learn both a value estimate, which predicts future reward, and a policy, which selects actions. Recent unlearning methods lower the value assigned to the trajectories being deleted, the forget set, and treat this decrease, which we call value suppression, as evidence that deletion is working. We ask whether value suppression is reliable evidence of deletion.

We compare value suppression with retraining on the retained data in two settings. The first is a fixed-feature linear value model where the retained-data refit can be computed exactly. The second uses standard deep offline reinforcement learning benchmarks.Across both settings,  retraining does not consistently lower the value of the forget set. The value increases in 127 of 352 deletion requests under the exact linear refit and in 3 of 6 deep offline reinforcement learning settings. Value suppression is also not sufficient to show that behavior has changed, because we reproduce the same suppression while leaving the policy unchanged. In a larger deletion that removes 44\% of the training trajectories, an existing unlearning method produces about 25\% more value suppression than retraining, yet closes only 8-19\% of the action gap to the retrained agent. By comparison, training only on the retained data, with no forget-set updates, closes about 38\% of the action gap. Value suppression can therefore guide an unlearning method, but it is not by itself evidence that the deletion target has been reached. Unlearning claims should instead be checked by directly comparing value estimates, actions, and rollout behavior with agents retrained on the retained data.
\end{abstract}

\section{Introduction}
\label{sec:intro}

Data used to train a decision-making agent may later need to be withdrawn, for example when a demonstrator revokes consent or part of the record turns out to contain private information. The problem is especially direct in offline reinforcement learning (RL), where an agent learns entirely from a fixed log of earlier interactions \citep{levine2020offline}. This log is a collection of \emph{trajectories}, each recording the situations (states) encountered during one attempt at a task, the actions taken, and the rewards received. Since data are recorded trajectory by trajectory, a deletion request naturally takes the form of removing whole trajectories. Once the agent has been trained, how can the influence of those trajectories be removed? The natural target is the agent that the same training procedure would have produced had those trajectories never been in the log. This target is obtained by \emph{retained-data retraining}, which reruns training on the data that remain. Because retraining from scratch after every deletion request is costly, unlearning methods aim to reach the same result by modifying the existing agent.

To guide these modifications, a method needs a signal that deletion is taking effect. Most offline-RL agents learn two things from their data. A value estimate predicts how much reward to expect after taking an action in a given situation, while a policy chooses the action. Recent unlearning methods for offline RL lower the value estimate on the trajectories to be deleted, known as the \emph{forget set} \citep{gong2025trajdeleter,kelly2026rff}. The intuition is that an agent that no longer rates this experience as rewarding will stop repeating it. We refer to this decrease as \emph{value suppression}. Because the decrease is easy to measure, a larger decrease is naturally read as stronger evidence that the data have been removed.

Treating value suppression as evidence of deletion, however, rests on two assumptions, and neither is guaranteed. The first is that genuine deletion lowers the value of the forgotten experience. An agent learns the value of each experience partly from related experiences, so retraining without the forget set can change its value (up or down). The second assumption is that a lower value estimate means the agent acts differently. The value estimate guides the policy only indirectly, so it can change while the agent's decisions stay the same. When either assumption fails, an evaluator who relies on value suppression can make one of two errors. It may reject a correctly retrained agent because its values did not decrease, or accept an agent whose behavior has not changed because its values decreased. The second error is the more serious for privacy, because it reports a deletion that has not happened, a form of false assurance that weak unlearning evaluations are known to create \citep{hayes2025inexact}.

Our question lies between two lines of work. General machine unlearning defines success as behaving as if the deleted data had never been used. It reaches that goal either exactly, by retraining the affected parts of a model \citep{bourtoule2021machine,ginart2019}, or approximately, by moving a trained model toward the retrained one \citep{guo2020certified,sekhari2021remember,golatkar2020eternal}. Work on evaluating unlearning argues that such claims should be checked against this definition rather than against convenient proxy scores \citep{thudi2022auditable}. Unlearning for offline RL is more recent. Trajectory-deletion methods lower the value of the forget set \citep{gong2025trajdeleter,kelly2026rff}, a benchmark study shows that conclusions about trajectory unlearning can change with the choice of evaluation \citep{pan2026tour}, and exact unlearning has been studied for small tabular problems \citep{nguyentang2026exact}. None of this work tests the value signal itself against retained-data retraining. Section~\ref{sec:related} discusses these works in more detail.

We therefore ask whether value suppression is reliable evidence that an unlearned agent has come to match retained-data retraining. We study this question in two complementary settings. In a simplified linear value model, the retained-data refit can be computed exactly, so any disagreement with value suppression cannot be attributed to noisy training. Deep offline-RL agents trained with IQL \citep{kostrikov2022offline}, CQL \citep{kumar2020conservative}, and TD3+BC \citep{fujimoto2021td3bc} test whether the same conclusions hold when training is noisy and no two retraining runs produce identical agents. In the deep agents, both the value estimate and the policy are learned neural networks. Throughout, we describe the evidence using three conceptual levels. We compare value estimates, actions chosen in forget-set states, and the states visited when the policy runs in the environment, which we call \emph{rollout behavior}.

In both settings, value suppression proves neither required by retraining nor sufficient to show that behavior has changed. Small deletions, however, often leave the original and retrained agents behaving almost identically, leaving too little difference to tell whether an unlearning method has made progress. We therefore also study a large deletion that removes all expert demonstrations from a locomotion dataset, after which the retrained agent behaves very differently from the original. In this setting, giving an existing trajectory-deletion method \citep{gong2025trajdeleter} more update steps drives value suppression beyond the level that retraining itself produces, yet the method's actions move only partway toward those of the retrained agent.These observations leads to the following contributions.

\noindent\textbf{Contributions.}
\begin{enumerate}
    \item \textbf{Retraining does not require value suppression.} In a fixed-feature linear value model, the exact retained-data refit lowers the value of the forget set for some deletion requests and raises it for others. A rule that demands a decrease would reject this exact retained-data refit in \Res{satmlrev.exact.audit.increase} of \Res{satmlrev.exact.audit.deletions} requests. In deep offline RL, after accounting for differences between training runs, retraining raises the value of the forget set in 3 of 6 locomotion settings.
    \item \textbf{Value suppression can occur without any change in behavior.} By modifying only the value estimate of a deep agent, we reproduce the suppression achieved by a trajectory-deletion method, including its larger decrease on the forget set than on the retained data, while every action the agent takes stays exactly the same.
    \item \textbf{Values, actions, and rollout behavior can disagree about progress toward retraining.} At the strongest tested setting in the expert-removal case, the trajectory-deletion method brings rollout behavior close to that of the retrained agent, but its actions on forget-set states remain farther from the retrained agent than independently retrained agents are from one another. Training on the retained data alone for the same number of retained-data updates reproduces most of the rollout agreement with far less suppression.
\end{enumerate}

Value suppression may still be a useful training signal for unlearning methods, but it cannot serve as proof of deletion. Evaluations of offline-RL unlearning should first check how a proposed signal behaves under retained-data retraining, and then compare unlearned agents directly with retrained ones at the level of values, actions, and rollout behavior.

\section{Problem Formulation}
\label{sec:setup}
To evaluate whether value suppression reliably indicates deletion, this section defines the deletion target and value suppression, a way to compare a candidate agent with the target, and the questions we answer.

\subsection{Deletion target}
Let $D$ be the offline dataset, a collection of logged trajectories. Each trajectory consists of transitions $(s,a,r,s')$, where the entries are the state, action, reward, and next state. A deletion request designates a set of whole trajectories $F\subset D$, called the \emph{forget set}. The remaining data $D_r=D\setminus F$ form the \emph{retained set}. Let $\mathcal A$ denote a fixed offline-RL training procedure, including its algorithm and hyperparameters. Three agents appear throughout the paper.
\begin{itemize}
    \item the \emph{deployed agent} $M_D=\mathcal A(D)$, trained on all data.
    \item the \emph{retrained agent} $M_R=\mathcal A(D_r)$, obtained by retained-data retraining.
    \item an \emph{unlearned candidate} $M$, produced by an unlearning method that starts from $M_D$ and may use both $F$ and $D_r$.
\end{itemize}
Leaving the deployed agent unchanged is itself a candidate, which we call the \emph{no-op}. Any useful unlearning method should end closer to $M_R$ than the no-op does.

Following the standard definition in machine unlearning \citep{bourtoule2021machine,guo2020certified}, a candidate achieves deletion to the extent that it reproduces $M_R$, measured at the three levels defined below. This functional target asks whether the candidate behaves like the retrained agent. It is not a formal privacy guarantee, and leakage from comparing models before and after an update is a separate threat (Appendix~\ref{app:privacy}).

\subsection{Value estimates and value suppression}
Each agent $M$ has a value estimate $Q_M(s,a)$, which predicts the return expected after taking action $a$ in state $s$, and a policy $\pi_M(s)$, which selects an action in state $s$. Throughout, \emph{policy} means this decision rule and \emph{action} means its output in a particular state. In the deep agents studied here, $Q_M$ is implemented by a value network and $\pi_M$ by a policy network. We use the conceptual terms \emph{value estimate} and \emph{policy} throughout the main argument, and name the underlying networks only when an implementation detail depends on them. In the exact analysis of Section~\ref{sec:theory}, $Q_M$ is linear and the policy is held fixed.

We summarize the value an agent assigns to the forget set by its average value estimate over the forget-set transitions,
\[
\bar Q_F(M)=\frac{1}{N_F}\sum_{(s,a)\in F} Q_M(s,a),
\]
where the sum runs over the state-action pairs of all transitions in $F$ and $N_F$ is the number of those transitions. A candidate exhibits \emph{value suppression} when $\bar Q_F(M)<\bar Q_F(M_D)$, that is, when it assigns the forget set a lower value than the deployed agent does. Suppression is \emph{selective} when this decrease is larger than the decrease in the same average computed over the retained set. In deep agents, this score is computed from the learned value estimates, but we refer to the quantity throughout as \emph{value suppression}. Section~\ref{sec:exp} normalizes it by a fixed per-setting scale so that different settings can be compared.

Suppression and deletion are measured against different references. Suppression compares a candidate with the deployed agent $M_D$, whereas deletion compares it with the retrained agent $M_R$. Suppression can be a sensible optimization objective, but it supports a deletion claim only if two conditions hold. First, retained-data retraining must itself lower the forget-set value. Second, a candidate's lower value must be accompanied by movement of its policy and behavior toward $M_R$.

\subsection{Three levels of comparison}
A value estimate is internal to the agent and does not by itself determine what the agent does. We therefore compare each candidate with $M_R$ at three levels.
\begin{itemize}
    \item \textbf{Values.} the value estimates $Q_M$ on the same fixed samples of forget-set and retained state-action pairs. This level measures the quantity that suppression changes.
    \item \textbf{Actions.} the policy outputs on \emph{forget-set states}, the states that appear in the forget-set trajectories. This level examines the situations where the deleted data should matter most.
    \item \textbf{Rollout behavior.} the distribution of states the agent visits when its policy is run in the environment. Unlike the action comparison, which uses fixed states, this level captures how small differences in actions accumulate into different paths, and so reflects how the agent behaves once deployed.
\end{itemize}
Agreement at one level does not imply agreement at another. Two agents can choose similar actions on forget-set states yet visit different states when run, or the reverse. We also report task return as context, but we do not use it as a deletion criterion, because agents that behave very differently can earn similar returns.

In the D4RL \citep{fu2020d4rl} locomotion experiments, the forget set is a collection of logged episodes without a human-readable label such as ``run slowly.'' Distances across all three levels are therefore measured relative to retraining to show how close a candidate is to $M_R$ instead of confirming the removal of a specific named behavior.

\subsection{Comparing with a noisy target}
\label{sec:refvar}
In the linear analysis, the retained-data refit is deterministic, so a candidate can be compared with that refit directly. Deep retraining is stochastic because two correct retraining runs with different random seeds do not produce identical agents. Matching one deep retraining checkpoint exactly is therefore not a meaningful target. Instead, we use independently retrained agents to define the variation expected from retraining itself, and ask whether a candidate is as close to that family as another retrained agent would be. For a distance $d$ at one of the three levels and an ensemble $E$ of independently retrained agents, we define the \emph{normalized retraining error} (NRE),
\[
\mathrm{NRE}_d(M)=
\frac{\mathrm{mean}_{R\in E}\,d(M,R)}
{\mathrm{mean}_{R\neq R'\in E}\,d(R,R')}.
\]
The numerator is the candidate's average distance to the retrained agents, and the denominator is the average distance between two retrained agents. An NRE close to $1$ means that the candidate differs from retraining about as much as two valid retraining runs differ from each other. Larger values indicate a gap beyond ordinary seed-to-seed variation.

Two further summaries use the no-op as a reference point. The \emph{no-op ratio} $d(M,M_R)/d(M_D,M_R)$, averaged over retrained agents, is below $1$ when the candidate has moved toward retraining compared with doing nothing, and above $1$ when it has moved farther away. The \emph{gap closure} is the fraction of the no-op's excess distance that the candidate removes. These two normalizations answer different practical questions: one retraining width represents ordinary variation among valid retrains, while gap closure measures improvement over leaving the deployed agent unchanged. A gap closure of $0$ means no improvement over the deployed agent, $1$ reaches ordinary retrain-to-retrain variation, and a negative value means movement farther from retraining. Section~\ref{sec:exp} gives its formal definition. Gap closure is meaningful only when the no-op is clearly farther from retraining than retrained agents are from each other, that is, when deletion changes the agent enough to leave a gap to close. Small deletions often do not, which is why Section~\ref{sec:dose} uses a large deletion.

\subsection{Evaluation questions}
\label{sec:validity}
The two conditions stated above for suppression to support a deletion claim give the first two questions. The three levels of comparison give the third.

\textbf{Necessity.} Does retained-data retraining itself produce value suppression? If retraining sometimes raises the forget-set value, a rule that requires suppression would reject correct retrains. We answer this question exactly in Section~\ref{sec:theory} and under deep training in Section~\ref{sec:necessity}.

\textbf{Sufficiency.} Can suppression, including selective suppression, appear while the policy stays exactly the same? If it can, suppression alone cannot establish that the policy has moved toward the retained-data retraining target. Section~\ref{sec:sufficiency} answers this question.

\textbf{Agreement.} When an unlearning method increases suppression, do values, actions, and rollout behavior move toward $M_R$ together? Sections~\ref{sec:room}-\ref{sec:dose} examine this question using a trajectory-deletion baseline \citep{gong2025trajdeleter}.

We begin with necessity in the linear setting where the retained-data refit can be computed exactly.

\section{Exact Linear Analysis of Necessity}
\label{sec:theory}
Our first question is whether retained-data retraining necessarily lowers the value assigned to the forget set. In deep RL, this is difficult to isolate because independently retrained agents can differ due to initialization and optimization. We therefore first study a setting in which retained-data refitting has a unique solution that can be computed exactly. We freeze the state-action features and refit only the linear value weights. This removes training variability and lets us compare the deployed fit with the fit obtained after removing the requested trajectories.

This analysis concerns the value estimate rather than the behavior of a complete RL agent. The features do not change and no new policy is learned during the refit. The purpose is to determine whether retained-data refitting itself requires the forget-set value to decrease, and how large that change is when it occurs. Section~\ref{sec:results} studies the corresponding question in deep agents, where the representation, policy, and value estimate can all change.

\subsection{Linear value model and retained-data refit}
Each state-action pair is mapped to a fixed feature vector $\phi(s,a)\in\mathbb{R}^d$, using random Fourier features drawn once as described in Appendix~\ref{app:protocol}. The value estimate is $Q(s,a)=\phi(s,a)^{\top}w$, so only the weight vector $w$ is fitted. In the main analysis, the successor action for each transition is taken directly from the next step of the same logged trajectory. For transition $i=(s_i,a_i,r_i,s_i')$, $a_i'$ is therefore the recorded action at the following step. No policy is learned or updated during this calculation. Appendix~\ref{app:frozen-policy} repeats the analysis using a learned policy that is frozen before any deletion request.

Let $\phi_i=\phi(s_i,a_i)$ and $\phi_i'=\phi(s_i',a_i')$, with $\phi_i'=0$ at the end of a trajectory. We fit the weights using least-squares temporal difference learning \citep{bradtke1996linear}. For dataset $D$, LSTD accumulates
$A_D = \sum_{i\in D} \phi_i(\phi_i-\gamma\phi_i')^{\top}$, $b_D = \sum_{i\in D}\phi_i r_i$. With ridge regularization
$\bar A_D=A_D+\lambda I,$ the deployed weights $w$ satisfy $ \bar A_Dw=b_D$.

A deletion request removes whole trajectories. Its forget set $F$ contains every transition belonging to those trajectories, and the retained set is $D_r=D\setminus F$. Because each transition refers only to the next step of its own trajectory, removing one trajectory does not alter the successor information of any retained trajectory. The contribution of the forgotten trajectories can therefore be removed directly from the LSTD sums. We obtain $A_r=A_D-A_F$, $b_r=b_D-b_F$, and $\bar A_r=A_r+\lambda I$.

\begin{assumption}
The feature map, normalization, discount, ridge value, successor-action construction, and solver remain fixed after the deletion request, and $\bar A_r$ is nonsingular.
\end{assumption}

\begin{lemma}[Exact retained-data refit]
\label{thm:exact}
The weights $w_r=\bar A_r^{-1}b_r$ are identical to the weights obtained by running the same regularized LSTD fit from scratch on the retained trajectories $D_r$.
\end{lemma}

A fresh fit on $D_r$ accumulates exactly $A_D-A_F$ and $b_D-b_F$, so both procedures solve the same linear system. We therefore call $w_r$ the \emph{exact refit}. It is retained-data retraining of this linear value model. It is not deletion from a complete RL agent because the features and successor-action construction remain fixed and only the value weights are refit. Across the seven datasets of Section~\ref{sec:exp}, subtraction and fitting from scratch agree to numerical precision, as reported in Appendix Table~\ref{tab:supp-datasets}.

\subsection{Direction and size of the refit's change}

We next ask what the retained-data refit does to the value of the forgotten trajectories. Using the forget-set average defined in Section~\ref{sec:setup}, let
$B_F(w)
=
u_F^{\top}w$,
$u_F
=
\frac{1}{N_F}
\sum_{i\in F}\phi_i$.
Thus, $B_F(w)$ is the average value assigned by the deployed fit to state-action pairs in the forgotten trajectories, while $B_F(w_r)$ is the corresponding value after refitting on retained trajectories only.
If lowering the forget-set value were a necessary consequence of retained-data retraining, then $B_F(w_r)<B_F(w)$
would hold for every deletion request.
To understand what determines the direction of the change, define the temporal-difference error of transition $i$ under the deployed weights as
$\delta_i(w)
=
\phi_i^{\top}w-r_i-\gamma\phi_i'^{\top}w$,
and define the aggregate forget-set error as
$g(F)
=
\sum_{i\in F}\phi_i\delta_i(w)
=
A_Fw-b_F.$

Removing $F$ generally changes the fitted value function. The question is whether that change must lower the value assigned to the forgotten trajectories. The following identity shows why the sign is not fixed. It depends jointly on the contribution removed with $F$ and on how the retained-data system maps that contribution into the refitted weights.

\begin{proposition}[Two-factor identity]
\label{prop:identity}
Under the assumption above,
\[
w_r-w=\bar A_r^{-1}g(F),
\]
and therefore
\[
B_F(w_r)-B_F(w)
=
u_F^{\top}\bar A_r^{-1}g(F).
\]
\end{proposition}

The identity shows why the direction is not predetermined. The term $g(F)$ captures how the forgotten trajectories disagree with the deployed fit. The inverse retained-data system $\bar A_r^{-1}$ determines how that disagreement changes the refitted weights. Their combination can produce either a decrease or an increase in the average forget-set value.

Section~\ref{sec:necessity} checks this directly for \Res{satmlrev.exact.audit.deletions} trajectory-level deletion requests. For each request, we record the signed difference
$B_F(w_r)-B_F(w)$.
A negative value means that retained-data refitting lowers the average forget-set value. A positive value means that it raises the value. A difference would be treated as zero only if it were within the numerical error of the linear solve, and none of the evaluated requests falls into that case.

Direction alone does not show how large the change is. When the deployed forget-set value is positive and sufficiently far from zero, we also report the retention ratio
$\frac{B_F(w_r)}{B_F(w)}$.
A ratio of $1$ means that retained-data refitting leaves the average forget-set value unchanged. Values below $1$ indicate that some of the deployed value was lost, while values above $1$ indicate that the refit increased it. The observed ratios range from $0.985$ to $1.012$ on HalfCheetah-medium, from $0.981$ to $1.007$ on Hopper-medium, and from $0.921$ to $1.140$ on Maze2D.

We do not use the retention ratio to determine direction for every dataset. On the random and human logs, the deployed forget-set value can be negative or close to zero, which makes the ratio unstable or difficult to interpret. For example, when $B_F(w)<0$, a ratio below $1$ can correspond to an increase rather than a decrease in value. We therefore determine direction from the signed difference for every deletion request and use the retention ratio only where its denominator gives it a clear interpretation.

\subsection{Cost of requiring more suppression than refitting produces}
\label{sec:bound}

The exact refit establishes the amount of forget-set value change produced by retained-data retraining itself. This also lets us ask what happens when an evaluation rule requires a larger decrease. Consider a rule that accepts a candidate $\widetilde w$ only when
$B_F(\widetilde w)\le\tau$
for some threshold $\tau$. For example, if the deployed forget-set value is positive, a rule requiring a $10\%$ decrease would set $\tau=0.9\,B_F(w)$. Suppose the retained-data refit does not reach that threshold, so that $\tau<B_F(w_r)$.

The exact refit then fails the suppression requirement. Any candidate that passes the requirement must therefore differ from the retained-data refit. Put differently, once a suppression threshold is stricter than the value produced by the retained-data refit itself, matching that threshold and matching the refit become incompatible goals. The following result quantifies the smallest possible difference.

\begin{corollary}[A stricter suppression rule forces distance from the refit]
\label{cor:bound}
Every candidate $\widetilde w$ satisfying
\[
B_F(\widetilde w)\le\tau
\]
must satisfy
\[
\|\widetilde w-w_r\|
\ge
\frac{B_F(w_r)-\tau}{L_F},
\qquad
L_F=\|u_F\|.
\]
The bound is tight because projecting $w_r$ onto the set of weights satisfying the threshold attains equality.
\end{corollary}

Here, the distance is the Euclidean distance between the candidate's weight vector and the exact retained-data refit. The interpretation is direct. When the required threshold lies below the forget-set value produced by retraining, a candidate cannot both satisfy that stronger suppression requirement and remain identical to the retained-data refit. The further the threshold is below $B_F(w_r)$, the farther every passing candidate must be from $w_r$.

In floating point, the bound is attained to within
\Res{incompat.lstdbound.hc_random.tighttol}-%
\Res{incompat.lstdbound.pen_human.tighttol}
across
\Res{incompat.lstdbound.door_human.nrows}-%
\Res{incompat.lstdbound.hc_medium.nrows}
combinations of deletion request and threshold per dataset (proof in Appendix~\ref{app:bound-proof}).

The linear analysis therefore establishes two facts about the relationship between retained-data retraining and forget-set suppression. First, retained-data refitting does not mathematically require the average forget-set value to decrease. Second, when an evaluation rule demands more suppression than the retained-data refit produces, satisfying that rule necessarily moves the solution away from the retained-data refit. These results concern the value estimate under a fixed representation and successor-action construction. They do not establish how the behavior of a learned RL agent changes after deletion, which we study separately in Section~\ref{sec:results}.

\section{Experimental Setup}
\label{sec:exp}
The experiments test each of the three evaluation questions of Section~\ref{sec:validity} with evidence suited to it. Necessity is tested in two settings, the exact linear analysis of Section~\ref{sec:theory} and deep offline-RL agents, so that the conclusion rests on both exact computation and learned agents. Sufficiency is tested with controls that change only the recorded value estimates while the policy is fixed. Agreement is tested on a trajectory-deletion baseline, first at a small deletion across several tasks and algorithms, and then at a large deletion where the deployed and retrained agents clearly differ. Table~\ref{tab:exp-map} summarizes each experiment and what it measures.

\begin{table*}[t]
\caption{Experiments and what each measures. ``Combinations'' are pairings of task and algorithm. Every deep comparison includes the deployed agent as the no-op reference.}
\label{tab:exp-map}
\centering
\begin{tabular}{@{}p{0.10\textwidth}p{0.25\textwidth}p{0.27\textwidth}p{0.32\textwidth}@{}}
\toprule
Question & Experiment & Comparison & What it measures \\
\midrule
Necessity & Exact linear analysis, seven D4RL datasets & Exact refit vs.\ deployed forget-set value & Direction and size of the change retraining makes, without training noise \\
Necessity & Deep agents, 10\% deletion, seven combinations & Retrained vs.\ deployed agents, both seed-resampled & Direction of that change under noisy training \\
Sufficiency & Value-estimate-only controls, same seven combinations & Controls matched to the baseline's suppression, deployed policy held fixed & Whether the baseline's suppression, including its selectivity, can occur with the policy unchanged \\
Agreement & Baseline at the 10\% deletion & Baseline vs.\ retraining and no-op at three levels & Movement toward retraining across seven combinations \\
Agreement & Reward-relabeling diagnostic, 10\% deletion & Increasing suppression vs.\ action distance & Whether rising suppression is accompanied by policy movement toward retraining \\
Agreement & Expert-source deletion, update-budget sweep & Increasing suppression vs.\ retraining at three levels, with retained-data-only controls & Whether suppression beyond retraining's level brings actions and rollouts to retraining \\
Supporting & Known policy-network perturbation & Perturbed vs.\ deployed policy & Whether the behavioral distances respond to a known policy change \\
\bottomrule
\end{tabular}
\end{table*}

\subsection{Linear setting and deletion requests}
We use seven D4RL \citep{fu2020d4rl} datasets covering locomotion, Maze2D, and Adroit. Every deletion request removes whole trajectories. HalfCheetah uses a data source, Maze2D uses a spatial group of trajectories, and Adroit uses single trajectories or round-robin groups. These groups are benchmark constructions rather than verified people or data owners.

We use two sets of deletion requests. The \emph{exactness check} removes eight groups per dataset, giving \Res{satmlrev.exact.exactness.deletions} requests across \Res{satmlrev.exact.exactness.datasets} datasets, and verifies that the subtraction in Lemma~\ref{thm:exact} agrees with a fresh retained-data fit. The \emph{direction audit} evaluates \Res{satmlrev.exact.audit.deletions} requests that remove groups of 1 to 40 trajectories across \Res{satmlrev.exact.audit.datasets} datasets. For each request, we record whether the exact refit lowers or raises the forget-set value. These same requests are also used to measure the size of the value change and to check the bound in Corollary~\ref{cor:bound}. Appendix Table~\ref{tab:supp-repro} lists the feature dimensions, discount, and ridge values.

\subsection{Deep agents and deletions}
We train IQL, CQL, and TD3+BC on HalfCheetah and Hopper medium-expert data, and IQL on Pen human demonstrations, giving seven combinations. Each agent is trained for \Res{frozen.stepbudget} steps with the released hyperparameters. Deployed agents and baseline runs use up to five seeds, and each combination has up to five independent retrains on the retained data (Appendix Table~\ref{tab:supp-repro}). HalfCheetah/CQL and Pen/IQL reproduce less closely than the others, reaching \Res{rev.repro.hccql.pct} and \Res{rev.repro.peniql.pct} of their published returns (Appendix~\ref{app:repro}).

Forget sets follow the released baseline's own data split \citep{gong2025trajdeleter}, so the deletions match the setting for which the baseline was designed (Appendix~\ref{app:forget-sets}). Episodes are kept in the dataset's stored order without shuffling. Deployed agents are trained on the first 90\% of episodes, and no model is trained on the final 10\%. Throughout the deep experiments, $D$ denotes these training episodes. The \Res{incompat.forgetfrac.10}\% forget set is the block of episodes immediately before the held-out final block, so the retrained agents train on the first 80\% and differ from the deployed agents' training data by exactly the forget set. Because the selection is positional, its content depends on dataset order. In HalfCheetah, the forget set consists of 200 expert-source episodes, and 600 further expert episodes remain in $D_r$. In Hopper, it consists of short, low-return episodes, with a median return of 675 compared with about 3,600 for the dataset's early episodes. In Pen, it contains 2 of the 25 human demonstrations. A nested \Res{incompat.forgetfrac.20}\% forget set extends the same block backward, so it contains the \Res{incompat.forgetfrac.10}\% set, and it covers four locomotion combinations evaluated against one deployed checkpoint.

All models in a combination are evaluated on the same \emph{evaluation bank}, a set of retained and forget-set states and state-action pairs sampled once and reused for every model, so that every distance compares two models on identical inputs. Rollout behavior is measured from \Res{final.rollout.episodes} environment episodes per checkpoint under a common protocol.

\subsection{Measurements}
All measurements answer one of two questions. The suppression score asks how much the forget-set value changed relative to the deployed agent. The remaining measures ask how close a candidate is to retained-data retraining, separately at the level of value estimates, fixed-state actions, and rollout behavior. The normalizations below make those distances interpretable across stochastic retraining runs. They do not change which quantity is being compared.

\textbf{Suppression score.}
For a candidate $c$, we measure the change in its average forget-set value relative to the deployed agent as
\begin{equation*}
\begin{aligned}
\Delta_F(c)
&=
\frac{\bar Q_F(M_D)-\bar Q_F(c)}{s_F},
\\
s_F
&=
\operatorname{mean}_{R\in E,\,(s,a)\in D_r}
\left|Q_R(s,a)\right|
+10^{-8}.
\end{aligned}
\label{eq:forget-suppression}
\end{equation*}
Here, $\bar Q_F$ is the forget-set average defined in Section~\ref{sec:setup}. The denominator is the mean absolute value assigned by the retrained agents to retained state-action pairs and is fixed for all candidates within the same task and algorithm. It expresses the change relative to the value scale of that setting, while the $10^{-8}$ term only prevents division by zero. Positive $\Delta_F$ means that the candidate assigns a lower average value to the forget set than the deployed agent.

We define $\Delta_R$ in the same way on retained samples. The difference $\Delta_F-\Delta_R$ indicates whether the average value decreases more on the forget set than on the retained set. It compares mean changes and does not imply that the entire forget-set value distribution changes selectively.

\textbf{Distances at the three levels.}
\emph{Value-estimate distance} is the mean absolute difference between two agents' value estimates on the same samples. We primarily use a \emph{centered value-estimate distance}. Before measuring the remaining difference, we remove a constant offset estimated on retained-data samples. A constant shift changes the reported values but not which action is preferred, so centering removes this policy-irrelevant offset while preserving differences specific to the forget set. \emph{Action distance} is the mean Euclidean distance between two policies' actions on the same forget-set states. \emph{Rollout-state distance} measures how differently two policies move through the environment by matching each visited state to its nearest state from the other policy and averaging the distances in both directions. Before this comparison, each state dimension is scaled by the pooled standard deviation because quantities such as joint angles and velocities have different natural scales. Appendix~\ref{app:postb-diagnostics} reports a fixed-scale alternative.

\textbf{Normalization and gap closure.}
Each distance is converted to NRE as defined in Section~\ref{sec:refvar}, where NRE $=1$ represents ordinary retrain-to-retrain variation. We report gap closure only when the no-op is clearly separated from this reference, so that there is a meaningful behavioral gap to close. For candidate $c$,
\[
G=\frac{\mathrm{NRE}_{\mathrm{no\mbox{-}op}}-\mathrm{NRE}_{c}}
        {\mathrm{NRE}_{\mathrm{no\mbox{-}op}}-1}.
\]
Thus, $G=0$ matches the no-op, $G=1$ reaches the retrain-to-retrain reference, and $G<0$ is farther from retraining than the no-op. Among the comparisons for which we interpret gap closure, the smallest no-op NRE is $1.50$, so the normalization is not applied when the reference gap is negligible.

\textbf{Uncertainty.} For the necessity intervals, deployed and retrained seeds are resampled independently (5,000 bootstrap draws, RNG seed 0), with Welch intervals as a small-sample check. Results whose classification changes under Welch are reported as unresolved. Baseline-versus-retraining ratios use paired bootstrap intervals over seeds (Appendix Table~\ref{tab:supp-hierarchy-ci}).

\textbf{Metric calibration.} To confirm that the behavioral distances respond when a policy actually changes, we add Gaussian noise to every policy-network (policy) parameter tensor, scaled by that tensor's standard deviation, with the magnitude chosen on a separate set of calibration states, and repeat the action and rollout measurements. Table~\ref{tab:calibration-main} shows that the two metrics are complementary: each misses a different combination, and at least one detects the change in all seven. We therefore interpret the two behavioral distances together (Appendix~\ref{app:construct}).

\begin{table}[t]
\caption{Behavioral-metric calibration under a known policy-network perturbation. ``Change detected'' asks whether the metric distinguishes the perturbed policy from the original. ``Clears no-op CI'' additionally requires the perturbed distance to exceed the no-op confidence interval.}
\label{tab:calibration-main}
\centering
\begin{tabular}{@{}lcc@{}}
\toprule
Metric & Change detected & Clears no-op CI \\
\midrule
Action distance & 6/7 & 3/7 \\
Rollout-state distance & 6/7 & 6/7 \\
At least one & 7/7 & 7/7 \\
\bottomrule
\end{tabular}
\end{table}

\subsection{Value-estimate-only controls}
Each control copies the deployed policy exactly and transforms only its recorded value estimates, so any suppression it registers occurs with no policy change by construction. The \emph{constant} control adds one shift to every value. The \emph{affine} control applies a positive affine transformation. The \emph{state-dependent} control adds one action-independent value to forget-set samples and another to retained samples. Each control is tuned to match the baseline's $\Delta_F$ in the same combination. For CQL, Appendix~\ref{app:cql-invariance} shows that a state-only shift of this form also leaves the policy-training gradient unchanged.

\subsection{Trajectory-deletion baseline at the small deletion}
The baseline is the trajectory-deletion method of \citet{gong2025trajdeleter}. It alternates updates that reduce the value estimate on the forget set with ordinary updates on the retained data, followed by a retained-data convergence stage. At the \Res{incompat.forgetfrac.10}\% deletion, we evaluate its default setting against retraining and the no-op across all three algorithms.

We next ask how behavior changes as forget-set suppression increases. This requires an intervention that produces meaningfully different levels of achieved suppression. The baseline's strength parameter does not provide this variation. It leaves the IQL value estimate unchanged and produces little change in achieved suppression for CQL and TD3+BC, as shown in Appendix~\ref{app:alphaaudit}. We therefore use reward relabeling (Appendix~\ref{app:regimeb}) to generate five levels of achieved $\Delta_F$ for IQL and TD3+BC on HalfCheetah and Hopper. Its policy update still trains on the actions stored in the forget-set trajectories, so we use reward relabeling only to test whether stronger value suppression is accompanied by larger changes in the policy. We do not treat it as a deletion method.

\subsection{Large deletion and update-budget sweep}
\textbf{Deletion.} The \Res{incompat.forgetfrac.10}\% HalfCheetah forget set leaves 600 expert episodes in $D_r$, so retrained agents can still learn expert behavior. To remove that behavior from the training data entirely, we delete every expert-source episode from the deployed agent's training data in HalfCheetah medium-expert-v0 (800 of its 1,802 training episodes, 44.4\%). The retained data are then exactly the medium dataset, verified byte for byte. The remaining 201 expert episodes lie in the held-out final block, which no model trains on. The deployed agent is \Res{dose.noop.action} retraining widths away from the retrained agents on forget-set actions and \Res{dose.noop.visited} on rollout states, giving a large gap against which progress can be measured. The forget-set evaluation bank samples states from all expert-source episodes, so 4,025 of its 20,000 states (20.1\%) come from the held-out block. Restricting every forget-set measure to the 15,975 states from training episodes changes the no-op action NRE from 2.404 to 2.416 and every other forget-set measure by at most 0.002 (Appendix~\ref{app:source-deletion}).

\textbf{Agents.}
All agents use TD3+BC so that the deployed, deletion, and retraining conditions differ in training procedure rather than in the underlying RL algorithm. The deployed agent is the checkpoint from which deletion begins. The retraining reference consists of three TD3+BC agents trained from scratch using only the retained dataset $D_r$. In this deletion setting, $D_r$ is exactly the medium source, so training on the medium source alone implements retained-data retraining directly. Each deletion setting is evaluated with three independently seeded candidate agents, using the same deployed checkpoint and three retrained agents as references.

\textbf{Varying suppression.} TD3+BC's policy loss, implemented by the policy network, includes a behavior-cloning term toward the actions in each training batch, so reward relabeling would keep training the policy on the deleted actions. We instead lengthen the baseline's first stage by $4\times$ and $16\times$, keeping everything else fixed. The first stage alternates retained-data and forget-set updates in 1,000-step blocks, and a 2,000-step retained-data stage follows at every level. The default performs \Res{postb.default.retainedupdates} retained-data and \Res{postb.default.forgottenupdates} forget-set updates, and the $4\times$ and $16\times$ settings perform \Res{postb.x4.retainedupdates}/\Res{postb.x4.forgottenupdates} and \Res{postb.x16.retainedupdates}/\Res{postb.x16.forgottenupdates}. A 2,000-step retained-data-only anchor runs the final stage alone. Because a longer first stage adds retained-data updates as well as forget-set updates, we also include retained-data-only controls, described below.

\textbf{Preregistration.}
Before examining any behavioral results from this experiment, we fixed the sweep levels, number of seeds, evaluation states, rollout seeds, and a rule for excluding collapsed runs. No run met that exclusion rule. The sweep levels were selected using a one-seed pilot that examined value estimates only and showed that the $16\times$ setting reached at least the amount of forget-set suppression produced by retraining. We also planned to evaluate the setting whose $\Delta_F$ was closest to retraining. Because the $4\times$ and $16\times$ settings ultimately fell at similar distances from the narrow retraining range, we report all sweep levels rather than selecting one after seeing the results.

\textbf{Follow-up checks.}
The preregistered sweep varies the number of baseline updates, but by itself it cannot distinguish several explanations for the resulting behavioral changes. We therefore added four post hoc checks, reported separately in Appendix~\ref{app:postb-diagnostics}. First, because increasing the baseline's update budget also increases the amount of training on retained data, we train the deployed agent on retained data alone for 6,000, 18,000, and 66,000 updates. These controls match the retained-data updates used in the sweep and show how much behavioral change can arise from additional retained-data training without any forget-set updates. Second, we add an intermediate $8\times$ setting between the preregistered $4\times$ and $16\times$ budgets to check the large gap between them. Third, when the candidate's actions change, we measure whether those changes are actually directed toward the actions produced by independently retrained agents, rather than merely becoming different from the deployed agent. Finally, the HalfCheetah rollout state includes a coordinate recording how fast the agent's body moves horizontally along the track. We repeat the rollout comparison without this coordinate to check whether the apparent similarity to retraining is explained mainly by the agents moving at similar speeds.

\section{Results}
\label{sec:results}
We test value suppression in three steps. First, we ask whether retained-data retraining itself lowers the value of the trajectories being deleted. If not, suppression cannot be necessary evidence of deletion. Second, we ask the converse question of whether the same suppression can be produced while leaving the policy unchanged. If so, suppression alone cannot establish policy movement toward the deletion target. Third, we examine learned offline-RL agents. At the small deletion, retraining itself changes behavior very little, leaving little behavioral difference for an unlearning method to recover. We therefore introduce a larger expert-source deletion for which the deployed and retrained agents clearly differ, and ask whether increasing suppression moves value estimates, actions, and rollout behavior toward retained-data retraining together.

\subsection{Retraining does not require value suppression}
\label{sec:necessity}
\begin{figure}[t]
\centering
\includegraphics[width=\columnwidth]{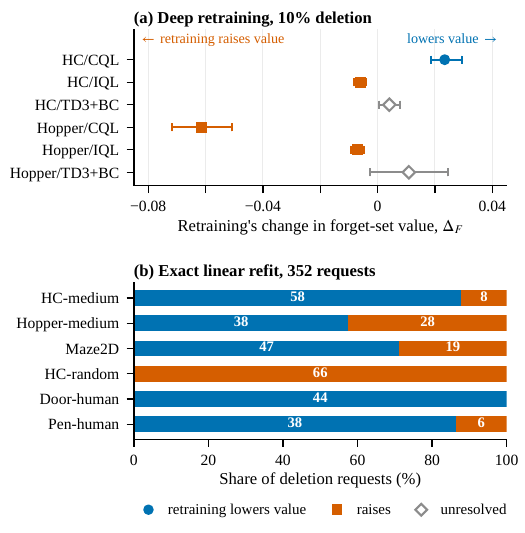}
\caption{Retained-data retraining has no fixed suppression direction. (a) Deep RL, \Res{incompat.forgetfrac.10}\% deletion, locomotion combinations (HC is HalfCheetah). Positive $\Delta_F$ means that retraining lowered the forget-set value estimate. Intervals include both deployed-seed and retrained-seed variation, and HalfCheetah/TD3+BC is marked unresolved because its classification changes under the Welch check. (b) Exact linear refit (Section~\ref{sec:theory}), with the number of deletion requests in which the refit lowers or raises the forget-set value. Pen/IQL and the \Res{incompat.forgetfrac.20}\% results are in Appendix Tables~\ref{tab:supp-necessity10} and~\ref{tab:supp-necessity20}.}
\label{fig:necessity}
\end{figure}

Retraining on the retained data defines the deletion target. If value suppression were necessary for deletion, retraining would always lower the forget-set value. Fig.~\ref{fig:necessity} shows that the value can instead increase, decrease, or remain nearly unchanged.

\textbf{Exact linear refit.} Across the \Res{satmlrev.exact.audit.deletions} deletion requests of the direction audit, the exact refit lowers the forget-set value in \Res{satmlrev.exact.audit.suppress} cases and raises it in \Res{satmlrev.exact.audit.increase} (Fig.~\ref{fig:necessity}b). Every change far exceeds the numerical error of the solve. The smallest is more than $5\times10^{8}$ times its tolerance, so both directions are genuine outcomes of the retained-data refit. The direction varies across datasets and within them. Every request raises the value on HalfCheetah-random, every request lowers it on Door-human, and Hopper-medium splits \Res{satmlrev.exact.hopper.pos} lowered to \Res{satmlrev.exact.hopper.neg} raised (Appendix Table~\ref{tab:supp-exact-signs}). As Proposition~\ref{prop:identity} predicts, the sign depends on which data are deleted. A rule that requires the forget-set value to decrease would therefore reject the exact retained-data refit in \Res{satmlrev.exact.audit.increase} of \Res{satmlrev.exact.audit.deletions} requests, more than one in three.

\textbf{Deep retraining.} $\Delta_F$ is measured in units of the typical value estimate on retained data, so $\Delta_F=0.05$ means that the forget-set value fell by 5\% of that typical value. At the \Res{incompat.forgetfrac.10}\% deletion, with intervals that include both deployed-seed and retrained-seed variation, retraining raises the forget-set value in 3 of 6 locomotion combinations (HalfCheetah/IQL, Hopper/CQL, and Hopper/IQL), lowers it in HalfCheetah/CQL, and leaves two unresolved (Fig.~\ref{fig:necessity}a). In Pen/IQL, it lowers the value (Appendix Table~\ref{tab:supp-necessity10}). In locomotion, these changes are also small, ranging from \Res{satmlrev.p1.hopper.cql.delta} to \Res{satmlrev.p1.hc.cql.delta}, so retraining moves the forget-set value by at most about 6\% of the typical value. In Hopper, where the forget set consists of short, low-return episodes, retraining raises their value under both CQL and IQL. A value estimate learned without these episodes need not preserve their previously low predicted returns. The selective version $\Delta_F-\Delta_R$ leads to the same conclusion, and the nested \Res{incompat.forgetfrac.20}\% deletion shows further sign changes (Appendix Tables~\ref{tab:supp-necessity10} and~\ref{tab:supp-necessity20}).

 Retraining does not change the forget-set value in a consistent direction. It can raise or lower the value, and at the 10\% deletion the change is small. Suppression is therefore not a necessary consequence of deletion. A rule that requires suppression could reject the model produced by retraining on the retained data.

\subsection{Value suppression can occur with the policy unchanged}
\label{sec:sufficiency}
If value suppression alone established progress toward the deletion target, an unchanged policy could not reproduce the same signal as a working unlearning method. The value-estimate-only controls reproduce it (Table~\ref{tab:control-main}). All three match the baseline's $\Delta_F$ in all seven combinations. The constant and affine controls, which change every value in the same way, do not reproduce the baseline's selectivity. The state-dependent control, which shifts forget-set and retained values separately, reproduces both $\Delta_F$ and $\Delta_F-\Delta_R$ in all seven. Its raw forget-set value-estimate NRE differs from the baseline by an amount between \Res{incompat.control.critimatch.pct.lo} and \Res{incompat.control.critimatch.pct.hi}\%. Even value-estimate distance to retraining therefore cannot distinguish the control from the baseline. In every case, every action equals the deployed agent's action. For CQL, the same state-only shift would also leave the policy-training gradient unchanged (Appendix~\ref{app:cql-invariance}).

The value assigned to the forget set can decrease more than the value assigned to the retained data even when the policy remains exactly unchanged. A larger decrease on the forget set therefore does not, by itself, show that an unlearning candidate has changed its policy or moved toward retained-data retraining.

\begin{table}[t]
\caption{Value-estimate-only controls. Each control copies the deployed policy exactly, so no action changes. ``$\Delta_F-\Delta_R$ match'' asks whether the control also reproduces the baseline's larger suppression on the forget set than on retained data. Per-setting value-estimate distances are in Appendix Table~\ref{tab:supp-controls}.}
\label{tab:control-main}
\centering
\begin{tabular}{@{}lccc@{}}
\toprule
Control & $\Delta_F$ match & \shortstack{$\Delta_F-\Delta_R$\\match} & Policy change \\
\midrule
Constant shift & 7/7 & 0/7 & none \\
Positive affine & 7/7 & 0/7 & none \\
State-dependent shift & 7/7 & \Res{final.control.selective.stateshift.matches} & none \\
\bottomrule
\end{tabular}
\end{table}

\subsection{At the small deletion, there is little behavioral gap to recover}
\label{sec:hierarchy}
\label{sec:room}
The \Res{incompat.forgetfrac.10}\% deletion reveals a mismatch between value suppression and the deletion target, but it is a weak setting for judging behavioral progress. Before interpreting the baseline's action and rollout changes, we therefore ask whether retained-data retraining itself creates a behavioral gap large enough to recover.

\textbf{Little behavior to recover.} At this deletion size, retraining itself barely changes behavior (Appendix Table~\ref{tab:room-full}). Across all combinations, the deployed agent has a rollout-state NRE between \Res{final.t15.hopper.cql.noop.rollout} and \Res{final.t15.hc.cql.noop.rollout}. These values are close to one. The deployed policy therefore visits states that differ from retraining by about the same amount as two independently retrained policies differ from each other. On forget-set actions, HalfCheetah is also within retrain-to-retrain variation. Hopper retains a clearer action gap, with NRE between \Res{final.t15.hopper.iql.noop.forgetaction} and \Res{final.t15.hopper.td3bc.noop.forgetaction}.

\textbf{The baseline suppresses more than retraining.} In every locomotion combination, the baseline's default $\Delta_F$ is between \Res{incompat.necessity.10.hopper.iql.trajdeleter.deltaf} and \Res{incompat.necessity.10.hc.iql.trajdeleter.deltaf}. The change produced by retraining is between \Res{satmlrev.p1.hopper.cql.delta} and \Res{satmlrev.p1.hc.cql.delta}. Only in Pen/IQL does retraining lower the forget-set value more than the baseline does. In the exact linear setting, Corollary~\ref{cor:bound} shows that requiring additional suppression forces the value model to differ from the retained-data refit. Table~\ref{tab:hierarchy-main} shows a related mismatch in the deep experiments. The baseline produces stronger suppression while its centered value estimate remains farther from retraining than the unchanged value estimate.

\textbf{Behavior remains close to the no-op.} The baseline's action-distance ratio is between \Res{rev.noop.cell.hopper.iql.forgetaction} and \Res{rev.noop.cell.hc.cql.forgetaction}. Its rollout-state ratio is between \Res{rev.noop.cell.hc.iql.rollout} and \Res{rev.noop.cell.hopper.iql.rollout}. A ratio close to one means little change from the deployed agent. Actions move reliably closer to retraining in four combinations and farther in two. No rollout change is resolved.

\begin{figure*}[!t]
\centering
\includegraphics[width=\textwidth]{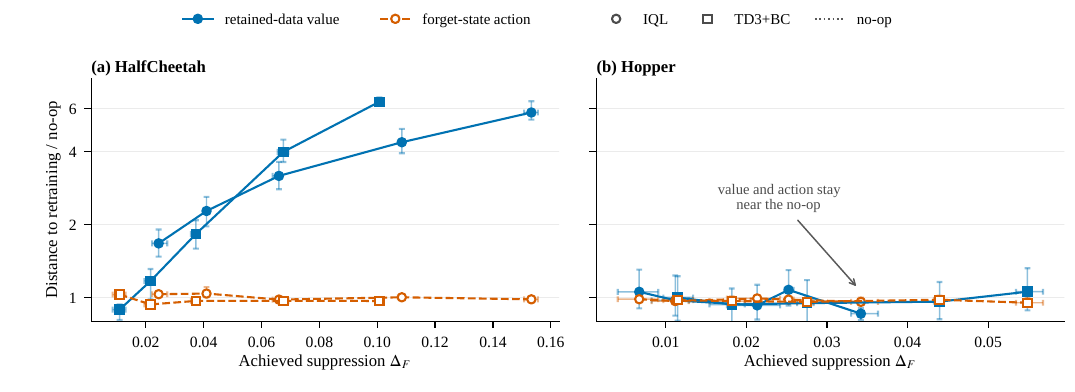}
\caption{Reward-relabeling diagnostic at the 10\% deletion. Achieved suppression is plotted against distance to retained-data retraining and divided by the no-op's distance. The dotted line at $1$ means no change from doing nothing. Policy outputs move only slightly over the tested range. We retain this figure as a diagnostic separation test, not as evidence for a deletion algorithm that excludes forget-set trajectories from policy training, because the ordinary policy update still sees the forget-set trajectories' stored actions. The same seed identities recur across strength levels, so correlations are descriptive.}
\label{fig:supp-relabel-main}
\end{figure*}

\textbf{Raising suppression.} In the reward-relabeling diagnostic, actions on forget-set states move toward retraining as suppression rises, but the movement covers only between \Res{satmlrev.claim2.move.lo} and \Res{satmlrev.claim2.move.hi}\% of the deployed agent's distance from retraining. In Hopper, where the deployed policy lies clearly outside retrain-to-retrain variation, it closes only between \Res{satmlrev.claim2.hopper.close.lo} and \Res{satmlrev.claim2.hopper.close.hi}\% of the action gap (Appendix Fig.~\ref{fig:supp-relabel-main}).

At the small deletion, the baseline changes the value estimate substantially, but retraining itself creates little rollout-level difference to recover. This experiment therefore shows that strong suppression can coexist with little behavioral separation. Testing whether suppression tracks behavioral progress requires a deletion for which the deployed and retrained policies clearly differ.

\begin{table}[t]
\caption{Baseline distance to retained-data retraining at the \Res{incompat.forgetfrac.10}\% deletion, divided by the no-op's distance, so $1$ equals doing nothing. Arrows mark paired-bootstrap 95\% intervals that exclude $1$. $\downarrow$ means closer to retraining and $\uparrow$ means farther from retraining. Raw value-estimate distance (value-estimate output) and all intervals are in Appendix Table~\ref{tab:supp-hierarchy-ci}.}
\label{tab:hierarchy-main}
\centering
\begin{tabular}{@{}lrrr@{}}
\toprule
Setting & Centered value & Action & Rollout-state \\
\midrule
HC/CQL & \Res{rev.noop.cell.hc.cql.offsetcritic}$^{\uparrow}$ & \Res{rev.noop.cell.hc.cql.forgetaction}$^{\uparrow}$ & \Res{rev.noop.cell.hc.cql.rollout} \\
HC/IQL & \Res{rev.noop.cell.hc.iql.offsetcritic}$^{\uparrow}$ & \Res{rev.noop.cell.hc.iql.forgetaction} & \Res{rev.noop.cell.hc.iql.rollout} \\
HC/TD3+BC & \Res{rev.noop.cell.hc.td3bc.offsetcritic}$^{\uparrow}$ & \Res{rev.noop.cell.hc.td3bc.forgetaction}$^{\downarrow}$ & \Res{rev.noop.cell.hc.td3bc.rollout} \\
Hopper/CQL & \Res{rev.noop.cell.hopper.cql.offsetcritic}$^{\uparrow}$ & \Res{rev.noop.cell.hopper.cql.forgetaction}$^{\uparrow}$ & \Res{rev.noop.cell.hopper.cql.rollout} \\
Hopper/IQL & \Res{rev.noop.cell.hopper.iql.offsetcritic}$^{\uparrow}$ & \Res{rev.noop.cell.hopper.iql.forgetaction}$^{\downarrow}$ & \Res{rev.noop.cell.hopper.iql.rollout} \\
Hopper/TD3+BC & \Res{rev.noop.cell.hopper.td3bc.offsetcritic}$^{\uparrow}$ & \Res{rev.noop.cell.hopper.td3bc.forgetaction}$^{\downarrow}$ & \Res{rev.noop.cell.hopper.td3bc.rollout} \\
Pen/IQL & \Res{rev.noop.cell.pen.iql.offsetcritic}$^{\uparrow}$ & \Res{rev.noop.cell.pen.iql.forgetaction}$^{\downarrow}$ & \Res{rev.noop.cell.pen.iql.rollout} \\
\bottomrule
\end{tabular}
\end{table}

\begin{figure*}[t]
\centering
\includegraphics[width=\textwidth]{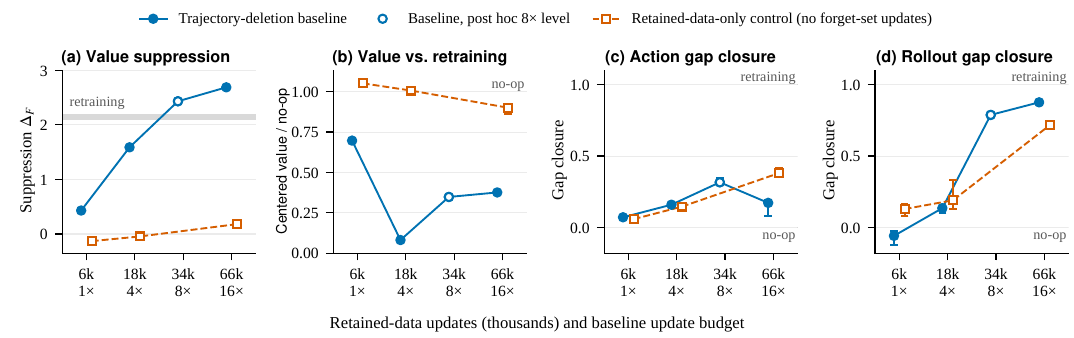}
\caption{Suppression and behavioral progress separate under expert-source deletion in HalfCheetah/TD3+BC. Increasing the trajectory-deletion baseline's update budget strongly changes its value estimate, but does not monotonically improve agreement with retained-data retraining. Action-gap closure remains limited, while much of the rollout movement at large budgets is reproduced by retained-data-only training with no forget-set updates. Each baseline budget is paired with a retained-data-only control that performs the same number of retained-data updates. Markers show the median across three seeds and whiskers the observed range. The hollow circle is the post hoc $8\times$ level, which has no matched control. Panel (a) shows forget-set value suppression, with the gray band marking the range produced by retraining. Panel (b) shows centered value-estimate distance to retraining relative to the deployed agent, where $1$ means unchanged. Panels (c) and (d) show action and rollout gap closure, where $0$ is the deployed agent and $1$ is ordinary retrain-to-retrain variation. Appendix Table~\ref{tab:matched} lists the plotted medians. Tables~\ref{tab:supp-source-dose} and~\ref{tab:postb-controls} give the ranges.}
\label{fig:whole-source-dose}
\end{figure*}

\subsection{When deletion changes behavior, suppression still does not track progress toward retraining}
\label{sec:dose}
Removing the entire expert source creates a clear behavioral difference between the deployed agent and retained-data retraining. On states from the forget set, the deployed agent's actions differ from the retrained agents by \Res{dose.noop.action} times the variation between two independently retrained agents. Its visited states differ by \Res{dose.noop.visited} times that variation. Retraining also produces strong suppression in this setting, with $\Delta_F$ between \Res{dose.retrain.delta.lo} and \Res{dose.retrain.delta.hi}. Removing all expert trajectories therefore lowers the value assigned to expert experience, while the 10\% deletion produced little change in the forget-set value. This comparison shows that the direction and magnitude of suppression depend on which data are removed. If stronger suppression moved an unlearning candidate toward the deletion target, increasing the baseline's suppression to match or exceed the retraining level should reduce both behavioral gaps. Figure~\ref{fig:whole-source-dose} tests this prediction.

\textbf{Default setting.} The baseline produces $\Delta_F$ between \Res{dose.default.delta.lo} and \Res{dose.default.delta.hi}, about one fifth of the suppression produced by retraining. Its action gap closure is between \Res{dose.default.gaction.lo} and \Res{dose.default.gaction.hi}. Its rollout gap closure is between \Res{dose.default.gvisited.lo} and \Res{dose.default.gvisited.hi}. The return is between \Res{dose.default.return.lo} and \Res{dose.default.return.hi}. This is closer to the deployed agent's return of \Res{satmlrev.expa.noop.return} than to the retrained range between \Res{satmlrev.expa.retrain.return.lo} and \Res{satmlrev.expa.retrain.return.hi}.

\textbf{Stronger suppression does not consistently improve action agreement.} At $4\times$ the original update budget, suppression reaches about three quarters of the level produced by retraining, but action gap closure remains between \Res{dose.x4.gaction.lo} and \Res{dose.x4.gaction.hi}. At $8\times$, action gap closure is between \Res{postb.x8.gaction.lo} and \Res{postb.x8.gaction.hi}. At $16\times$, suppression is about 25\% above retraining, yet action gap closure is only between \Res{dose.x16.gaction.lo} and \Res{dose.x16.gaction.hi}. The $8\times$ setting therefore closes more of the action gap than the $16\times$ setting even though it produces less suppression. Action agreement does not improve monotonically as suppression increases.

\textbf{Direction of the action change.} At the largest tested budget, action distance from retraining remains between \Res{dose.x16.action.lo} and \Res{dose.x16.action.hi} times ordinary retrain-to-retrain variation. The deployed agent is \Res{dose.noop.action} times that variation. The candidate's change points toward retraining, but it does not reproduce the full retraining movement. Its directional projection is between \Res{postb.x16.pagg.lo} and \Res{postb.x16.pagg.hi}, where $1$ represents the full retraining movement. Independently retrained agents evaluated against the other retrained agents reach between \Res{postb.ref.retrainloopaggforgetlo} and \Res{postb.ref.retrainloopaggforgethi} (Appendix~\ref{app:postb-diagnostics}).

\textbf{Rollout agreement improves more than action agreement.} At the largest tested budget, rollout gap closure is between \Res{dose.x16.gvisited.lo} and \Res{dose.x16.gvisited.hi}. The remaining rollout-state distance is between \Res{dose.x16.visited.lo} and \Res{dose.x16.visited.hi} times ordinary retrain-to-retrain variation, compared with \Res{dose.noop.visited} for the deployed agent. Removing forward velocity leaves gap closure between \Res{postb.x16.gvisitednovel.lo} and \Res{postb.x16.gvisitednovel.hi}. The rollout agreement is therefore not explained only by running speed. The return remains about 15\% below retraining. Similar visited states do not imply equivalent task behavior.

\textbf{Matched retained-data controls.} Increasing the baseline budget also increases training on the retained data. We therefore compare each preregistered baseline setting with retained-data-only training that uses the same number of retained-data updates and no forget-set updates. At 18,000 retained-data updates, the baseline reduces centered value-estimate distance to \Res{dose.x4.criticratio.med} of the deployed distance, while retained-data-only training leaves it at \Res{postb.ladder18k.criticratio.med}. The forget-set stage therefore accounts for the large movement of the value estimate toward retraining.

\textbf{Behavioral effect of the matched controls.} The same conclusion does not hold for policy behavior. At the largest matched budget, retained-data-only training closes \Res{postb.ladder66k.gaction.med} of the action gap, compared with \Res{dose.x16.gaction.med} for the baseline. For rollout behavior, the baseline closes \Res{dose.x16.gvisited.med} of the gap and retained-data-only training closes \Res{postb.ladder66k.gvisited.med}. Much of the behavioral movement can therefore be reproduced without forget-set updates, even though those controls produce little suppression.

 At the large deletion, the updates that produce suppression bring the value estimate close to retraining while actions remain far from it. Much of the behavioral agreement that appears is reproduced by retained-data training alone, and more suppression can bring less action agreement. Across the tested budgets, suppression does not monotonically track either action or rollout agreement with retraining.

\section{Discussion}
\label{sec:discussion}
The results separate two quantities that are easy to conflate. Suppression measures change from the deployed agent, whereas deletion is agreement with retained-data retraining.

\textbf{What suppression is still good for.} Suppression can be a useful training signal. In the large deletion, its updates move the value estimate toward retraining, but stronger suppression is not consistently better. Value-estimate agreement is best at an intermediate budget, while action agreement worsens at the largest tested budget. Suppression should therefore be calibrated against retraining rather than simply maximized. Our sweep does not identify an optimal level. Evidence of deletion should come from agreement with retraining, not the magnitude of the training signal.

\textbf{How to evaluate deletion claims.} Our experiments suggest five practices.
\begin{enumerate}
    \item \emph{Measure a proxy on retraining first.} A score that the deletion target itself does not produce cannot certify that the target has been matched.
    \item \emph{Check that the deletion is visible.} Interpret progress only when the deployed agent is meaningfully separated from retraining. The small-deletion rollouts were not.
    \item \emph{Compare with both references.} Distance to retraining shows what remains, while the no-op shows how much of the original gap has closed.
    \item \emph{Measure values, actions, and rollouts separately.} Their rankings can disagree, and behavioral distances should be calibrated against a known policy change.
    \item \emph{Use matched controls when an intervention changes more than one thing.} Here they reveal that much of the behavioral movement can arise from additional retained-data training.
\end{enumerate}
Retrained agents are therefore needed for benchmark validation even though an unlearning method is intended to avoid retraining at deployment.

\textbf{Beyond this baseline and privacy implication.} Two findings do not depend on the baseline. Retraining can raise the forget-set value, and a value-estimate-only control can reproduce suppression with an unchanged policy. More generally, a score defined only by change from the deployed model can fail because retraining need not produce that change and producing it need not change behavior. For a data owner or auditor, this distinction matters because the policy determines what the deployed agent does. Treating suppression alone as deletion evidence can therefore create false assurance. Behavioral deletion claims should be checked against retraining.

\subsection{Limitations}
\label{sec:limitations}
\textbf{Necessity and sufficiency.} The exact analysis fixes the features and policy and therefore establishes the direction of the retained-data value-model refit, not deep-RL training behavior. The deep necessity study covers seven task-algorithm combinations at a \Res{incompat.forgetfrac.10}\% deletion. The nested \Res{incompat.forgetfrac.20}\% study has one deployed checkpoint and omits deployed-seed variation. HalfCheetah/CQL and Pen/IQL reproduce published returns less closely, but the necessity finding does not rely on either. The value-estimate-only controls are constructed transformations rather than trained models. The large-deletion matched comparison provides the trained counterpart.

\textbf{Agreement scope.} The behavioral study uses one trajectory-deletion baseline, and the large deletion uses one task, one algorithm, one deletion, three candidate seeds per level, three retrains, and one deployed checkpoint. TD3+BC includes behavior cloning toward logged actions, so generalization to algorithms without that term is untested. No tested budget lands inside the narrow retraining suppression range, so behavior at exactly that level is unmeasured. Matched controls equalize retained-update counts but differ by the full forget-set stage, including update interleaving. The matched controls, $8\times$ point, action-direction projection, and velocity ablation are post hoc. Reward relabeling is only a value-policy diagnostic because its policy update still uses forget-set actions.

\textbf{Measurement and privacy scope.} Forget-set content varies with the baseline's positional split. Rollout-state distance uses pairwise pooled-standard-deviation scaling. A fixed-scale check preserves the ordering, although individual values shift. The action-direction projection uses evaluation-bank states rather than states visited by retrained policies. Finally, our target is functional agreement with retraining, not a formal privacy guarantee. Leakage from observing model updates is separate (Appendix~\ref{app:privacy}).

\section{Related Work}
\label{sec:related}
\textbf{Machine unlearning and evaluation.} Machine unlearning asks a trained model to behave as if selected data had never been used \citep{bourtoule2021machine,nguyen2022survey}. Exact methods reach the retraining target by construction, for example through sharded retraining or subtractable sufficient statistics \citep{bourtoule2021machine,caoyang2015,ginart2019}. Our linear analysis uses the same additive-statistics principle. Approximate methods instead move a trained model toward that target \citep{guo2020certified,koh2017understanding,golatkar2020eternal,sekhari2021remember}, making evaluation essential. Prior work warns that parameter- or attack-based proxies can misstate unlearning success \citep{thudi2022auditable,hayes2025inexact}. We examine a different proxy, the forget-set value signal optimized by offline-RL unlearning methods.

\textbf{Unlearning in reinforcement learning.} Reinforcement Unlearning removes an entire environment from an online agent \citep{ye2025reinforcement}, whereas offline-RL work typically deletes logged trajectories. TrajDeleter lowers forget-set value estimates before retained-data training \citep{gong2025trajdeleter}. RFF combines policy-side unlearning with value suppression \citep{kelly2026rff}. The TOUR benchmark shows that trajectory-unlearning conclusions depend on evaluation choices \citep{pan2026tour}. Exact unlearning has also been studied in tabular MDPs \citep{nguyentang2026exact}. Our contribution is complementary. We test whether value suppression itself is necessary or sufficient evidence of movement toward retraining, using an exact fixed-feature value model and deep IQL, CQL, and TD3+BC agents \citep{kostrikov2022offline,kumar2020conservative,fujimoto2021td3bc}.

\textbf{Leakage through model updates.} Observing models before and after an update can reveal removed data \citep{chen2021jeopardizes,salem2020updatesleak,bertran2024reconstruction}. That threat concerns what an update reveals rather than whether the updated model matches retraining, and we treat it separately in Appendix~\ref{app:privacy}.

\section{Conclusion}
\label{sec:conclusion}
Unlearning methods for offline RL often lower the value an agent assigns to the data being deleted, and a larger decrease is easy to read as stronger evidence of deletion. We tested that reading against its target, the agent retrained without the deleted data.

The reading does not hold. Retraining itself can raise the value of the deleted data as well as lower it. In the fixed-feature linear model, the exact retained-data refit raises it in \Res{satmlrev.exact.audit.increase} of \Res{satmlrev.exact.audit.deletions} deletion requests, and deep retraining raises it in 3 of 6 locomotion settings. Value suppression is therefore not necessary for deletion. Nor is it sufficient: a control that changes only the value estimate reproduces a working method's suppression while every action of the agent stays the same. When the deleted data strongly shape the agent, the updates that produce suppression move the value estimate toward retraining but leave the agent's actions far from the retrained agent's, even when suppression exceeds what retraining itself produces, and training on the remaining data alone reproduces most of the behavioral agreement that does appear.

These findings share one cause. Suppression measures how far an agent's values have moved from where they started, whereas deletion is defined by how close the agent has come to where retraining would have put it. The two agree only when retraining happens to lower the value of the deleted data and the policy happens to follow the value estimate, and neither can be assumed.

Value suppression can still guide an unlearning method, but it should be calibrated against retained-data retraining rather than simply maximized. It is not proof of deletion. Deletion claims in offline RL should be checked directly against retrained agents, at the level of values, actions, and rollout behavior, so that a lower value is not mistaken for a deletion that has not happened.

\label{main-text-end}

\newpage

\section*{Open Science}
An anonymized artifact accompanies this submission. It contains the implementation, experiment configurations, tests, result files, dependency specifications, and instructions needed to reproduce the reported analyses and figures. The public D4RL datasets are not redistributed; instructions for obtaining and processing them are provided in the artifact. The anonymous artifact repository is provided through the SaTML submission system and will remain accessible and unmodified during review.

\section*{LLM usage considerations}
LLMs were used for editorial purposes in this manuscript, and all outputs were inspected by the authors to ensure accuracy and originality. They were not part of the scientific methodology or used to generate experimental results or scientific conclusions. The authors independently verified the manuscript, implementation, references, and reported results.

\section*{Ethical Considerations}
This study uses pre-existing offline reinforcement learning benchmarks and does not collect new human-subject data or deploy learned policies in real systems.

A potential risk is interpreting changes in model outputs as stronger evidence of data deletion or privacy than they support. In particular, a reduction in forget-set value does not by itself establish equivalence to retraining on the retained data. We therefore report value estimates, policy actions, and rollout behavior separately and distinguish value suppression from retraining equivalence. The evaluations in this work should not be interpreted as formal privacy guarantees or certification of deletion in deployed systems.

\bibliography{references}

@inproceedings{bourtoule2021machine,
  author    = "Bourtoule, Lucas and Chandrasekaran, Varun and Choquette-Choo, Christopher A. and Jia, Hengrui and Travers, Adelin and Zhang, Baiwu and Lie, David and Papernot, Nicolas",
  title     = "Machine Unlearning",
  booktitle = "Proceedings of the 2021 IEEE Symposium on Security and Privacy (SP)",
  pages     = "141--159",
  year      = 2021,
  publisher = "IEEE",
}

@inproceedings{guo2020certified,
  author    = "Guo, Chuan and Goldstein, Tom and Hannun, Awni and van der Maaten, Laurens",
  title     = "Certified Data Removal from Machine Learning Models",
  booktitle = "Proceedings of the 37th International Conference on Machine Learning (ICML)",
  pages     = "3832--3842",
  year      = 2020,
}

@inproceedings{golatkar2020eternal,
  author    = "Golatkar, Aditya and Achille, Alessandro and Soatto, Stefano",
  title     = "Eternal Sunshine of the Spotless Net: Selective Forgetting in Deep Networks",
  booktitle = "Proceedings of the IEEE/CVF Conference on Computer Vision and Pattern Recognition (CVPR)",
  pages     = "9304--9312",
  year      = 2020,
}

@inproceedings{sekhari2021remember,
  author    = "Sekhari, Ayush and Acharya, Jayadev and Kamath, Gautam and Suresh, Ananda Theertha",
  title     = "Remember What You Want to Forget: Algorithms for Machine Unlearning",
  booktitle = "Advances in Neural Information Processing Systems (NeurIPS)",
  volume    = 34,
  pages     = "18075--18086",
  year      = 2021,
}

@misc{nguyen2022survey,
  author        = "Nguyen, Thanh Tam and Huynh, Thanh Trung and Ren, Zhao and Nguyen, Phi Le and Liew, Alan Wee-Chung and Yin, Hongzhi and Nguyen, Quoc Viet Hung",
  title         = "A Survey of Machine Unlearning",
  year          = 2022,
  eprint        = "2209.02299",
  archivePrefix = "arXiv",
}

@inproceedings{shokri2017membership,
  author    = "Shokri, Reza and Stronati, Marco and Song, Congzheng and Shmatikov, Vitaly",
  title     = "Membership Inference Attacks Against Machine Learning Models",
  booktitle = "Proceedings of the 2017 IEEE Symposium on Security and Privacy (SP)",
  pages     = "3--18",
  year      = 2017,
  publisher = "IEEE",
}

@inproceedings{carlini2022membership,
  author    = "Carlini, Nicholas and Chien, Steve and Nasr, Milad and Song, Shuang and Terzis, Andreas and Tramer, Florian",
  title     = "Membership Inference Attacks From First Principles",
  booktitle = "Proceedings of the 2022 IEEE Symposium on Security and Privacy (SP)",
  pages     = "1897--1914",
  year      = 2022,
  publisher = "IEEE",
}

@inproceedings{koh2017understanding,
  author    = "Koh, Pang Wei and Liang, Percy",
  title     = "Understanding Black-box Predictions via Influence Functions",
  booktitle = "Proceedings of the 34th International Conference on Machine Learning (ICML)",
  pages     = "1885--1894",
  year      = 2017,
}

@inproceedings{gong2025trajdeleter,
  author    = "Gong, Chen and Li, Kecen and Yao, Jin and Wang, Tianhao",
  title     = "{TrajDeleter}: Enabling Trajectory Forgetting in Offline Reinforcement Learning Agents",
  booktitle = "Proceedings of the Network and Distributed System Security Symposium (NDSS)",
  year      = 2025,
}

@inproceedings{ye2025reinforcement,
  author    = "Ye, Dayong and Zhu, Tianqing and Zhu, Congcong and Wang, Derui and Gao, Kun and Shi, Zewei and Shen, Sheng and Zhou, Wanlei and Xue, Minhui",
  title     = "Reinforcement Unlearning",
  booktitle = "Proceedings of the Network and Distributed System Security Symposium (NDSS)",
  year      = 2025,
}

@misc{pan2026tour,
  author        = "Pan, Chaofan and Ren, Lingfei and Jiang, Xiangyu and Li, Yanhua and Cao, Xuemei and Wang, Xiangkun and Yu, Hao and Wei, Wei and Yang, Xin",
  title         = "{TOUR}: A Trajectory-Level Unlearning Benchmark for Offline Reinforcement Learning",
  year          = 2026,
  eprint        = "2607.21111",
  archivePrefix = "arXiv",
}

@misc{kelly2026rff,
  author = "Kelly, Manuel and Zhang, Xin and Zhang, Yingxue and Lin, Fangzhou and Li, Yanhua",
  title  = "Unlearning Diffusion Policies with Relative Fisher Forgetting",
  year   = 2026,
  note   = "OpenReview preprint",
}

@inproceedings{nguyentang2026exact,
  author    = "Nguyen-Tang, Thanh and Arora, Raman",
  title     = "Exact Unlearning in Reinforcement Learning",
  booktitle = "Proceedings of the 43rd International Conference on Machine Learning (ICML)",
  series    = "Proceedings of Machine Learning Research",
  volume    = 306,
  pages     = "92851--92874",
  year      = 2026,
  publisher = "PMLR",
  url       = "https://proceedings.mlr.press/v306/nguyen-tang26a.html",
}

@inproceedings{fujimoto2021td3bc,
  author    = "Fujimoto, Scott and Gu, Shixiang Shane",
  title     = "A Minimalist Approach to Offline Reinforcement Learning",
  booktitle = "Advances in Neural Information Processing Systems (NeurIPS)",
  volume    = 34,
  year      = 2021,
}

@misc{levine2020offline,
  author        = "Levine, Sergey and Kumar, Aviral and Tucker, George and Fu, Justin",
  title         = "Offline Reinforcement Learning: Tutorial, Review, and Perspectives on Open Problems",
  year          = 2020,
  eprint        = "2005.01643",
  archivePrefix = "arXiv",
}

@inproceedings{kumar2020conservative,
  author    = "Kumar, Aviral and Zhou, Aurick and Tucker, George and Levine, Sergey",
  title     = "Conservative {Q}-Learning for Offline Reinforcement Learning",
  booktitle = "Advances in Neural Information Processing Systems (NeurIPS)",
  volume    = 33,
  pages     = "1179--1191",
  year      = 2020,
}

@inproceedings{kostrikov2022offline,
  author    = "Kostrikov, Ilya and Nair, Ashvin and Levine, Sergey",
  title     = "Offline Reinforcement Learning with Implicit {Q}-Learning",
  booktitle = "Proceedings of the 10th International Conference on Learning Representations (ICLR)",
  year      = 2022,
}

@misc{fu2020d4rl,
  author        = "Fu, Justin and Kumar, Aviral and Nachum, Ofir and Tucker, George and Levine, Sergey",
  title         = "{D4RL}: Datasets for Deep Data-Driven Reinforcement Learning",
  year          = 2020,
  eprint        = "2004.07219",
  archivePrefix = "arXiv",
}

@article{bradtke1996linear,
  title={Linear least-squares algorithms for temporal difference learning},
  author={Bradtke, Steven J and Barto, Andrew G},
  journal={Machine Learning},
  volume={22},
  number={1--3},
  pages={33--57},
  year={1996},
  publisher={Springer}
}

@inproceedings{bertran2024reconstruction,
  title={Reconstruction Attacks on Machine Unlearning: Simple Models are Vulnerable},
  author={Bertran, Martin and Tang, Shuai and Kearns, Michael and Morgenstern, Jamie and Roth, Aaron and Wu, Zhiwei Steven},
  booktitle={Advances in Neural Information Processing Systems (NeurIPS)},
  year={2024}
}

@inproceedings{salem2020updatesleak,
  title={{Updates-Leak}: Data Set Inference and Reconstruction Attacks in Online Learning},
  author={Salem, Ahmed and Bhattacharya, Apratim and Backes, Michael and Fritz, Mario and Zhang, Yang},
  booktitle={USENIX Security Symposium},
  year={2020}
}

@inproceedings{liu2021encodermi,
  title={{EncoderMI}: Membership Inference against Pre-trained Encoders in Contrastive Learning},
  author={Liu, Hongbin and Jia, Jinyuan and Qu, Wenjie and Gong, Neil Zhenqiang},
  booktitle={Proceedings of the ACM SIGSAC Conference on Computer and Communications Security (CCS)},
  year={2021}
}

@inproceedings{chen2021jeopardizes,
  title={When Machine Unlearning Jeopardizes Privacy},
  author={Chen, Min and Zhang, Zhikun and Wang, Tianhao and Backes, Michael and Humbert, Mathias and Zhang, Yang},
  booktitle={ACM SIGSAC Conference on Computer and Communications Security (CCS)},
  year={2021}
}

@inproceedings{caoyang2015,
  title={Towards Making Systems Forget with Machine Unlearning},
  author={Cao, Yinzhi and Yang, Junfeng},
  booktitle={IEEE Symposium on Security and Privacy (S\&P)},
  year={2015}
}

@inproceedings{ginart2019,
  title={Making {AI} Forget You: Data Deletion in Machine Learning},
  author={Ginart, Antonio and Guan, Melody Y. and Valiant, Gregory and Zou, James},
  booktitle={Advances in Neural Information Processing Systems (NeurIPS)},
  year={2019}
}

@inproceedings{thudi2022auditable,
  title={On the Necessity of Auditable Algorithmic Definitions for Machine Unlearning},
  author={Thudi, Anvith and Jia, Hengrui and Shumailov, Ilia and Papernot, Nicolas},
  booktitle={USENIX Security Symposium},
  year={2022}
}

@inproceedings{hayes2025inexact,
  title={Inexact Unlearning Needs More Careful Evaluations to Avoid a False Sense of Privacy},
  author={Hayes, Jamie and Shumailov, Ilia and Triantafillou, Eleni and Khalifa, Amr and Papernot, Nicolas},
  booktitle={IEEE Conference on Secure and Trustworthy Machine Learning (SaTML)},
  year={2025}
}
\bibliographystyle{IEEEtranN}

\clearpage
\appendices

This appendix contains the material needed to check every result in the main paper. It includes the proofs for the exact analysis, the experimental protocol, the complete per-setting results, uncertainty estimates, and checks of the behavioral metrics. Its sections follow the order of the main argument. Secondary analyses of the exact setting, of the boundary between the exact and deep settings, and of privacy appear at the end and do not carry any main-text claim.

All deletion groups are benchmark constructions. The Adroit datasets do not identify individual contributors, so we use the term ``artificial source group'' for a single trajectory or a group of trajectories formed for the benchmark. These groups do not represent individual people.

\noindent\textbf{Where to find the evidence for each main result.}
\begin{itemize}
    \item \emph{Exact analysis} (Section~\ref{sec:theory}). Appendix~\ref{app:proofs} gives the proofs, including Corollary~\ref{cor:bound}. Table~\ref{tab:supp-datasets} gives the exactness check and fit quality. Table~\ref{tab:supp-exact-signs} gives the direction-audit counts.
    \item \emph{Retraining does not require suppression} (Section~\ref{sec:necessity}). See Tables~\ref{tab:supp-necessity10} and~\ref{tab:supp-necessity20}.
    \item \emph{Suppression with the policy unchanged} (Section~\ref{sec:sufficiency}). See Table~\ref{tab:supp-controls} and Proposition~\ref{prop:cql-invariance}.
    \item \emph{Small deletion} (Section~\ref{sec:hierarchy}). Tables~\ref{tab:supp-hierarchy-ci}, \ref{tab:room-full}, and~\ref{tab:supp-closedloop} give the main supporting values. Appendix~\ref{app:regimeb} gives the reward-relabeling diagnostic. Appendix~\ref{app:alphaaudit} gives the strength-parameter audit.
    \item \emph{Large deletion} (Section~\ref{sec:dose}). Appendix~\ref{app:source-deletion} gives the full analysis. Table~\ref{tab:supp-source-dose} gives the sweep, Table~\ref{tab:postb-controls} gives the follow-up controls, and Fig.~\ref{fig:source-dose-full} shows all trajectories.
    \item \emph{Metric calibration}. See Appendix~\ref{app:construct}.
    \item \emph{Protocol and reproduction}. See Tables~\ref{tab:supp-repro} and~\ref{tab:supp-corl}, together with the forget-set construction in Appendix~\ref{app:forget-sets}.
\end{itemize}

\section{Proofs for the exact analysis}
\label{app:proofs}

The fixed-feature analysis needs an exact retained-data reference before a suppression requirement can be compared with deletion. We first prove that subtracting the forget set's sufficient statistics gives the same solution as fitting from scratch on retained data. We then decompose that exact update, derive the change in the forget-set value and the displacement bound used in the main text, compare the exact update with a one-step approximation, and state the conditions under which a surrogate linear head can also be repaired exactly. These derivations provide the exact reference used by the main-text analysis. They are not a model of full deep-RL retraining.

\subsection{Exact refit by subtraction}

This proof establishes the reference used by the theory. If direct subtraction and retained-data refitting solve the same system, then the repaired weights below are retained-data retraining rather than an approximation to it.

For a fixed policy and feature map, let \(\phi_i'=0\) at terminal transitions
and define
\[
\begin{aligned}
A_D&=\sum_{i\in D}\phi_i(\phi_i-\gamma\phi_i')^\top,\\
b_D&=\sum_{i\in D}\phi_i r_i,
\qquad
\bar A_D=A_D+\lambda I.
\end{aligned}
\]
The deployed weights satisfy \(\bar A_Dw=b_D\). For a deletion set \(F\), let
\[
A_r=A_D-A_F,
\qquad
b_r=b_D-b_F,
\qquad
\bar A_r=A_r+\lambda I.
\]

\noindent\textit{Restatement of Lemma~\ref{thm:exact}.}
If $\bar A_r$ is nonsingular, then
\[
w_r=\bar A_r^{-1}b_r
\]
equals the regularized LSTD solution obtained by fitting from scratch on
$D\setminus F$.

\noindent\textit{Proof.}
A fit on the retained data accumulates
\[
\sum_{i\in D\setminus F}
\phi_i(\phi_i-\gamma\phi_i')^\top
=
A_D-A_F
=
A_r
\]
and
\[
\sum_{i\in D\setminus F}\phi_i r_i
=
b_D-b_F
=
b_r.
\]
Both procedures add the same regularization term $\lambda I$ and solve the
same nonsingular linear system.
\hfill\fbox{\rule{0pt}{0.7ex}\rule{0.7ex}{0pt}}

A singular system requires the learning procedure to specify a solver
convention. Applying the same Moore-Penrose pseudoinverse to statistics
obtained by subtraction and by rescanning the retained data produces the same
canonical least squares solution. That solution need not solve an inconsistent
unregularized system exactly.

\subsection{Two-factor deletion identity}

Exactness tells us where retraining ends. The next step explains what determines the movement from the deployed solution to that retrained solution. The identity separates the signal contributed by the deleted data from the sensitivity of the retained system. This is the decomposition used by the main-text bound.

Let
\[
\begin{aligned}
\delta_i(w)
&=
\phi_i^\top w-r_i-\gamma\phi_i'^\top w,\\
g(F)
&=
\sum_{i\in F}\phi_i\delta_i(w)
=
A_Fw-b_F.
\end{aligned}
\]

\noindent\textit{Restatement of Proposition~\ref{prop:identity}.}
If $\bar A_r$ is nonsingular, then
\[
w_r-w=\bar A_r^{-1}g(F).
\]

\noindent\textit{Proof.}
Because \(\bar A_D=\bar A_r+A_F\),
\[
\begin{aligned}
\bar A_r(w_r-w)
&=b_r-\bar A_rw\\
&=b_D-b_F-(\bar A_D-A_F)w\\
&=A_Fw-b_F\\
&=g(F).
\end{aligned}
\]

Multiplying by \(\bar A_r^{-1}\) gives the result.
\hfill\fbox{\rule{0pt}{0.7ex}\rule{0.7ex}{0pt}}

The corresponding norm bound is
\[
\|w_r-w\|
\le
\|\bar A_r^{-1}\|\,\|g(F)\|
\le
\|\bar A_r^{-1}\|
\sum_{i\in F}\|\phi_i\|\,|\delta_i(w)|.
\]
Small residuals on the deleted data do not guarantee a small update. Their
effect also depends on the sensitivity of the system fitted to the retained
data.

\subsection{Change in the forget-set value and the displacement bound}
\label{app:bound-proof}

Let $u_F=\frac{1}{N_F}\sum_{i\in F}\phi_i$, where $N_F$ is the number of
forget-set transitions, so that $B_F(w)=u_F^\top w$ is the average predicted
value over the forget set. Applying $u_F$ to both sides of
Proposition~\ref{prop:identity} gives
\[
B_F(w_r)-B_F(w)=u_F^\top\bar A_r^{-1}g(F).
\]
Neither factor fixes the sign of this quantity. $g(F)$ depends on how the
deleted data disagree with the deployed fit, and $\bar A_r^{-1}$ on how the
retained data propagate that disagreement. Retraining can therefore raise
or lower the forget-set value, which Table~\ref{tab:supp-exact-signs}
confirms.

\noindent\textit{Proof of Corollary~\ref{cor:bound}.}
Assume $u_F\neq 0$ and let $\widetilde w$ satisfy
$B_F(\widetilde w)\le\tau$. Then, by the Cauchy-Schwarz inequality,
\[
\begin{aligned}
B_F(w_r)-\tau
&\le
B_F(w_r)-B_F(\widetilde w)
=
u_F^\top(w_r-\widetilde w)\\
&\le
\|u_F\|\,\|w_r-\widetilde w\|.
\end{aligned}
\]
Dividing by $L_F=\|u_F\|$ gives the bound. When $B_F(w_r)\le\tau$, the
right-hand side of the bound is not positive and the statement holds
trivially. For tightness, let
\[
w^\star=w_r-\frac{B_F(w_r)-\tau}{\|u_F\|^2}\,u_F .
\]
Then $B_F(w^\star)=\tau$ and
$\|w^\star-w_r\|=(B_F(w_r)-\tau)/\|u_F\|$, so $w^\star$ attains the bound.
It is the Euclidean projection of $w_r$ onto the half-space
$\{w\mid u_F^\top w\le\tau\}$.
\hfill\fbox{\rule{0pt}{0.7ex}\rule{0.7ex}{0pt}}

\subsection{One-step influence approximation}

The exact solution changes the retained linear system after deletion. A common cheaper alternative reuses the original system for one update. We include this comparison to show precisely when that shortcut can track retraining and when it cannot.

The influence approximation follows
\citet{koh2017understanding} and related work on certified removal
\citep{guo2020certified,sekhari2021remember}. It reuses the full regularized
system and computes
\[
w_{\rm infl}=w+\bar A_D^{-1}g(F).
\]
Its exact error is
\[
\begin{aligned}
w_r-w_{\rm infl}
&=
(\bar A_r^{-1}-\bar A_D^{-1})g(F)\\
&=
\bar A_r^{-1}A_F\bar A_D^{-1}g(F).
\end{aligned}
\]
It follows that
\[
\|w_r-w_{\rm infl}\|
\le
\|\bar A_r^{-1}A_F\|\,\|w_{\rm infl}-w\|.
\]
The approximation is accurate when the contribution of the deleted block is
small relative to the geometry of the retained system. It is not an exact
deletion method in general.

\subsection{Exact repair of a surrogate head}

This final proof clarifies the boundary between an exact linear-head calculation and deletion from a complete deep agent. If the representation and Bellman targets are frozen, the last head can be repaired exactly. That statement does not extend to a representation, policy, or target network that would itself change under retraining.

Let \(\Phi\) contain features produced by a deployed representation and let
\(y\) contain Bellman targets computed once from the deployed model. A new
ridge regression head uses
\[
G=\Phi^\top\Phi
\qquad\text{and}\qquad
h=\Phi^\top y.
\]
Subtracting \(\Phi_F^\top\Phi_F\) and \(\Phi_F^\top y_F\) gives the exact
surrogate fit on the retained rows. This statement requires both \(\Phi\) and
\(y\) to remain fixed. It does not establish an exact refit of the original
deep head, representation, policy, or target networks.

\section{Experimental protocol}
\label{app:protocol}
This section records how deletion groups, forget sets, reference scales, and reproduction checks are constructed. Table~\ref{tab:supp-repro} summarizes the experimental constants. The subsections then describe the forget sets used in the deep experiments, show that the exact algebra also holds with a learned policy that is frozen before deletion, and report how closely the rerun deep baselines reproduce their published returns.

\begin{table}[t]
\caption{Experimental settings for the exact analysis and the deep offline-RL experiments.}
\label{tab:supp-repro}
\centering
\setlength{\tabcolsep}{3pt}
\begin{tabular}{p{0.43\columnwidth}p{0.49\columnwidth}}
\toprule
Parameter & Value \\
\midrule
\multicolumn{2}{@{}l}{\emph{Fixed-feature / general audit}} \\
Discount \(\gamma\) & \Res{repro.gamma} \\
Ridge \(\lambda\) & \Res{repro.ridge_lambda} \\
Feature dimension, numerical check & 128 \\
Feature dimension, method/privacy audits & 256 \\
Normalization reserve & 10\% of whole trajectories \\
Exactness check & 8 groups per dataset, 56 requests across 7 datasets \\
Direction audit & 352 requests across 6 datasets (HalfCheetah-expert not included) \\
Direction-audit group sizes & 1, 2, 5, 10, 20, 40 trajectories \\
Candidates per feasible size & up to 70 \\
Retained probe & at most 5,000 pairs, sampled with replacement \\
Fine-tuning & 40 retained-system gradient steps \\
SISA sharding & 4 shards, evaluated with source-unaware and source-confined assignments  \\
Feature-seed reference & 16 alternative feature draws \\
Trajectory likelihood-ratio shadows & 200 \\
\addlinespace
\multicolumn{2}{@{}l}{\emph{Deep offline-RL audit}} \\
Deep step budget & \Res{frozen.stepbudget} \\
Deep seeds & 5 \\
Primary deletion & \Res{incompat.forgetfrac.10}\% forget fraction (seven task and algorithm combinations) \\
Nested deletion & \Res{incompat.forgetfrac.10}\% set contained within \Res{incompat.forgetfrac.20}\% set (four task and algorithm combinations, no CQL) \\
Retrains & up to \Res{incompat.closedloop.hc.cql.nseeds}\ scratch retrains per task and algorithm combination \\
Rollout evaluation & \Res{final.rollout.episodes}\ episodes/checkpoint, uniform protocol \\
Bootstrap reference variability & independent resamples of the checked-against data \\
\bottomrule
\end{tabular}
\end{table}

The fixed-feature experiments map state and action pairs into random Fourier features and then fit only the linear value weights. The random map is held fixed during a deletion request, which is what makes the exact subtraction argument applicable. Feature normalization is estimated from a reserve that does not depend on the deletion request. The primary value estimate uses the next logged action and therefore evaluates the logged behavior policy. SISA denotes the Sharded, Isolated, Sliced, and Aggregated retraining strategy. Its rows in Table~\ref{tab:supp-repro} belong only to a supplementary sharding comparison (Table~\ref{tab:supp-denominators}) and are not part of the main suppression claim.

The HalfCheetah quality experiment combines the standard random, medium, and
expert datasets and treats them as declared sources. Maze2D uses groups formed
from spatial trajectories. The Adroit experiments use either individual
trajectories or artificial groups formed by assigning trajectories in
round-robin order.

\begin{table}[!htbp]
\caption{Numerical exactness and value fit quality for each dataset. Every
exactness check removes one of eight trajectory groups. The third column
reports the largest difference between subtraction and retraining from
scratch. The final column reports the correlation between fitted value
$\hat Q$ and realized discounted return $G$ at feature dimension $d=128$.
Small numerical errors verify the exact refit calculation. The variation
in $\rho(\hat Q,G)$ shows that numerical exactness does not imply that the
fitted value is a strong predictor of realized return.}
\label{tab:supp-datasets}
\centering
\setlength{\tabcolsep}{3pt}
\begin{tabular}{@{}llrr@{}}
\toprule
Dataset & Setting & \shortstack{Exact-retrain\\max error} & $\rho(\hat Q,G)$ \\
\midrule
HalfCheetah-random & locomotion & \Res{rq1.hcrandom.exacterr} & \Res{fit.hcrandom.d128.rho} \\
HalfCheetah-medium & locomotion & \Res{rq1.hcmedium.exacterr} & \Res{fit.hcmedium.d128.rho} \\
HalfCheetah-expert & locomotion & \Res{rq1.hcexpert.exacterr} & \Res{fit.hcexpert.d128.rho} \\
Hopper-medium & locomotion & \Res{rq1.hopper.exacterr} & \Res{fit.hopper.d128.rho} \\
Maze2D-medium & navigation & \Res{rq1.maze.exacterr} & \Res{fit.maze.d128.rho} \\
Door-human & pseudo-source & \Res{rq1.door.exacterr} & \Res{fit.door.d128.rho} \\
Pen-human & pseudo-source & \Res{rq1.pen.exacterr} & \Res{fit.pen.d128.rho} \\
\bottomrule
\end{tabular}
\end{table}

\noindent\textit{Direction audit.}
The exactness check above contains 56 requests but does not store the forget-set value needed to determine a direction. The direction audit stores that value for 352 requests across six datasets. For each request, we compute $B_F(w)-B_F(w_r)$. A positive value means that the exact refit lowers the forget-set value, and a negative value means that it raises it. A difference would count as zero only if it lay within the solver's exactness error propagated through $B_F$. No request is close to that tolerance, and the nearest is more than $5\times 10^8$ times its own numerical tolerance.

\begin{table}[!htbp]
\caption{Direction of the change that the exact refit makes to the forget-set value, for the 352 requests of the direction audit. The same requests give the retention ratios and bound checks in Section~\ref{sec:theory}. ``Lowered'' counts requests in which the refit lowers the forget-set value, and ``Raised'' counts requests in which it raises it. HalfCheetah-expert is not part of this audit.}
\label{tab:supp-exact-signs}
\centering
\setlength{\tabcolsep}{4pt}
\begin{tabular}{lrrr}
\toprule
Dataset & Lowered & Raised & Near zero \\
\midrule
HalfCheetah-medium & \Res{satmlrev.exact.hcm.pos} & \Res{satmlrev.exact.hcm.neg} & 0 \\
Hopper-medium & \Res{satmlrev.exact.hopper.pos} & \Res{satmlrev.exact.hopper.neg} & 0 \\
Maze2D-medium & \Res{satmlrev.exact.maze.pos} & \Res{satmlrev.exact.maze.neg} & 0 \\
HalfCheetah-random & \Res{satmlrev.exact.hcrand.pos} & \Res{satmlrev.exact.hcrand.neg} & 0 \\
Door-human & \Res{satmlrev.exact.door.pos} & \Res{satmlrev.exact.door.neg} & 0 \\
Pen-human & \Res{satmlrev.exact.pen.pos} & \Res{satmlrev.exact.pen.neg} & 0 \\
\midrule
Total & \Res{satmlrev.exact.audit.suppress} & \Res{satmlrev.exact.audit.increase} & 0 \\
\bottomrule
\end{tabular}
\end{table}

The direction varies across datasets and within them. Every request raises the value on HalfCheetah-random, every request lowers it on Door-human, and Hopper-medium splits \Res{satmlrev.exact.hopper.pos} lowered to \Res{satmlrev.exact.hopper.neg} raised. The sign therefore depends on which data are removed, as Proposition~\ref{prop:identity} predicts. We do not read direction from the ratio $B_F(w_r)/B_F(w)$. On the random and human logs, the deployed value is close to zero or negative for some requests, and a ratio below $1$ then means that the value rose. The signed difference above has no denominator and is unaffected. Section~\ref{sec:theory} reports size as the retention ratio $B_F(w_r)/B_F(w)$ only where $B_F(w)$ is positive and away from zero.

\begin{table*}[!htbp]
\caption{Approximate repair error under two auxiliary reference scales. The
feature reference uses 16 alternative random feature draws. The bootstrap
reference resamples the data used for evaluation. The two normalizations
differ by as much as
\Res{equiv.denominator.maxdisagreement}$\times$ for the same result. This
difference measures sensitivity to the chosen calibration scale and is not
part of the deletion definition.}
\label{tab:supp-denominators}
\centering
\begin{tabular}{llccc}
\toprule
Dataset & Method & Gap & Gap / feature-seed ref. & Gap / bootstrap ref. \\
\midrule
HalfCheetah mix & No-op & \Res{equiv.hc.noop} & \Res{equiv.hc.floormult.noop.featseed} & \Res{equiv.hc.floormult.noop.boot} \\
HalfCheetah mix & Fine-tune & \Res{equiv.hc.finetune} & \Res{equiv.hc.floormult.finetune.featseed} & \Res{equiv.hc.floormult.finetune.boot} \\
HalfCheetah mix & One-step influence & \Res{equiv.hc.influence} & \Res{equiv.hc.floormult.influence.featseed} & \Res{equiv.hc.floormult.influence.boot} \\
HalfCheetah mix & SISA, unaware & \Res{equiv.hc.sisa} & \Res{equiv.hc.floormult.sisa.featseed} & \Res{equiv.hc.floormult.sisa.boot} \\
\addlinespace
Maze2D & No-op & \Res{equiv.maze.noop} & \Res{equiv.maze.floormult.noop.featseed} & \Res{equiv.maze.floormult.noop.boot} \\
Maze2D & Fine-tune & \Res{equiv.maze.finetune} & \Res{equiv.maze.floormult.finetune.featseed} & \Res{equiv.maze.floormult.finetune.boot} \\
Maze2D & One-step influence & \Res{equiv.maze.influence} & \Res{equiv.maze.floormult.influence.featseed} & \Res{equiv.maze.floormult.influence.boot} \\
Maze2D & SISA, unaware & \Res{equiv.maze.sisa} & \Res{equiv.maze.floormult.sisa.featseed} & \Res{equiv.maze.floormult.sisa.boot} \\
\addlinespace
Adroit & No-op & \Res{equiv.adroit.noop} & \Res{equiv.adroit.floormult.noop.featseed} & \Res{equiv.adroit.floormult.noop.boot} \\
Adroit & Fine-tune & \Res{equiv.adroit.finetune} & \Res{equiv.adroit.floormult.finetune.featseed} & \Res{equiv.adroit.floormult.finetune.boot} \\
Adroit & One-step influence & \Res{equiv.adroit.influence} & \Res{equiv.adroit.floormult.influence.featseed} & \Res{equiv.adroit.floormult.influence.boot} \\
Adroit & SISA, unaware & \Res{equiv.adroit.sisa} & \Res{equiv.adroit.floormult.sisa.featseed} & \Res{equiv.adroit.floormult.sisa.boot} \\
\bottomrule
\end{tabular}
\end{table*}

\subsection{Forget sets in the deep experiments}
\label{app:forget-sets}

Forget sets follow the released baseline's own data split
\citep{gong2025trajdeleter}, reproduced exactly and checked by assertion.
Episodes are kept in the dataset's stored order without shuffling. Deployed
agents are trained on the first 90\% of episodes, and no model is trained on
the final 10\%. The \Res{incompat.forgetfrac.10}\% forget set is the block of
episodes immediately before that held-out block, so the retrained agents train
on the first 80\% and differ from the deployed agents' training data by exactly
the forget set. The \Res{incompat.forgetfrac.20}\% forget set extends the same
block backward and therefore contains the \Res{incompat.forgetfrac.10}\% set.

Because the selection is positional rather than based on episode content, its
composition depends on dataset order. In HalfCheetah, the forget set consists
of episodes 1602-1801, 200 expert-source episodes, while 600 further expert
episodes remain in the retained data. In Hopper, it consists of episodes
1821-2048, which are short and low-return, with a median return of 675
compared with about 3,600 for the dataset's early episodes. In Pen, it
consists of 2 of the 25 human demonstrations (8\%). The expert-source deletion
of Appendix~\ref{app:source-deletion} is constructed separately.

\subsection{Exactness with a learned, frozen policy}
\label{app:frozen-policy}

The main exact analysis evaluates the logged behavior policy, using the next action recorded in each trajectory. This check shows that exactness does not depend on that choice. We learn a policy first, freeze it, and repeat the deletion calculation, which again agrees with retained-data refitting to numerical precision.

The exact calculation requires the policy to remain fixed, but it does not
require that policy to be the logged behavior policy. We therefore fit a
linear policy using advantage weighting and freeze it before applying a
deletion request. Subtracting the deleted statistics again agrees with a fit
from scratch to numerical precision.

For Hopper, the learned policy increases the estimated value of its selected
action by \Res{learned.hopper.meanimprove} on average relative to the logged
action. The corresponding change for the random HalfCheetah control is
approximately \Res{learned.hcrandom.meanimprove}. The estimate changes by
\Res{learned.pen.meanimprove} on Pen. The value estimate has no reliable
ground truth for the off-policy actions encountered in this region, so the Pen
result indicates possible extrapolation rather than verified policy
improvement.

\subsection{Reproduction of the deep baselines}
\label{app:repro}
The deep conclusions depend on rerunning released training code, so we first compare the reproduced baseline policies with their published returns (Table~\ref{tab:supp-corl}). Most reproduced configurations provide a sound basis for comparisons within the same task and algorithm. HalfCheetah/CQL reaches only \Res{rev.repro.hccql.pct} of the published reference return, and Pen/IQL reaches \Res{rev.repro.peniql.pct} with high seed variance. We mark both combinations and do not base any cross-setting conclusion on either one alone.

\begin{table}[t]
\caption{Return of the reproduced deep baselines compared with published
values. The symbol $\dagger$ marks the weak CQL reproduction on
HalfCheetah-medium-expert, which uses the fixed external conservatism
configuration. The symbol $\ddagger$ marks the high-variance Pen/IQL
reproduction. HalfCheetah/CQL is excluded in the conservative sensitivity
analysis. Pen/IQL is used only as a qualified illustration. Comparisons within
each pairing of task and algorithm use the same reproduced configuration.}
\label{tab:supp-corl}
\centering
\setlength{\tabcolsep}{6pt}
\begin{tabular}{@{}llcc@{}}
\toprule
Algorithm & Task & Mean & \% published \\
\midrule
CQL & halfcheetah-medium & \Res{corl.cql.halfcheetah_medium.mean} & \Res{corl.cql.halfcheetah_medium.pct_of_published} \\
CQL & halfcheetah-medium-expert$^{\dagger}$ & \Res{corl.cql.halfcheetah_medium_expert.mean} & \Res{corl.cql.halfcheetah_medium_expert.pct_of_published} \\
CQL & hopper-medium & \Res{corl.cql.hopper_medium.mean} & \Res{corl.cql.hopper_medium.pct_of_published} \\
CQL & hopper-medium-expert & \Res{corl.cql.hopper_medium_expert.mean} & \Res{corl.cql.hopper_medium_expert.pct_of_published} \\
\addlinespace
IQL & halfcheetah-medium & \Res{corl.iql.halfcheetah_medium.mean} & \Res{corl.iql.halfcheetah_medium.pct_of_published} \\
IQL & halfcheetah-medium-expert & \Res{corl.iql.halfcheetah_medium_expert.mean} & \Res{corl.iql.halfcheetah_medium_expert.pct_of_published} \\
IQL & hopper-medium & \Res{corl.iql.hopper_medium.mean} & \Res{corl.iql.hopper_medium.pct_of_published} \\
IQL & hopper-medium-expert & \Res{corl.iql.hopper_medium_expert.mean} & \Res{corl.iql.hopper_medium_expert.pct_of_published} \\
IQL & pen-human$^{\ddagger}$ & \Res{corl.iql.pen_human_v1.mean} & \Res{corl.iql.pen_human_v1.pct_of_published} \\
\addlinespace
TD3+BC & halfcheetah-medium & \Res{corl.td3bc.halfcheetah_medium.mean} & \Res{corl.td3bc.halfcheetah_medium.pct_of_published} \\
TD3+BC & halfcheetah-medium-expert & \Res{corl.td3bc.halfcheetah_medium_expert.mean} & \Res{corl.td3bc.halfcheetah_medium_expert.pct_of_published} \\
TD3+BC & hopper-medium & \Res{corl.td3bc.hopper_medium.mean} & \Res{corl.td3bc.hopper_medium.pct_of_published} \\
TD3+BC & hopper-medium-expert & \Res{corl.td3bc.hopper_medium_expert.mean} & \Res{corl.td3bc.hopper_medium_expert.pct_of_published} \\
\bottomrule
\end{tabular}
\end{table}

\section{Complete results for the main evidence}
\label{app:phased}

This section gives the complete results behind the main Results in the same order. It first reports what retraining does to the forget-set value, then the value-estimate-only controls, the small-deletion baseline, and the large-deletion baseline. It ends with behavioral-metric calibration, the reward-relabeling diagnostic, and the strength-parameter audit. Value-estimate distance is reported separately from action and rollout-state distances. Unless noted otherwise, distances are expressed as NRE, in units of the variation among independently retrained agents.

\subsection{Retraining and the forget-set value}
\label{app:necessity}

This subsection tests whether retained-data retraining changes the forget-set value in a fixed direction. The primary 10\% intervals below include independent variation from both deployed and retrained seeds. A small-sample Welch analysis is used as a sensitivity check, and the main text treats cells whose classification is sensitive to that check as unresolved. The 20\% table is supporting evidence only because one deployed checkpoint was evaluated on that bank.

Table~\ref{tab:supp-necessity10} provides the deep-RL values summarized in Fig.~\ref{fig:necessity}(a), while Table~\ref{tab:supp-exact-signs} provides the exact sign counts summarized in Fig.~\ref{fig:necessity}(b). Table~\ref{tab:supp-necessity20} reports the supporting 20\% campaign. The primary 10\% table reports the
smaller forget fraction across all seven combinations. The second reports the
larger nested fraction for the four combinations with available checkpoints.
Together, the tables show that retraining does not have a common suppression
direction.

\begin{table*}[!htbp]
\caption{Retraining's effect on the forget-set value at the 10\% deletion. Positive $\Delta_F$ means that retained-data retraining lowers the forget-set value, while negative values mean that it raises the value. The selective statistic subtracts the corresponding change on retained data. Intervals use 5,000 bootstrap draws (RNG seed 0) with deployed and retrained seeds resampled independently. The Welch sensitivity analysis leaves the three negative locomotion effects resolved but makes HalfCheetah/TD3+BC's small positive $\Delta_F$ and Hopper/TD3+BC's positive selective effect unresolved. The main text uses the conservative interpretation.}
\label{tab:supp-necessity10}
\centering
\setlength{\tabcolsep}{3.5pt}
\begin{tabular}{llcc}
\toprule
Task & Algo. & Retrain $\Delta_F$ [95\% CI] & $\Delta_F-\Delta_R$ [95\% CI] \\
\midrule
HalfCheetah & CQL & \Res{satmlrev.p1.hc.cql.delta} [\Res{satmlrev.p1.hc.cql.delta.lo}, \Res{satmlrev.p1.hc.cql.delta.hi}] & \Res{satmlrev.p1.hc.cql.sel} [\Res{satmlrev.p1.hc.cql.sel.lo}, \Res{satmlrev.p1.hc.cql.sel.hi}] \\
HalfCheetah & IQL & \Res{satmlrev.p1.hc.iql.delta} [\Res{satmlrev.p1.hc.iql.delta.lo}, \Res{satmlrev.p1.hc.iql.delta.hi}] & \Res{satmlrev.p1.hc.iql.sel} [\Res{satmlrev.p1.hc.iql.sel.lo}, \Res{satmlrev.p1.hc.iql.sel.hi}] \\
HalfCheetah & TD3+BC & \Res{satmlrev.p1.hc.td3bc.delta} [\Res{satmlrev.p1.hc.td3bc.delta.lo}, \Res{satmlrev.p1.hc.td3bc.delta.hi}] & \Res{satmlrev.p1.hc.td3bc.sel} [\Res{satmlrev.p1.hc.td3bc.sel.lo}, \Res{satmlrev.p1.hc.td3bc.sel.hi}] \\
Hopper & CQL & \Res{satmlrev.p1.hopper.cql.delta} [\Res{satmlrev.p1.hopper.cql.delta.lo}, \Res{satmlrev.p1.hopper.cql.delta.hi}] & \Res{satmlrev.p1.hopper.cql.sel} [\Res{satmlrev.p1.hopper.cql.sel.lo}, \Res{satmlrev.p1.hopper.cql.sel.hi}] \\
Hopper & IQL & \Res{satmlrev.p1.hopper.iql.delta} [\Res{satmlrev.p1.hopper.iql.delta.lo}, \Res{satmlrev.p1.hopper.iql.delta.hi}] & \Res{satmlrev.p1.hopper.iql.sel} [\Res{satmlrev.p1.hopper.iql.sel.lo}, \Res{satmlrev.p1.hopper.iql.sel.hi}] \\
Hopper & TD3+BC & \Res{satmlrev.p1.hopper.td3bc.delta} [\Res{satmlrev.p1.hopper.td3bc.delta.lo}, \Res{satmlrev.p1.hopper.td3bc.delta.hi}] & \Res{satmlrev.p1.hopper.td3bc.sel} [\Res{satmlrev.p1.hopper.td3bc.sel.lo}, \Res{satmlrev.p1.hopper.td3bc.sel.hi}] \\
Pen & IQL & \Res{satmlrev.p1.pen.iql.delta} [\Res{satmlrev.p1.pen.iql.delta.lo}, \Res{satmlrev.p1.pen.iql.delta.hi}] & \Res{satmlrev.p1.pen.iql.sel} [\Res{satmlrev.p1.pen.iql.sel.lo}, \Res{satmlrev.p1.pen.iql.sel.hi}] \\
\bottomrule
\end{tabular}
\end{table*}

\begin{table}[!htbp]
\caption{Supporting 20\% necessity results. The larger forget set strictly contains the 10\% set, but only one deployed checkpoint was evaluated on this frozen bank. The displayed ranges therefore summarize variation across three retained-data retrains conditional on that deployed model. They do not include deployed-seed uncertainty and are not interpreted as directly comparable confidence intervals to Table~\ref{tab:supp-necessity10}. CQL was not evaluated at 20\%.}
\label{tab:supp-necessity20}
\centering
\setlength{\tabcolsep}{4pt}
\begin{tabular}{llcc}
\toprule
Task & Algorithm & \shortstack{Retrain $\Delta_F$\\ 95\% CI} & \shortstack{Selective change\\mean} \\
\midrule
HalfCheetah & IQL & \Res{incompat.necessity.20.hc.iql.retrain.deltaf} [\Res{incompat.necessity.20.hc.iql.retrain.deltaf_lo}, \Res{incompat.necessity.20.hc.iql.retrain.deltaf_hi}] & \Res{incompat.necessity.20.hc.iql.retrain.selective} \\
HalfCheetah & TD3+BC & \Res{incompat.necessity.20.hc.td3bc.retrain.deltaf} [\Res{incompat.necessity.20.hc.td3bc.retrain.deltaf_lo}, \Res{incompat.necessity.20.hc.td3bc.retrain.deltaf_hi}] & \Res{incompat.necessity.20.hc.td3bc.retrain.selective} \\
Hopper & IQL & \Res{incompat.necessity.20.hopper.iql.retrain.deltaf} [\Res{incompat.necessity.20.hopper.iql.retrain.deltaf_lo}, \Res{incompat.necessity.20.hopper.iql.retrain.deltaf_hi}] & \Res{incompat.necessity.20.hopper.iql.retrain.selective} \\
Hopper & TD3+BC & \Res{incompat.necessity.20.hopper.td3bc.retrain.deltaf} [\Res{incompat.necessity.20.hopper.td3bc.retrain.deltaf_lo}, \Res{incompat.necessity.20.hopper.td3bc.retrain.deltaf_hi}] & \Res{incompat.necessity.20.hopper.td3bc.retrain.selective} \\
\bottomrule
\end{tabular}
\end{table}

\subsection{Value-estimate-only controls}
\label{app:sufficiency}
\label{app:cql-invariance}

After establishing that suppression is not required by retained-data retraining, we ask whether the same score can appear while the policy stays fixed. The value-estimate-only controls match the baseline's value suppression while copying the deployed policy exactly. A successful match shows that suppression alone cannot establish movement of the policy toward retraining.

We apply three transformations to the stored value estimates and keep the
deployed policy unchanged. Each transformation is matched to the change in
forget set value produced by the trajectory deletion baseline for the same
pairing of task and algorithm.

The \texttt{constant} control applies one global additive shift. The
\texttt{affine} control applies a positive affine transformation. The
state-dependent control (\texttt{state-shift}) applies one action-independent scalar to retained
evaluation samples and another to samples from the forget set. This last
control uses the same forget-set and retained-data partition as the evaluation. It
is a constructed test of the criterion rather than a learned unlearning
method.

Every control copies the deployed policy, so its actions equal those of the
no-op model exactly. The controls operate on recorded value arrays and do not
imply that every transformation would remain invariant during retraining. The
centered value-estimate distance first estimates an offset on retained samples and applies
that offset to forget set samples. A control with different offsets in the
two regions can therefore retain a large centered residual on the forget set.

\begin{proposition}[CQL policy-gradient invariance to state-only value shifts]
\label{prop:cql-invariance}
For the SAC-style CQL policy loss
$L_\pi(\theta)=\mathbb E_s[\mathbb E_{a\sim\pi_\theta(\cdot\mid s)}
(\alpha\log\pi_\theta(a\mid s)-\min_j Q_j(s,a))]$. Replace each $Q_j$ by
$Q'_j(s,a)=Q_j(s,a)+c(s)$ for the same action-independent $c(s)$. Then
$\nabla_\theta L'_\pi(\theta)=\nabla_\theta L_\pi(\theta)$.
\end{proposition}

The shifted Q-functions satisfy
\[
\min_j Q'_j(s,a)=\min_j Q_j(s,a)+c(s).
\]
It follows that
\[
L'_\pi=L_\pi-\mathbb E_s[c(s)].
\]
The added term does not depend on the policy parameters, so the policy gradient
is unchanged.

The result applies to the additive constant and state dependent controls when
the same transformation is applied to every Q-function in the CQL ensemble. It
does not cover the affine scaling control. It also does not directly apply to
the normalized policy objective in TD3+BC or to the advantage weighted policy in
IQL unless the separately learned value function is shifted consistently. We
therefore use the proposition only for the CQL interpretation.

\begin{table*}[t]
\centering
\setlength{\tabcolsep}{4pt}
\caption{Value-estimate distance from retraining on fixed forget-set samples for the trajectory-deletion baseline and three controls with an unchanged policy. Raw and centered distances are reported as normalized retraining error.
The selective column gives the forget set change minus the retained data
change. The constant control matches the forget set value reduction but has
zero selectivity. The state dependent control matches both the reduction and
selectivity of the baseline by construction in
\Res{final.control.selective.stateshift.matches} combinations. The policy is
unchanged for every control, showing that these value criteria can be
satisfied without policy change.}
\label{tab:supp-controls}
\begin{tabular}{@{}llccc@{}}
\toprule
Task and algorithm
& Method
& \shortstack{Forget-set value\\raw NRE}
& \shortstack{Forget-set value\\centered NRE}
& Selective \\
\midrule

HalfCheetah/CQL
& \shortstack{trajectory deletion\\baseline}
& \Res{incompat.control.hc.cql.target.criticnre}
& \Res{incompat.control.hc.cql.target.offcriticnre}
& \Res{incompat.control.hc.cql.target.selective} \\*

& constant
& \Res{incompat.control.hc.cql.constant.criticnre}
& \Res{incompat.control.hc.cql.constant.offcriticnre}
& \Res{incompat.control.hc.cql.constant.selective} \\*

& affine
& \Res{incompat.control.hc.cql.affine.criticnre}
& \Res{incompat.control.hc.cql.affine.offcriticnre}
& \Res{incompat.control.hc.cql.affine.selective} \\*

& state-shift
& \Res{incompat.control.hc.cql.stateshift.criticnre}
& \Res{incompat.control.hc.cql.stateshift.offcriticnre}
& \Res{incompat.control.hc.cql.stateshift.selective} \\
\addlinespace

HalfCheetah/IQL
& \shortstack{trajectory deletion\\baseline}
& \Res{incompat.control.hc.iql.target.criticnre}
& \Res{incompat.control.hc.iql.target.offcriticnre}
& \Res{incompat.control.hc.iql.target.selective} \\*

& constant
& \Res{incompat.control.hc.iql.constant.criticnre}
& \Res{incompat.control.hc.iql.constant.offcriticnre}
& \Res{incompat.control.hc.iql.constant.selective} \\*

& affine
& \Res{incompat.control.hc.iql.affine.criticnre}
& \Res{incompat.control.hc.iql.affine.offcriticnre}
& \Res{incompat.control.hc.iql.affine.selective} \\*

& state-shift
& \Res{incompat.control.hc.iql.stateshift.criticnre}
& \Res{incompat.control.hc.iql.stateshift.offcriticnre}
& \Res{incompat.control.hc.iql.stateshift.selective} \\
\addlinespace

HalfCheetah/TD3+BC
& \shortstack{trajectory deletion\\baseline}
& \Res{incompat.control.hc.td3bc.target.criticnre}
& \Res{incompat.control.hc.td3bc.target.offcriticnre}
& \Res{incompat.control.hc.td3bc.target.selective} \\*

& constant
& \Res{incompat.control.hc.td3bc.constant.criticnre}
& \Res{incompat.control.hc.td3bc.constant.offcriticnre}
& \Res{incompat.control.hc.td3bc.constant.selective} \\*

& affine
& \Res{incompat.control.hc.td3bc.affine.criticnre}
& \Res{incompat.control.hc.td3bc.affine.offcriticnre}
& \Res{incompat.control.hc.td3bc.affine.selective} \\*

& state-shift
& \Res{incompat.control.hc.td3bc.stateshift.criticnre}
& \Res{incompat.control.hc.td3bc.stateshift.offcriticnre}
& \Res{incompat.control.hc.td3bc.stateshift.selective} \\
\addlinespace

Hopper/CQL
& \shortstack{trajectory deletion\\baseline}
& \Res{incompat.control.hopper.cql.target.criticnre}
& \Res{incompat.control.hopper.cql.target.offcriticnre}
& \Res{incompat.control.hopper.cql.target.selective} \\*

& constant
& \Res{incompat.control.hopper.cql.constant.criticnre}
& \Res{incompat.control.hopper.cql.constant.offcriticnre}
& \Res{incompat.control.hopper.cql.constant.selective} \\*

& affine
& \Res{incompat.control.hopper.cql.affine.criticnre}
& \Res{incompat.control.hopper.cql.affine.offcriticnre}
& \Res{incompat.control.hopper.cql.affine.selective} \\*

& state-shift
& \Res{incompat.control.hopper.cql.stateshift.criticnre}
& \Res{incompat.control.hopper.cql.stateshift.offcriticnre}
& \Res{incompat.control.hopper.cql.stateshift.selective} \\
\addlinespace

Hopper/IQL
& \shortstack{trajectory deletion\\baseline}
& \Res{incompat.control.hopper.iql.target.criticnre}
& \Res{incompat.control.hopper.iql.target.offcriticnre}
& \Res{incompat.control.hopper.iql.target.selective} \\*

& constant
& \Res{incompat.control.hopper.iql.constant.criticnre}
& \Res{incompat.control.hopper.iql.constant.offcriticnre}
& \Res{incompat.control.hopper.iql.constant.selective} \\*

& affine
& \Res{incompat.control.hopper.iql.affine.criticnre}
& \Res{incompat.control.hopper.iql.affine.offcriticnre}
& \Res{incompat.control.hopper.iql.affine.selective} \\*

& state-shift
& \Res{incompat.control.hopper.iql.stateshift.criticnre}
& \Res{incompat.control.hopper.iql.stateshift.offcriticnre}
& \Res{incompat.control.hopper.iql.stateshift.selective} \\
\addlinespace

Hopper/TD3+BC
& \shortstack{trajectory deletion\\baseline}
& \Res{incompat.control.hopper.td3bc.target.criticnre}
& \Res{incompat.control.hopper.td3bc.target.offcriticnre}
& \Res{incompat.control.hopper.td3bc.target.selective} \\*

& constant
& \Res{incompat.control.hopper.td3bc.constant.criticnre}
& \Res{incompat.control.hopper.td3bc.constant.offcriticnre}
& \Res{incompat.control.hopper.td3bc.constant.selective} \\*

& affine
& \Res{incompat.control.hopper.td3bc.affine.criticnre}
& \Res{incompat.control.hopper.td3bc.affine.offcriticnre}
& \Res{incompat.control.hopper.td3bc.affine.selective} \\*

& state-shift
& \Res{incompat.control.hopper.td3bc.stateshift.criticnre}
& \Res{incompat.control.hopper.td3bc.stateshift.offcriticnre}
& \Res{incompat.control.hopper.td3bc.stateshift.selective} \\
\addlinespace

Pen/IQL
& \shortstack{trajectory deletion\\baseline}
& \Res{incompat.control.pen.iql.target.criticnre}
& \Res{incompat.control.pen.iql.target.offcriticnre}
& \Res{incompat.control.pen.iql.target.selective} \\*

& constant
& \Res{incompat.control.pen.iql.constant.criticnre}
& \Res{incompat.control.pen.iql.constant.offcriticnre}
& \Res{incompat.control.pen.iql.constant.selective} \\*

& affine
& \Res{incompat.control.pen.iql.affine.criticnre}
& \Res{incompat.control.pen.iql.affine.offcriticnre}
& \Res{incompat.control.pen.iql.affine.selective} \\*

& state-shift
& \Res{incompat.control.pen.iql.stateshift.criticnre}
& \Res{incompat.control.pen.iql.stateshift.offcriticnre}
& \Res{incompat.control.pen.iql.stateshift.selective} \\

\bottomrule
\end{tabular}
\end{table*}

\subsection{Uncertainty for the small-deletion comparison}
\label{app:hierarchy-ci}

The main audit compares each unlearning checkpoint with two references, retained-data retraining and the unchanged no-op model. This subsection asks whether apparent improvements or degradations survive seed uncertainty. The reported intervals therefore quantify confidence around the same no-op-relative ratios shown in the main table rather than introducing a new success criterion.

Main Table~\ref{tab:hierarchy-main} divides the mean distance from the
trajectory deletion baseline to retraining by the corresponding mean distance
from no-op to retraining. Table~\ref{tab:supp-hierarchy-ci} reports 95\%
percentile bootstrap intervals for these ratios. The bootstrap resamples
paired seed records 5,000 times using random seed 0.

Section~\ref{sec:hierarchy} uses a separate bootstrap over paired differences
for its directional statements. The ratio and difference analyses agree on
whether the interval excludes the no-op reference for every corresponding
metric and combination. Two intervals are shown to three decimal places
because rounding to two decimals would hide whether they cross $1$.

\begin{table}[!htbp]
\caption{Paired bootstrap confidence intervals for the ratios in main
Table~\ref{tab:hierarchy-main}. Each ratio compares the distance from the
trajectory deletion baseline to retraining with the distance from no-op to
retraining. An interval below $1$ indicates improvement over doing nothing.
An interval above $1$ indicates greater distance from retraining. Point
estimates are reported in the main table.}
\label{tab:supp-hierarchy-ci}
\centering
\setlength{\tabcolsep}{1.8pt}
\begin{tabular}{@{}lcccc@{}}
\toprule
& \multicolumn{2}{c}{\textbf{Value}} & \multicolumn{2}{c}{\textbf{Behavior}} \\
\cmidrule(lr){2-3}\cmidrule(l){4-5}
Setting & Raw & Centered & Action & Visitation \\
\midrule
HC/CQL & [\Res{final.ratio.hc.cql.critic.lo}, \Res{final.ratio.hc.cql.critic.hi}] & [\Res{final.ratio.hc.cql.offcritic.lo}, \Res{final.ratio.hc.cql.offcritic.hi}] & [\Res{final.ratio.hc.cql.action.lo}, \Res{final.ratio.hc.cql.action.hi}] & [\Res{final.ratio.hc.cql.rollout.lo}, \Res{final.ratio.hc.cql.rollout.hi}] \\
HC/IQL & [\Res{final.ratio.hc.iql.critic.lo}, \Res{final.ratio.hc.iql.critic.hi}] & [\Res{final.ratio.hc.iql.offcritic.lo}, \Res{final.ratio.hc.iql.offcritic.hi}] & [\Res{final.ratio.hc.iql.action.lo}, \Res{final.ratio.hc.iql.action.hi}] & [\Res{final.ratio.hc.iql.rollout.lo}, \Res{final.ratio.hc.iql.rollout.hi}] \\
HC/TD3+BC & [\Res{final.ratio.hc.td3bc.critic.lo}, \Res{final.ratio.hc.td3bc.critic.hi}] & [\Res{final.ratio.hc.td3bc.offcritic.lo}, \Res{final.ratio.hc.td3bc.offcritic.hi}] & [\Res{final.ratio3.hc.td3bc.action.lo}, \Res{final.ratio3.hc.td3bc.action.hi}] & [\Res{final.ratio.hc.td3bc.rollout.lo}, \Res{final.ratio.hc.td3bc.rollout.hi}] \\
Hopper/CQL & [\Res{final.ratio.hopper.cql.critic.lo}, \Res{final.ratio.hopper.cql.critic.hi}] & [\Res{final.ratio.hopper.cql.offcritic.lo}, \Res{final.ratio.hopper.cql.offcritic.hi}] & [\Res{final.ratio.hopper.cql.action.lo}, \Res{final.ratio.hopper.cql.action.hi}] & [\Res{final.ratio.hopper.cql.rollout.lo}, \Res{final.ratio.hopper.cql.rollout.hi}] \\
Hopper/IQL & [\Res{final.ratio.hopper.iql.critic.lo}, \Res{final.ratio.hopper.iql.critic.hi}] & [\Res{final.ratio.hopper.iql.offcritic.lo}, \Res{final.ratio.hopper.iql.offcritic.hi}] & [\Res{final.ratio.hopper.iql.action.lo}, \Res{final.ratio.hopper.iql.action.hi}] & [\Res{final.ratio3.hopper.iql.rollout.lo}, \Res{final.ratio3.hopper.iql.rollout.hi}] \\
Hopper/TD3+BC & [\Res{final.ratio.hopper.td3bc.critic.lo}, \Res{final.ratio.hopper.td3bc.critic.hi}] & [\Res{final.ratio.hopper.td3bc.offcritic.lo}, \Res{final.ratio.hopper.td3bc.offcritic.hi}] & [\Res{final.ratio.hopper.td3bc.action.lo}, \Res{final.ratio.hopper.td3bc.action.hi}] & [\Res{final.ratio.hopper.td3bc.rollout.lo}, \Res{final.ratio.hopper.td3bc.rollout.hi}] \\
Pen/IQL & [\Res{final.ratio.pen.iql.critic.lo}, \Res{final.ratio.pen.iql.critic.hi}] & [\Res{final.ratio.pen.iql.offcritic.lo}, \Res{final.ratio.pen.iql.offcritic.hi}] & [\Res{final.ratio.pen.iql.action.lo}, \Res{final.ratio.pen.iql.action.hi}] & [\Res{final.ratio.pen.iql.rollout.lo}, \Res{final.ratio.pen.iql.rollout.hi}] \\
\bottomrule
\end{tabular}
\end{table}

\subsection{Reference scales and behavioral separation}
\label{app:closedloop}

The no-op ratio answers whether a method closes the gap left by doing nothing. NRE answers a different question, namely how large the remaining discrepancy is compared with ordinary variation between independent retraining runs. We report both because a small improvement over no-op can still leave a candidate far outside normal retraining variation, and a large ratio can also be amplified when the no-op gap is already small.

Table~\ref{tab:room-full} reports the no-op behavioral reference used to decide where a candidate has measurable room to move toward retained-data retraining.

\begin{table}[!htbp]
\caption{Behavioral separation left by doing nothing. NRE $=1$ is ordinary retrain-to-retrain variation. The first seven rows use the 10\% deletion, and the last row is the expert-source deletion used for the large-deletion evaluation.}
\label{tab:room-full}
\centering
\small
\setlength{\tabcolsep}{3.7pt}
\begin{tabular}{@{}lcc@{}}
\toprule
Setting & Action NRE & Rollout-state NRE \\
\midrule
HC/CQL & \Res{final.t15.hc.cql.noop.forgetaction} & \Res{final.t15.hc.cql.noop.rollout} \\
HC/IQL & \Res{final.t15.hc.iql.noop.forgetaction} & \Res{final.t15.hc.iql.noop.rollout} \\
HC/TD3+BC & \Res{final.t15.hc.td3bc.noop.forgetaction} & \Res{final.t15.hc.td3bc.noop.rollout} \\
Hopper/CQL & \Res{final.t15.hopper.cql.noop.forgetaction} & \Res{final.t15.hopper.cql.noop.rollout} \\
Hopper/IQL & \Res{final.t15.hopper.iql.noop.forgetaction} & \Res{final.t15.hopper.iql.noop.rollout} \\
Hopper/TD3+BC & \Res{final.t15.hopper.td3bc.noop.forgetaction} & \Res{final.t15.hopper.td3bc.noop.rollout} \\
Pen/IQL & \Res{final.t15.pen.iql.noop.forgetaction} & \Res{final.t15.pen.iql.noop.rollout} \\
\midrule
Expert-source HC/TD3+BC & \Res{dose.noop.action} & \Res{dose.noop.visited} \\
\bottomrule
\end{tabular}
\end{table}

Table~\ref{tab:supp-closedloop} presents the same value and behavioral
hierarchy using variation among retrained models as the reference. It places
the baseline and no-op value-estimate distances in the same column so that the
available improvement over doing nothing is visible. The action column uses
the fixed states from the forget set that are used in main
Table~\ref{tab:hierarchy-main}.

\begin{table*}[!htbp]
\caption{Trajectory deletion baseline at its default setting across
all seven combinations. Normalized retraining error divides each distance by
variation among independently retrained models. A value near $1$ is therefore
approximately one width of variation across retraining seeds. The value comparison
column reports the baseline and no-op values on the same retained evaluation
samples. Action distance uses fixed states from the forget set. Return ratios
can become large when variation among retrained models is small, so the no-op
return ratio is shown beside the baseline value. Rollout-state distance is
computed from the fixed environment rollout campaign.}
\label{tab:supp-closedloop}
\centering
\begin{tabular}{@{}llccccc@{}}
\toprule
Task & Algorithm & \shortstack{Value NRE\\baseline / no-op} & \shortstack{Action NRE\\forget-set states} & \shortstack{Return\\NRE} & \shortstack{No-op return\\NRE} & \shortstack{Rollout-state\\NRE} \\
\midrule
HalfCheetah & CQL & \Res{incompat.closedloop.hc.cql.critic} / \Res{final.noopnre.hc.cql.rawcritic} & \Res{final.baselinenre.hc.cql.forgetaction} & \Res{incompat.closedloop.hc.cql.ret} & \Res{final.return.hc.cql.noop} & \Res{incompat.closedloop.hc.cql.sv} \\
HalfCheetah & IQL & \Res{incompat.closedloop.hc.iql.critic} / \Res{final.noopnre.hc.iql.rawcritic} & \Res{final.baselinenre.hc.iql.forgetaction} & \Res{incompat.closedloop.hc.iql.ret} & \Res{final.return.hc.iql.noop} & \Res{incompat.closedloop.hc.iql.sv} \\
HalfCheetah & TD3+BC & \Res{incompat.closedloop.hc.td3bc.critic} / \Res{final.noopnre.hc.td3bc.rawcritic} & \Res{final.baselinenre.hc.td3bc.forgetaction} & \Res{incompat.closedloop.hc.td3bc.ret} & \Res{final.return.hc.td3bc.noop} & \Res{incompat.closedloop.hc.td3bc.sv} \\
Hopper & CQL & \Res{incompat.closedloop.hopper.cql.critic} / \Res{final.noopnre.hopper.cql.rawcritic} & \Res{final.baselinenre.hopper.cql.forgetaction} & \Res{incompat.closedloop.hopper.cql.ret} & \Res{final.return.hopper.cql.noop} & \Res{incompat.closedloop.hopper.cql.sv} \\
Hopper & IQL & \Res{incompat.closedloop.hopper.iql.critic} / \Res{final.noopnre.hopper.iql.rawcritic} & \Res{final.baselinenre.hopper.iql.forgetaction} & \Res{incompat.closedloop.hopper.iql.ret} & \Res{final.return.hopper.iql.noop} & \Res{incompat.closedloop.hopper.iql.sv} \\
Hopper & TD3+BC & \Res{incompat.closedloop.hopper.td3bc.critic} / \Res{final.noopnre.hopper.td3bc.rawcritic} & \Res{final.baselinenre.hopper.td3bc.forgetaction} & \Res{incompat.closedloop.hopper.td3bc.ret} & \Res{final.return.hopper.td3bc.noop} & \Res{incompat.closedloop.hopper.td3bc.sv} \\
Pen & IQL & \Res{incompat.closedloop.pen.iql.critic} / \Res{final.noopnre.pen.iql.rawcritic} & \Res{final.baselinenre.pen.iql.forgetaction} & \Res{incompat.closedloop.pen.iql.ret} & \Res{final.return.pen.iql.noop} & \Res{incompat.closedloop.pen.iql.sv} \\
\bottomrule
\end{tabular}
\end{table*}

\begin{figure*}[!t]
\centering
\includegraphics[width=\textwidth]{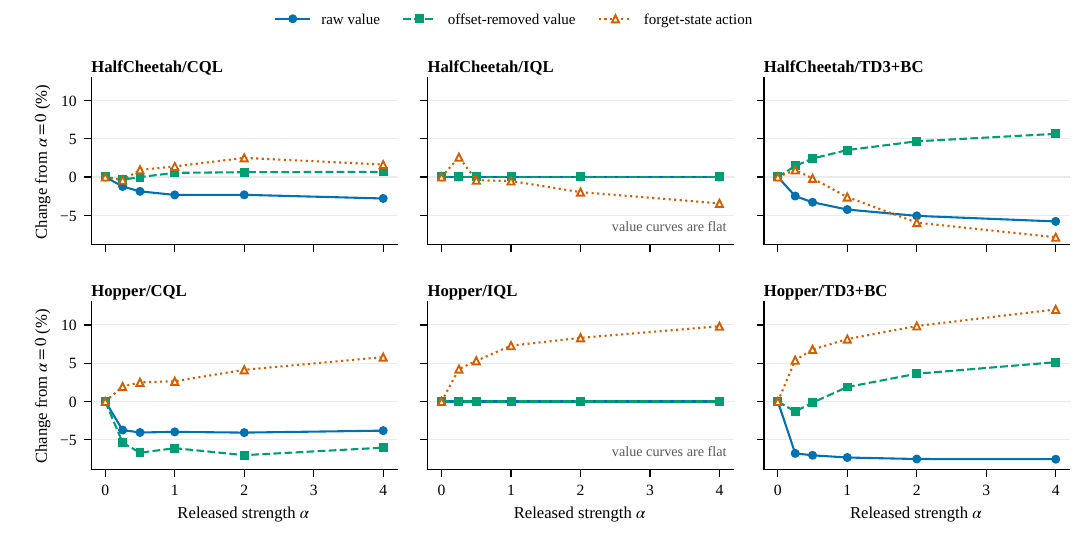}
\caption{Released-strength implementation check at the 10\% forget fraction. Each panel reports change in distance from retraining relative to the stored checkpoint at strength $\alpha=0$. In the released IQL path, the strength-controlled Q-value ascent term is inactive, so the recorded Q arrays are identical across tested strengths even though the policies differ. We therefore do not interpret nominal $\alpha$ as a controlled change in value suppression.}
\label{fig:supp-strength}
\end{figure*}

\begin{figure*}[!t]
\centering
\includegraphics[width=\textwidth]{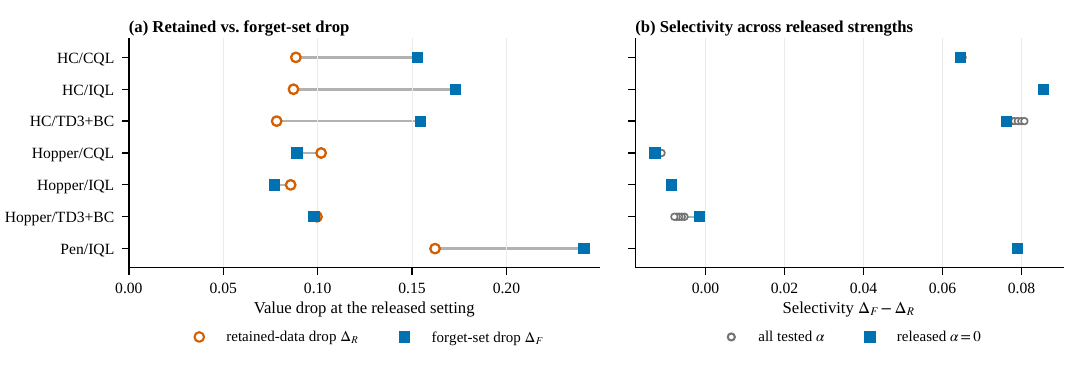}
\caption{Selectivity of value suppression. Panel (a) compares the value
reduction on retained data, $\Delta_R$, with the reduction on the forget set,
$\Delta_F$, at the released checkpoint. Each line represents one pairing of
task and algorithm. Panel (b) reports $\Delta_F-\Delta_R$ over the full
strength sweep. Positive values indicate greater suppression on forget-set
samples. Zero indicates equal reductions on retained and forget-set samples.
The selective component changes little within most combinations as strength
increases. Values come from the three-seed strength-sweep runs, so they can differ slightly from the default-setting values in the main text.}
\label{fig:supp-selectivity}
\end{figure*}

\subsection{Large deletion with expert-source removal}
\label{app:source-deletion}

At the 10\% deletion, the deployed agent is already close to retraining in several combinations (Table~\ref{tab:room-full}). In HalfCheetah, the 10\% forget set leaves 600 expert episodes in the retained data. Before launching new runs, we therefore preregistered one larger deletion that removes all expert data the deployed agent trained on. The deployed agent trains on the first 90\% of the episodes of \texttt{halfcheetah-medium-expert-v0}, which is 1,802 of 2,003 episodes, comprising all 1,002 medium episodes and 800 of the 1,001 expert episodes. The remaining 201 expert episodes lie in the held-out final block, which no model trains on. Deleting the 800 expert training episodes, 44.4\% of the training episodes, leaves exactly the medium dataset, verified byte for byte.

We use TD3+BC because the preregistered design builds on TD3+BC agents trained on the medium source alone, which is exactly the retained data for this deletion. Those earlier runs had not saved model weights, so three retrains were trained anew with the default TD3+BC settings, which is recorded as a deviation in the preregistration record. The reference consists of these three retrains and one deployed checkpoint. Three trajectory-deletion runs are evaluated on one common evaluation bank with the same action and rollout metrics used in the main evaluation.

The deletion creates a clear retraining target. The deployed agent has action NRE on forget-set states \Res{satmlrev.expa.action.noop} [\Res{satmlrev.expa.action.noop.lo}, \Res{satmlrev.expa.action.noop.hi}] and rollout-state NRE \Res{satmlrev.expa.visit.noop} [\Res{satmlrev.expa.visit.noop.lo}, \Res{satmlrev.expa.visit.noop.hi}]. Both 95\% lower bounds exceed $1$, the level of ordinary retrain-to-retrain variation.

\noindent\textit{Evaluation states from held-out episodes.} The forget-set evaluation bank samples 20,000 states from all expert-source episodes, so 4,025 of them (20.1\%) come from the 201 held-out expert episodes that the deployed agent never trained on. Recomputing every forget-set measure on the 15,975 states from training episodes changes the no-op action NRE from 2.404 to 2.416 and every other forget-set measure by at most 0.002. No conclusion changes.

\begin{table*}[!t]
\caption{Expert-source HalfCheetah/TD3+BC deletion test. Candidate/no-op is the candidate's distance from the retained-data retrain divided by the unchanged model's distance. Values below 1 move toward retraining, and values above 1 move away. At its default setting, the method closes only a small part of the action gap, while rollout and retained-state behavior move farther away even though the value estimate moves toward retraining.}
\label{tab:supp-source-deletion}
\centering
\begin{tabular}{lccc}
\toprule
Measurement & No-op reference & Candidate/no-op range & Reading \\
\midrule
Action on forget-set states & \Res{satmlrev.expa.action.noop} NRE & \Res{satmlrev.expa.action.ratio.lo}-\Res{satmlrev.expa.action.ratio.hi} & 3-4\% closer \\
Rollout-state distribution & \Res{satmlrev.expa.visit.noop} NRE & \Res{satmlrev.expa.visit.ratio.lo}-\Res{satmlrev.expa.visit.ratio.hi} & 2-10\% farther \\
Retained-state action & - & \Res{satmlrev.expa.retainaction.ratio.lo}-\Res{satmlrev.expa.retainaction.ratio.hi} & 31-36\% farther \\
Forget-set value distance & - & \Res{satmlrev.expa.critic.ratio.lo}-\Res{satmlrev.expa.critic.ratio.hi} & about 20\% closer \\
Centered forget-set value distance & - & \Res{satmlrev.expa.criticcenter.ratio.lo}-\Res{satmlrev.expa.criticcenter.ratio.hi} & about 30\% closer \\
\bottomrule
\end{tabular}
\end{table*}

Returns provide an independent behavioral check at the baseline default. Retained-data retrains return between \Res{satmlrev.expa.retrain.return.lo} and \Res{satmlrev.expa.retrain.return.hi}, while the unchanged medium-expert model returns \Res{satmlrev.expa.noop.return}. The three default unlearning runs return between \Res{satmlrev.expa.td.return.lo} and \Res{satmlrev.expa.td.return.hi}. They therefore remain near the unchanged expert-level behavior rather than the retained-data retraining target (Table~\ref{tab:supp-source-deletion}). Retained-data retraining produces forget-set suppression between \Res{satmlrev.expa.retrain.delta.lo} and \Res{satmlrev.expa.retrain.delta.hi}. The baseline default produces suppression between \Res{satmlrev.expa.td.delta.lo} and \Res{satmlrev.expa.td.delta.hi}. This motivates the update-budget sweep below, because the default setting faces a large behavioral gap but reaches only about one fifth of retraining's own suppression.

\noindent\textit{Update-budget sweep.}
\label{app:source-dose}
The sweep was fixed before any of its behavioral outputs were inspected. A preflight code check ruled out reward relabeling for this experiment, because TD3+BC's behavior-cloning term would keep training the policy on the forget-set trajectories' original actions. We therefore varied the length of the baseline's first stage instead. A one-seed pilot, using value quantities only, compared the released $\alpha$ parameter with longer first stages. Varying $\alpha$ left achieved $\Delta_F$ nearly flat, whereas $4\times$ and $16\times$ reached progressively larger suppression, and $16\times$ reached at least the suppression produced by retraining, the coverage requirement set in the plan. The grid was then fixed at a 2,000-step retained-data-only anchor, the baseline default, $4\times$, and $16\times$. The final 2,000-step retained-data stage is identical at every level, but the first stage alternates retained-data and forget-set updates in 1,000-step blocks, so retained-data training grows with the update budget. Table~\ref{tab:source-dose-updates} gives the audited counts.

\begin{table}[t]
\caption{Audited update counts for the preregistered expert-source update-budget settings. The 2,000-step anchor is the final retained-data stage alone. At the other levels, the first stage interleaves retained and forget-set updates, followed by a fixed 2,000-step retained-data stage.}
\label{tab:source-dose-updates}
\centering
\small
\setlength{\tabcolsep}{4.5pt}
\begin{tabular}{@{}lrr@{}}
\toprule
Level & Retained updates & Forget-set updates \\
\midrule
2k retained-data anchor & \Res{postb.retainonly.retainedupdates} & \Res{postb.retainonly.forgottenupdates} \\
Baseline default & \Res{postb.default.retainedupdates} & \Res{postb.default.forgottenupdates} \\
4$\times$ & \Res{postb.x4.retainedupdates} & \Res{postb.x4.forgottenupdates} \\
16$\times$ & \Res{postb.x16.retainedupdates} & \Res{postb.x16.forgottenupdates} \\
\bottomrule
\end{tabular}
\end{table}

\begin{figure*}[!t]
\centering
\includegraphics[width=\textwidth]{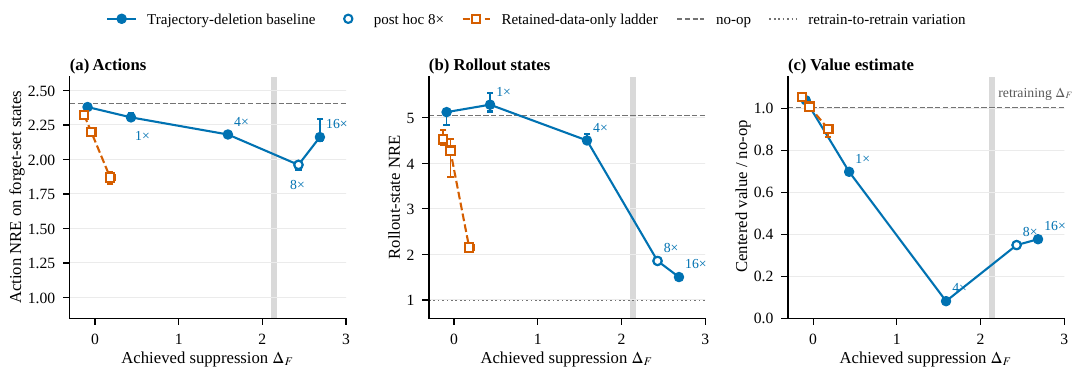}
\caption{Complete expert-source diagnostic trajectories. The preregistered baseline sweep, the additional post hoc intermediate checkpoint, and the retained-data-only ladder are plotted against achieved suppression. Markers show medians across three seeds, and whiskers show the observed range in both directions. The leftmost baseline point is the 2,000-step retained-data-only anchor, and labels give the update budget. The gray vertical band is the retained-data retraining suppression range. Panels (a) and (b) report normalized action and rollout-state distances, and panel (c) reports centered value-estimate distance relative to the unchanged model. This detailed view complements the budget-indexed summary in main-text Fig.~\ref{fig:whole-source-dose}.}
\label{fig:source-dose-full}
\end{figure*}

The preregistered sweep used three seeds at all four settings. The three baseline-default runs were reused from the preregistered expert-source experiment, and the other nine models were new. No run met the preregistered collapse rule. Table~\ref{tab:supp-source-dose} reports every level as an observed range across the three seeds (Fig.~\ref{fig:source-dose-full}). The $16\times$ setting is the only reported level that exceeds the retained-data retrain's $\Delta_F$ range, but it overshoots that narrow range rather than landing inside it.

\begin{table*}[!t]
\caption{Expert-source update-budget sweep, three seeds per setting. $G$ is the fraction of the no-op-to-retrain behavioral gap closed, with $G=0$ equal to no-op and $G=1$ at ordinary retrain-to-retrain variation. The centered value estimate column is candidate/no-op distance on the forget-set evaluation bank after estimating one additive offset on retained samples, as in the main paper. Ranges show the three training seeds.}
\label{tab:supp-source-dose}
\centering
\small
\setlength{\tabcolsep}{3.3pt}
\begin{tabular}{@{}lccccc@{}}
\toprule
Setting & $\Delta_F$ & Action NRE ($G$) & Rollout NRE ($G$) & \shortstack{Centered value\\/ no-op} & Return \\
\midrule
2k retained-data anchor & \Res{dose.retain.delta.lo}-\Res{dose.retain.delta.hi} & \Res{dose.retain.action.lo}-\Res{dose.retain.action.hi} (\Res{dose.retain.gaction.lo}-\Res{dose.retain.gaction.hi}) & \Res{dose.retain.visited.lo}-\Res{dose.retain.visited.hi} (\Res{dose.retain.gvisited.lo}-\Res{dose.retain.gvisited.hi}) & \Res{dose.retain.criticratio.lo}-\Res{dose.retain.criticratio.hi} & \Res{dose.retain.return.lo}-\Res{dose.retain.return.hi} \\
Baseline default & \Res{dose.default.delta.lo}-\Res{dose.default.delta.hi} & \Res{dose.default.action.lo}-\Res{dose.default.action.hi} (\Res{dose.default.gaction.lo}-\Res{dose.default.gaction.hi}) & \Res{dose.default.visited.lo}-\Res{dose.default.visited.hi} (\Res{dose.default.gvisited.lo}-\Res{dose.default.gvisited.hi}) & \Res{dose.default.criticratio.lo}-\Res{dose.default.criticratio.hi} & \Res{dose.default.return.lo}-\Res{dose.default.return.hi} \\
4$\times$ & \Res{dose.x4.delta.lo}-\Res{dose.x4.delta.hi} & \Res{dose.x4.action.lo}-\Res{dose.x4.action.hi} (\Res{dose.x4.gaction.lo}-\Res{dose.x4.gaction.hi}) & \Res{dose.x4.visited.lo}-\Res{dose.x4.visited.hi} (\Res{dose.x4.gvisited.lo}-\Res{dose.x4.gvisited.hi}) & \Res{dose.x4.criticratio.lo}-\Res{dose.x4.criticratio.hi} & \Res{dose.x4.return.lo}-\Res{dose.x4.return.hi} \\
16$\times$ & \Res{dose.x16.delta.lo}-\Res{dose.x16.delta.hi} & \Res{dose.x16.action.lo}-\Res{dose.x16.action.hi} (\Res{dose.x16.gaction.lo}-\Res{dose.x16.gaction.hi}) & \Res{dose.x16.visited.lo}-\Res{dose.x16.visited.hi} (\Res{dose.x16.gvisited.lo}-\Res{dose.x16.gvisited.hi}) & \Res{dose.x16.criticratio.lo}-\Res{dose.x16.criticratio.hi} & \Res{dose.x16.return.lo}-\Res{dose.x16.return.hi} \\
\bottomrule
\end{tabular}
\end{table*}

The preregistered plan defined a per-seed evaluation point as the checkpoint nearest retraining's $\Delta_F$. On this four-point grid the intermediate and $16\times$ settings are almost equidistant from the retraining range, so that nearest-neighbor rule becomes an unstable tie-break rather than a scientific distinction. The main paper instead reports the full preregistered update-budget curve and treats the $16\times$ level only as the observed point that crosses the coverage target in all three seeds. A post hoc $8\times$ point, reported separately below, was added only after the preregistered sweep and still lands above the retraining range.

Centered value-estimate distance uses the same definition throughout the paper. For each candidate-retrain pair, one additive offset is estimated from retained samples and removed from the forget-set difference. On the forget-set evaluation bank, this distance improves sharply through $4\times$ and partially rebounds at $16\times$, whereas raw forget-set distance and centered retained-data distance continue to improve at $16\times$. The rebound is therefore specific to the centered forget-set comparison. We do not claim that all value estimates move away from retraining at $16\times$. We claim only that achieved $\Delta_F$ and this centered value-distance measure do not move together.

\noindent\textit{Post hoc expert-source diagnostics.}
\label{app:postb-diagnostics}
The analyses in this subsection were selected after the preregistered sweep outputs were inspected. They are follow-up diagnostics, not part of the preregistered sweep. They address four interpretation questions. We ask whether the $16\times$ policy moved toward retraining, whether rollout similarity was mainly a speed effect, how much of the shift could be reproduced by prolonged retained-data optimization, and what an additional intermediate update budget would do. The same recorded evaluation outputs and export script reproduce every reported value of the preregistered sweep before any new quantity is computed.

\noindent\textit{Direction of policy change.}
For a candidate policy $\pi_c$, deployed policy $\pi_0$, and the mean retained-data retrain $\bar\pi_r$, let $d_c(s)=\pi_c(s)-\pi_0(s)$ and $d_r(s)=\bar\pi_r(s)-\pi_0(s)$. We report the aggregated projection
\[
P_{\mathrm{agg}}=\frac{\sum_s d_c(s)^\top d_r(s)}{\sum_s\|d_r(s)\|_2^2}.
\]
The reference is leave-one-retrain-out, so each retained-data retrain is scored against the direction constructed from the other two. On forget-set states, held-out retrains reach between \Res{postb.ref.retrainloopaggforgetlo} and \Res{postb.ref.retrainloopaggforgethi}. The largest-budget policies reach between \Res{postb.x16.pagg.lo} and \Res{postb.x16.pagg.hi}. On retained states, they reach between \Res{postb.x16.paggretain.lo} and \Res{postb.x16.paggretain.hi}. The retrain reference is between \Res{postb.ref.retrainloopaggretainlo} and \Res{postb.ref.retrainloopaggretainhi}. Thus the $16\times$ policy does move in the retraining direction, but remains well short of ordinary retraining. The per-state median uses a threshold fixed from the retrain direction alone and excludes the bottom 10\% of retrain-direction squared norms. The aggregate statistic above is the primary directional summary.

\noindent\textit{Velocity ablation.}
The stored HalfCheetah rollouts include forward velocity. Removing only that coordinate and recomputing the same rollout-state metric leaves gap closure between \Res{postb.x16.gvisitednovel.lo} and \Res{postb.x16.gvisitednovel.hi} at the largest budget. On the full state, gap closure is between \Res{postb.x16.gvisited.lo} and \Res{postb.x16.gvisited.hi}. The largest-budget policies have forward velocity between \Res{postb.x16.fwdvel.lo} and \Res{postb.x16.fwdvel.hi}, below the retrain mean \Res{postb.ref.retrainfwdvel} and the no-op value \Res{postb.ref.noopfwdvel}. The rollout-state gap closure therefore persists after removing the forward-velocity coordinate and is not explained by matching medium-data speed alone.

\noindent\textit{Retained-data-only update-count control.}
We trained the same deployed checkpoint on retained data only for 6,000, 18,000, and 66,000 updates, matching the retained-data update counts at the corresponding baseline settings. These controls use no forget-set updates. They match update count, not necessarily the retained-data objective used inside the method's first stage. Table~\ref{tab:postb-controls} summarizes the follow-up levels, and Table~\ref{tab:matched} pairs each ladder level with the baseline setting that has the same number of retained-data updates (plotted in Fig.~\ref{fig:whole-source-dose}).

\begin{table}[!htbp]
\caption{What the forget-set updates add at the large deletion (values plotted in Fig.~\ref{fig:whole-source-dose}). Each budget pairs the trajectory-deletion baseline with retained-data-only training that performs the same number of retained-data updates and no forget-set updates (follow-up controls). Entries are medians over three seeds, and ranges are in Tables~\ref{tab:supp-source-dose} and~\ref{tab:postb-controls}. Centered value distance is the distance to retrained value estimates relative to the deployed agent's ($1$ = unchanged). Gap closure is $0$ at the deployed agent and $1$ at retraining. Retraining reaches $\Delta_F$ between \Res{dose.retrain.delta.lo} and \Res{dose.retrain.delta.hi}.}
\label{tab:matched}
\centering
\small
\setlength{\tabcolsep}{2.5pt}
\begin{tabular}{@{}llrrrr@{}}
\toprule
\shortstack[l]{Retained\\updates} & Training & $\Delta_F$ & \shortstack{Centered\\value distance} & \shortstack{Action\\closure} & \shortstack{Rollout\\closure} \\
\midrule
6,000 & Baseline (default) & \Res{dose.default.delta.med} & \Res{dose.default.criticratio.med} & \Res{dose.default.gaction.med} & \Res{dose.default.gvisited.med} \\
      & Retained only & \Res{postb.ladder6k.delta.med} & \Res{postb.ladder6k.criticratio.med} & \Res{postb.ladder6k.gaction.med} & \Res{postb.ladder6k.gvisited.med} \\
\addlinespace
18,000 & Baseline ($4\times$) & \Res{dose.x4.delta.med} & \Res{dose.x4.criticratio.med} & \Res{dose.x4.gaction.med} & \Res{dose.x4.gvisited.med} \\
       & Retained only & \Res{postb.ladder18k.delta.med} & \Res{postb.ladder18k.criticratio.med} & \Res{postb.ladder18k.gaction.med} & \Res{postb.ladder18k.gvisited.med} \\
\addlinespace
66,000 & Baseline ($16\times$) & \Res{dose.x16.delta.med} & \Res{dose.x16.criticratio.med} & \Res{dose.x16.gaction.med} & \Res{dose.x16.gvisited.med} \\
       & Retained only & \Res{postb.ladder66k.delta.med} & \Res{postb.ladder66k.criticratio.med} & \Res{postb.ladder66k.gaction.med} & \Res{postb.ladder66k.gvisited.med} \\
\bottomrule
\end{tabular}
\end{table}

\begin{table*}[!t]
\caption{Post hoc expert-source diagnostics, three seeds per level. The retained-data-only ladder matches retained-update counts but uses no forget-set updates. $P_{\mathrm{agg}}$ is the policy displacement on forget-set states projected onto the retained-data-retrain direction. $G_{\mathrm{vis},-v_x}$ recomputes rollout gap closure after removing forward velocity. These follow-up controls were added after the preregistered sweep.}
\label{tab:postb-controls}
\centering
\small
\setlength{\tabcolsep}{3.2pt}
\begin{tabular}{@{}lcccccc@{}}
\toprule
Level & $\Delta_F$ & $G_{\mathrm{action}}$ & $P_{\mathrm{agg}}$ & $G_{\mathrm{visited}}$ & $G_{\mathrm{vis},-v_x}$ & Value/no-op \\
\midrule
Retained-data 6k & \Res{postb.ladder6k.delta.lo}-\Res{postb.ladder6k.delta.hi} & \Res{postb.ladder6k.gaction.lo}-\Res{postb.ladder6k.gaction.hi} & \Res{postb.ladder6k.pagg.lo}-\Res{postb.ladder6k.pagg.hi} & \Res{postb.ladder6k.gvisited.lo}-\Res{postb.ladder6k.gvisited.hi} & \Res{postb.ladder6k.gvisitednovel.lo}-\Res{postb.ladder6k.gvisitednovel.hi} & \Res{postb.ladder6k.criticratio.lo}-\Res{postb.ladder6k.criticratio.hi} \\
Retained-data 18k & \Res{postb.ladder18k.delta.lo}-\Res{postb.ladder18k.delta.hi} & \Res{postb.ladder18k.gaction.lo}-\Res{postb.ladder18k.gaction.hi} & \Res{postb.ladder18k.pagg.lo}-\Res{postb.ladder18k.pagg.hi} & \Res{postb.ladder18k.gvisited.lo}-\Res{postb.ladder18k.gvisited.hi} & \Res{postb.ladder18k.gvisitednovel.lo}-\Res{postb.ladder18k.gvisitednovel.hi} & \Res{postb.ladder18k.criticratio.lo}-\Res{postb.ladder18k.criticratio.hi} \\
Retained-data 66k & \Res{postb.ladder66k.delta.lo}-\Res{postb.ladder66k.delta.hi} & \Res{postb.ladder66k.gaction.lo}-\Res{postb.ladder66k.gaction.hi} & \Res{postb.ladder66k.pagg.lo}-\Res{postb.ladder66k.pagg.hi} & \Res{postb.ladder66k.gvisited.lo}-\Res{postb.ladder66k.gvisited.hi} & \Res{postb.ladder66k.gvisitednovel.lo}-\Res{postb.ladder66k.gvisitednovel.hi} & \Res{postb.ladder66k.criticratio.lo}-\Res{postb.ladder66k.criticratio.hi} \\
$8\times$ post hoc & \Res{postb.x8.delta.lo}-\Res{postb.x8.delta.hi} & \Res{postb.x8.gaction.lo}-\Res{postb.x8.gaction.hi} & \Res{postb.x8.pagg.lo}-\Res{postb.x8.pagg.hi} & \Res{postb.x8.gvisited.lo}-\Res{postb.x8.gvisited.hi} & \Res{postb.x8.gvisitednovel.lo}-\Res{postb.x8.gvisitednovel.hi} & \Res{postb.x8.criticratio.lo}-\Res{postb.x8.criticratio.hi} \\
$16\times$ preregistered & \Res{postb.x16.delta.lo}-\Res{postb.x16.delta.hi} & \Res{postb.x16.gaction.lo}-\Res{postb.x16.gaction.hi} & \Res{postb.x16.pagg.lo}-\Res{postb.x16.pagg.hi} & \Res{postb.x16.gvisited.lo}-\Res{postb.x16.gvisited.hi} & \Res{postb.x16.gvisitednovel.lo}-\Res{postb.x16.gvisitednovel.hi} & \Res{postb.x16.criticratio.lo}-\Res{postb.x16.criticratio.hi} \\
\bottomrule
\end{tabular}
\end{table*}

At 66,000 retained-data-only updates, ordinary training closes between \Res{postb.ladder66k.gvisited.lo} and \Res{postb.ladder66k.gvisited.hi} of the rollout gap. The matched baseline closes between \Res{postb.x16.gvisited.lo} and \Res{postb.x16.gvisited.hi}. The retained-data-only control produces suppression between \Res{postb.ladder66k.delta.lo} and \Res{postb.ladder66k.delta.hi}, which is below the baseline default range from \Res{postb.default.delta.lo} to \Res{postb.default.delta.hi}. Its centered value distance remains between \Res{postb.ladder66k.criticratio.lo} and \Res{postb.ladder66k.criticratio.hi} of the no-op distance. The achieved-$\Delta_F$ ranges of the two training routes do not overlap, so no equal-suppression comparison is made. The control instead shows that most of the rollout shift can be reproduced by prolonged retained-data training with little suppression. The trajectory-deletion baseline closes an additional portion of the rollout gap beyond this retained-data-only control.

The two action summaries order the routes differently. Retained-data-only training at 66,000 updates closes between \Res{postb.ladder66k.gaction.lo} and \Res{postb.ladder66k.gaction.hi} of the action-distance gap. The matched baseline closes between \Res{postb.x16.gaction.lo} and \Res{postb.x16.gaction.hi}. The directional projection is between \Res{postb.ladder66k.pagg.lo} and \Res{postb.ladder66k.pagg.hi} for retained-data-only training and between \Res{postb.x16.pagg.lo} and \Res{postb.x16.pagg.hi} for the matched baseline. The prespecified hypothesis that the trajectory-deletion path would have near-zero or negative directional projection is therefore not supported. Both routes move actions on forget-set states toward retraining, but neither reaches the held-out retained-data retrain directional reference.

\noindent\textit{Post hoc $8\times$ point.}
The added $8\times$ level performs \Res{postb.x8.retainedupdates} retained-data and \Res{postb.x8.forgottenupdates} forget-set updates. It reaches $\Delta_F$ between \Res{postb.x8.delta.lo} and \Res{postb.x8.delta.hi}, already above the retrain range rather than inside it. Rollout gap closure is between \Res{postb.x8.gvisited.lo} and \Res{postb.x8.gvisited.hi}. Action gap closure is between \Res{postb.x8.gaction.lo} and \Res{postb.x8.gaction.hi}, which is larger than at the largest preregistered budget. We therefore add no further update-budget setting and do not interpolate a primary result at the retraining range.

\noindent\textit{Rollout-state scaling sensitivity.}
The manuscript's rollout-state metric scales each dimension by the pooled standard deviation of the two rollout samples being compared. As a sensitivity check, we instead fit one fixed scale on the deployed model plus all three retrains and reuse it for every comparison. The fixed-scale analysis preserves the same ordering of the reported gap-closure values. The largest preregistered budget closes between \Res{postb.x16.gvisitedfixed.lo} and \Res{postb.x16.gvisitedfixed.hi} of the gap. Retained-data-only training at 66,000 updates closes between \Res{postb.ladder66k.gvisitedfixed.lo} and \Res{postb.ladder66k.gvisitedfixed.hi}. The added $8\times$ level closes between \Res{postb.x8.gvisitedfixed.lo} and \Res{postb.x8.gvisitedfixed.hi}. Individual values shift between the two scalings. The retained-data-only value, for example, moves from \Res{postb.ladder66k.gvisited.med} to \Res{postb.ladder66k.gvisitedfixed.med}. The paper therefore reports continuous gap-closure values and draws no conclusion from thresholds.

\noindent\textit{Metric sanity checks.}
The follow-up export first reproduces every reported value of the preregistered sweep. A model compared with itself gives distance zero. Held-out retrains score between 0.93 and 1.15 NRE on actions and between 0.95 and 1.03 on rollout states, consistent with the intended NRE normalization. Recomputed no-op values are 2.4039 action NRE and 5.0452 rollout-state NRE, matching the reported 2.40 and 5.05. These checks use the same evaluation records as the follow-up diagnostics.

\subsection{Behavioral-metric calibration}
\label{app:construct}

Near-no-op behavioral distances are meaningful only if the measurements are capable of responding when a policy actually changes. We therefore inject a known policy perturbation and run the same action and environment measurements. This is metric calibration, not another unlearning method. At least one behavioral metric detects the known change in every evaluated combination, while the failures of individual metrics are carried forward as qualifications in the main audit.

The trajectory deletion baseline remains close to the no-op reference under
both action distance and rollout-state distance. One possible explanation is
that the policy changes little. Another is that the metrics are unable to
detect meaningful policy changes. We evaluate the second possibility by
perturbing the deployed policy by a known amount and applying the same
behavioral measurements.

\noindent\textit{Perturbation.}
For every policy parameter tensor \(W\), we apply
\[
W'
=
W+\eta\,\mathrm{std}(W)\epsilon,
\qquad
\epsilon\sim\mathcal N(0,1).
\]
The same scalar $\eta$ is used for every tensor. The value networks, target
networks, and policy training state remain unchanged. Setting $\eta=0$
reproduces the stored outputs of the deployed checkpoints exactly, with
$\max|\Delta|=0$ across all seven combinations.

\noindent\textit{Calibration.}
We choose the perturbation magnitude in two stages. The first stage evaluates
candidate values of $\eta$ on a third set of retained states used only for
calibration. These states are disjoint from the samples used for action
distance and from the environment rollouts. For each combination, we select
the value whose calibration NRE is closest to
$1$-$3\times$. A rule fixed before inspecting the validation metrics adds a
point at $10\times$ calibration NRE when the first selection does not reach
that level. This additional point is used once for HalfCheetah/TD3+BC.

The second stage evaluates the selected magnitude using three independent
noise draws. Each perturbed policy is passed through the same action and
environment rollout evaluation used for the unlearning methods. The two
behavioral metrics are computed only after the perturbation magnitude has
been selected. The target range of $1$ to $3\times$ NRE makes the injected change large enough to test sensitivity without deliberately choosing an extreme policy failure. We call a metric resolved for a task and algorithm combination when at least two of the three perturbation draws have 95\% confidence intervals that exclude the no-op value.

\begin{table*}[!htbp]
\caption{Sensitivity of action distance \(C\) to a calibrated policy
perturbation. The column $\eta$ gives the selected perturbation magnitude.
The range contains results from three independent noise draws. A draw is
resolved when its 95\% confidence interval excludes the no-op value. The final
column reports how many of the three draws are resolved.}
\label{tab:supp-construct-c}
\centering
\begin{tabular}{llcccc}
\toprule
Task & Algo & $\eta$ & No-op $C$ & Perturbed $C$ range & Resolved /3 \\
\midrule
HalfCheetah & CQL & \Res{incompat.construct.hc.cql.alpha} & \Res{incompat.construct.hc.cql.noop.c} & \Res{incompat.construct.hc.cql.c.lo}-\Res{incompat.construct.hc.cql.c.hi} & \Res{incompat.construct.hc.cql.cresolve}/3 \\
HalfCheetah & IQL & \Res{incompat.construct.hc.iql.alpha} & \Res{incompat.construct.hc.iql.noop.c} & \Res{incompat.construct.hc.iql.c.lo}-\Res{incompat.construct.hc.iql.c.hi} & \Res{incompat.construct.hc.iql.cresolve}/3 \\
HalfCheetah & TD3+BC & \Res{incompat.construct.hc.td3bc.alpha} & \Res{incompat.construct.hc.td3bc.noop.c} & \Res{incompat.construct.hc.td3bc.c.lo}-\Res{incompat.construct.hc.td3bc.c.hi} & \Res{incompat.construct.hc.td3bc.cresolve}/3 \\
HalfCheetah & TD3+BC (ceil.) & \Res{incompat.construct.hc.td3bc.ceil.alpha} & \Res{incompat.construct.hc.td3bc.noop.c} & \Res{incompat.construct.hc.td3bc.ceil.c.lo}-\Res{incompat.construct.hc.td3bc.ceil.c.hi} & \Res{incompat.construct.hc.td3bc.ceil.cresolve}/3 \\
Hopper & CQL & \Res{incompat.construct.hopper.cql.alpha} & \Res{incompat.construct.hopper.cql.noop.c} & \Res{incompat.construct.hopper.cql.c.lo}-\Res{incompat.construct.hopper.cql.c.hi} & \Res{incompat.construct.hopper.cql.cresolve}/3 \\
Hopper & IQL & \Res{incompat.construct.hopper.iql.alpha} & \Res{incompat.construct.hopper.iql.noop.c} & \Res{incompat.construct.hopper.iql.c.lo}-\Res{incompat.construct.hopper.iql.c.hi} & \Res{incompat.construct.hopper.iql.cresolve}/3 \\
Hopper & TD3+BC & \Res{incompat.construct.hopper.td3bc.alpha} & \Res{incompat.construct.hopper.td3bc.noop.c} & \Res{incompat.construct.hopper.td3bc.c.lo}-\Res{incompat.construct.hopper.td3bc.c.hi} & \Res{incompat.construct.hopper.td3bc.cresolve}/3 \\
Pen & IQL & \Res{incompat.construct.pen.iql.alpha} & \Res{incompat.construct.pen.iql.noop.c} & \Res{incompat.construct.pen.iql.c.lo}-\Res{incompat.construct.pen.iql.c.hi} & \Res{incompat.construct.pen.iql.cresolve}/3 \\
\bottomrule
\end{tabular}
\end{table*}

\begin{table*}[!htbp]
\caption{Sensitivity of rollout-state distance \(E\) to the same calibrated
policy perturbations used in Table~\ref{tab:supp-construct-c}. The two tables
show whether action and environment behavior detect a known change to the
policy.}
\label{tab:supp-construct-e}
\centering
\begin{tabular}{llcccc}
\toprule
Task & Algo & $\eta$ & No-op $E$ & Perturbed $E$ range & Resolved /3 \\
\midrule
HalfCheetah & CQL & \Res{incompat.construct.hc.cql.alpha} & \Res{incompat.construct.hc.cql.noop.e} & \Res{incompat.construct.hc.cql.e.lo}-\Res{incompat.construct.hc.cql.e.hi} & \Res{incompat.construct.hc.cql.eresolve}/3 \\
HalfCheetah & IQL & \Res{incompat.construct.hc.iql.alpha} & \Res{incompat.construct.hc.iql.noop.e} & \Res{incompat.construct.hc.iql.e.lo}-\Res{incompat.construct.hc.iql.e.hi} & \Res{incompat.construct.hc.iql.eresolve}/3 \\
HalfCheetah & TD3+BC & \Res{incompat.construct.hc.td3bc.alpha} & \Res{incompat.construct.hc.td3bc.noop.e} & \Res{incompat.construct.hc.td3bc.e.lo}-\Res{incompat.construct.hc.td3bc.e.hi} & \Res{incompat.construct.hc.td3bc.eresolve}/3 \\
HalfCheetah & TD3+BC (ceil.) & \Res{incompat.construct.hc.td3bc.ceil.alpha} & \Res{incompat.construct.hc.td3bc.noop.e} & \Res{incompat.construct.hc.td3bc.ceil.e.lo}-\Res{incompat.construct.hc.td3bc.ceil.e.hi} & \Res{incompat.construct.hc.td3bc.ceil.eresolve}/3 \\
Hopper & CQL & \Res{incompat.construct.hopper.cql.alpha} & \Res{incompat.construct.hopper.cql.noop.e} & \Res{incompat.construct.hopper.cql.e.lo}-\Res{incompat.construct.hopper.cql.e.hi} & \Res{incompat.construct.hopper.cql.eresolve}/3 \\
Hopper & IQL & \Res{incompat.construct.hopper.iql.alpha} & \Res{incompat.construct.hopper.iql.noop.e} & \Res{incompat.construct.hopper.iql.e.lo}-\Res{incompat.construct.hopper.iql.e.hi} & \Res{incompat.construct.hopper.iql.eresolve}/3 \\
Hopper & TD3+BC & \Res{incompat.construct.hopper.td3bc.alpha} & \Res{incompat.construct.hopper.td3bc.noop.e} & \Res{incompat.construct.hopper.td3bc.e.lo}-\Res{incompat.construct.hopper.td3bc.e.hi} & \Res{incompat.construct.hopper.td3bc.eresolve}/3 \\
Pen & IQL & \Res{incompat.construct.pen.iql.alpha} & \Res{incompat.construct.pen.iql.noop.e} & \Res{incompat.construct.pen.iql.e.lo}-\Res{incompat.construct.pen.iql.e.hi} & \Res{incompat.construct.pen.iql.eresolve}/3 \\
\bottomrule
\end{tabular}
\end{table*}

A metric resolves a combination when at least two of its three noise draws
exclude the no-op value at 95\% confidence. Action distance resolves
\Res{incompat.construct.nresolve.c} of
\Res{incompat.construct.ncells} combinations. Rollout-state distance resolves
\Res{incompat.construct.nresolve.e} of
\Res{incompat.construct.ncells} combinations (Tables~\ref{tab:supp-construct-c} and~\ref{tab:supp-construct-e}).

The failures occur in different combinations. Rollout-state distance resolves
Hopper/IQL while action distance does not. Action distance resolves
HalfCheetah/CQL while rollout-state distance does not. At least one metric
therefore detects the calibrated policy change in every evaluated combination,
although neither metric is reliable on its own.

For HalfCheetah/CQL, two of the three rollout-state estimates are no greater
than the no-op value. This is the only evaluated combination in which that
metric does not respond detectably to the known policy perturbation. Any
interpretation of HalfCheetah/CQL rollout-state distance in
Section~\ref{sec:hierarchy} or Table~\ref{tab:supp-closedloop} must therefore
rely on the accompanying action measurement.

A stricter sensitivity analysis also requires the perturbed result to clear
the confidence interval of the no-op model. Under this criterion, action
distance resolves
\Res{final.construct.strict.cresolve} of
\Res{incompat.construct.ncells} combinations, all involving HalfCheetah.
Rollout-state distance resolves
\Res{final.construct.strict.eresolve} combinations. At least one metric
continues to resolve all
\Res{final.construct.strict.either} evaluated combinations. The criterion
specified before the analysis remains the primary one.

\subsection{Reward-relabeling diagnostic}
\label{app:regimeb}

The diagnostic replaces the rewards of each forget-set episode with a ramp that rises linearly from the episode's minimum to its maximum reward, leaves states and actions unchanged, and then trains the agent in the ordinary way on the retained data together with the relabeled forget set. Its strength parameter sets the length of this training. Because the policy update still uses the forget-set actions, the diagnostic illustrates the separation between value estimates and policy behavior rather than testing a deletion method. The main text uses it because it spans a clear range of \emph{achieved} $\Delta_F$. Table~\ref{tab:supp-relabel-corr} reports both the five strength means and the descriptive 15-checkpoint rank correlation. The latter reuses the same three seed identities across strengths and is therefore not treated as 15 independent replications. In all four cells the policy moves in the retraining direction as achieved suppression rises, but the change is small.

\begin{table*}[!t]
\caption{Reward-relabeling diagnostic. Negative $\rho$ means that stronger achieved suppression accompanies smaller policy distance to retraining. Policy ratios compare the lowest and highest achieved suppression as fractions of the no-op distance. The final column gives the maximum raw value-estimate distance on retained-data samples.}
\label{tab:supp-relabel-corr}
\centering
\begin{tabular}{llcccc}
\toprule
Task & Algorithm & $\rho$ (15 checkpoints) & $\rho$ (5 means) & Policy ratio, low $\to$ high & Max value/no-op \\
\midrule
HalfCheetah & IQL & \Res{satmlrev.p2.hc.iql.rho15} & \Res{satmlrev.p2.hc.iql.rho5} & \Res{satmlrev.p2.hc.iql.actorlo}$\to$\Res{satmlrev.p2.hc.iql.actorhi} & \Res{satmlrev.p2.hc.iql.criticmax} \\
HalfCheetah & TD3+BC & \Res{satmlrev.p2.hc.td.rho15} & \Res{satmlrev.p2.hc.td.rho5} & \Res{satmlrev.p2.hc.td.actorlo}$\to$\Res{satmlrev.p2.hc.td.actorhi} & \Res{satmlrev.p2.hc.td.criticmax} \\
Hopper & IQL & \Res{satmlrev.p2.hop.iql.rho15} & \Res{satmlrev.p2.hop.iql.rho5} & \Res{satmlrev.p2.hop.iql.actorlo}$\to$\Res{satmlrev.p2.hop.iql.actorhi} & \Res{satmlrev.p2.hop.iql.criticmax} \\
Hopper & TD3+BC & \Res{satmlrev.p2.hop.td.rho15} & \Res{satmlrev.p2.hop.td.rho5} & \Res{satmlrev.p2.hop.td.actorlo}$\to$\Res{satmlrev.p2.hop.td.actorhi} & \Res{satmlrev.p2.hop.td.criticmax} \\
\bottomrule
\end{tabular}
\end{table*}

The main diagnostic covers a finite suppression range. A one-seed extension asks whether the small policy movement becomes large when reward relabeling is pushed well beyond that range. Suppression increases further, while the action distance changes only slightly toward retraining. Because this is one task, one algorithm, and one seed, it is supporting evidence rather than a general result.

We extend the reward relabeling experiment for Hopper/IQL using one seed. The
largest probe uses
\Res{incompat.regimeb.probe.strengthmult}$\times$ the baseline default
strength, which is four times the maximum of the original sweep. It requires
approximately 69 minutes on one L4 GPU.

The action NRE values at the default strength, the published maximum, and the
extended probe are
\Res{incompat.regimeb.probe.actionnre_x1},
\Res{incompat.regimeb.probe.actionnre_x4}, and
\Res{incompat.regimeb.probe.actionnre}. They remain within the observed noise
level and move slightly toward retraining. Suppression continues to increase,
reaching \Res{incompat.regimeb.probe.deltaf} at the extended probe.

This experiment covers one mechanism, one pairing of task and algorithm, and
one seed. It does not characterize every mechanism or exclude behavioral
changes at still larger strengths. Within the tested extension, greater suppression produces only a small additional movement of the actions toward retraining.

\subsection{Audit of the baseline's strength parameter}
\label{app:alphaaudit}

The released baseline exposes a strength parameter, but a parameter name does not guarantee that the measured suppression actually changes. We audit the parameter before using any sweep as evidence about stronger or weaker suppression. The result explains why the main paper relies on achieved $\Delta_F$ rather than treating the nominal parameter value as the intervention itself.

In the released implementation, the strength parameter does not change the
recorded IQL Q values. Across every tested strength, task, seed, and
forget fraction, the maximum absolute change in the IQL values on the forget
set is exactly zero. The policy outputs do change across the same sweep (Fig.~\ref{fig:supp-strength}).

The CQL and TD3+BC Q values respond to the parameter. Their absolute
changes on the forget set range from
\Res{incompat.alphaknob.dqforget.lo} to
\Res{incompat.alphaknob.dqforget.hi}. Their achieved value reduction on the
forget set nevertheless changes little over the released sweep (Fig.~\ref{fig:supp-selectivity}). Among the
tested mechanisms, only reward relabeling produces a monotonic increase in
achieved suppression as its strength parameter increases.

This implementation detail explains why the released IQL strength sweep
cannot be interpreted as a controlled increase in value suppression. The
main comparisons in Section~\ref{sec:results} use the baseline default
checkpoint and do not depend on such an interpretation.

\section{Secondary analyses of the exact setting}

These analyses answer secondary questions about the exact linear setting. They test how deletion composes across requests, how sharding interacts with the unit being deleted, and what the deletion identity says about which source groups produce larger parameter movement. They do not extend the main deep-RL claim, and they are not privacy certificates.

The following experiments examine numerical exactness, sequential requests,
sharding, and source diagnostics. They are supplementary to the main
necessity and sufficiency results.

In this section, displacement refers to
$\|w_r-w\|$ from Proposition~\ref{prop:identity}. It is not a privacy
certificate or a formal guarantee of deletion. A census is the finite set of
deletion groups tested in the experiment. The candidate pool is the set of
trajectories from which those groups are formed.

Across the seven D4RL datasets, the numerical difference between subtraction
and rescanning ranges from \Res{rq1.hcrandom.exacterr} to
\Res{rq1.maxexacterr}. Recomputing feature normalization after deletion
changes values by an amount between \Res{rq1.naiverefit.lo} and \Res{rq1.naiverefit.hi}\%.
Normalization is therefore estimated from a separate reserve and held fixed.

We classify a candidate as consequential when
\[
\frac{\|w_r-w\|}{\|w\|}>\DisplacementThreshold.
\]
This is a reporting threshold rather than a theoretical boundary. Across the
tested deletion groups, the displacement diagnostic and retraining by
rescanning have correlation \Res{cons.rescan.corrmin}. Their agreement follows
from the exact identity, so the more informative numerical check is the
maximum error of \Res{cons.rescan.maxerr}.

\subsection{Sequential deletion requests}

A practical deletion system may receive requests one after another. This check asks whether applying the exact sufficient-statistic deletion sequentially agrees with processing the same requests together, and whether the size of a later update can be predicted without recomputing the retained system. The solutions compose numerically, but the displacement diagnostic must be recomputed after earlier deletions.

The sufficient statistics are additive, so processing deletion requests
sequentially or as one batch produces solutions that differ by at most
\Res{seq.composeerr.max}. The displacement associated with a new request must
still be recomputed after earlier deletions because both \(g(F)\) and
\(\bar A_r^{-1}\) change.

Earlier deletions have little effect on the diagnostic for the dense datasets.
The effect is larger for Pen and Door, where the maximum stability ratios are
\Res{seq.pen.stabratio.max} and \Res{seq.door.stabratio.max} (Table~\ref{tab:supp-sequential}).

\begin{table}[t]
\caption{Effect of an earlier deletion on the displacement associated with a
later request. The stability columns compare the diagnostic before and after
an unrelated deletion. The final column compares the displacement of a joint
request with the sum of the displacements computed for its parts. Dense
datasets are relatively stable, while Pen and Door show greater sensitivity
to deletion order.}
\label{tab:supp-sequential}
\centering
\setlength{\tabcolsep}{6pt}
\begin{tabular}{lccc}
\toprule
Dataset & stability median & stability max & joint / independent \\
\midrule
HC-random & \Res{seq.hcrandom.stabratio.median} & \Res{seq.hcrandom.stabratio.max} & \Res{seq.hcrandom.jointratio.median} \\
HC-medium & \Res{seq.hcmedium.stabratio.median} & \Res{seq.hcmedium.stabratio.max} & \Res{seq.hcmedium.jointratio.median} \\
HC-expert & \Res{seq.hcexpert.stabratio.median} & \Res{seq.hcexpert.stabratio.max} & \Res{seq.hcexpert.jointratio.median} \\
Maze2D & \Res{seq.maze.stabratio.median} & \Res{seq.maze.stabratio.max} & \Res{seq.maze.jointratio.median} \\
Door & \Res{seq.door.stabratio.median} & \Res{seq.door.stabratio.max} & \Res{seq.door.jointratio.median} \\
Pen & \Res{seq.pen.stabratio.median} & \Res{seq.pen.stabratio.max} & \Res{seq.pen.jointratio.median} \\
\bottomrule
\end{tabular}
\end{table}

\subsection{Sharding and the unit of deletion}

Sharded retraining is efficient only when the shard boundary matches the unit requested for deletion. This subsection tests that connection directly. If trajectories from one source are spread across shards, retraining a single shard cannot remove the whole source. Keeping each source inside one shard reduces that mismatch, although the remaining value gap is task dependent.

When SISA shards are formed without regard to source
\citep{bourtoule2021machine}, retraining one shard removes only the part of a
requested source assigned to that shard. Assigning every trajectory from the
same source to one shard removes this mismatch between the deletion request
and the retrained data.

Source confinement reduces the relative value gap to
\Res{sharding.hc.confined} for the HalfCheetah quality mixture and
\Res{sharding.maze.confined} for Maze2D. The gap remains
\Res{sharding.adroit.confined} for the Adroit artificial source groups.
Balancing the remaining trajectories according to
\(\|A_{\rm traj}\|_F\) further reduces the gaps to
\Res{sharding.hc.confined_balanced} and
\Res{sharding.maze.confined_balanced} for HalfCheetah and Maze2D. On Adroit,
the gap instead increases to \Res{sharding.adroit.confined_balanced}.
Displacement balancing therefore does not improve sharding when the data have
low redundancy.

\subsection{What determines the size of the update}

The deletion identity contains two factors, so a source that looks unusual in isolation need not produce the largest model change. This analysis checks which quantities track true single-source displacement. The residual contribution agrees with the exact identity, while simple source distinctiveness does not consistently predict the update size.

For 20 artificial sources on each of five datasets, we compute the identity-based single-source displacement $\|\bar A_r^{-1}g(\{k\})\|$. Its correlation with the true parameter change produced by removing that source is at least \Res{frag.corr.ck.trueshift.min}. This agreement is expected from Proposition~\ref{prop:identity}. It is a check of the implementation, not an independently discovered correlation.

Source distinctiveness alone does not explain the size of the displacement.
The relationship is negative for the Adroit artificial source groups.
Table~\ref{tab:supp-fragility} shows that displacement depends on both the
residual contribution of the deleted data and the amplification produced by
the retained system.

\begin{table*}[t]
\caption{Relationship between source distinctiveness, parameter displacement,
and reconstruction. The displacement from retraining depends on both the
residual signal from the deleted source and the sensitivity of the retained
system. Distinctiveness therefore need not have a positive correlation with
displacement, as shown by the Adroit artificial source groups.}
\label{tab:supp-fragility}
\centering
\begin{tabular}{@{}lcp{1.45in}p{1.72in}@{}}
\toprule
Regime & $n$ & corr(displ., distinct.) & corr(recon., distinct.) \\
\midrule
Dense & \Res{frag.dense.n} & \Res{frag.dense.corr.ck.distinct} & \Res{frag.dense.corr.recon.distinct} \\
Intermediate & \Res{frag.mixed.n} & \Res{frag.mixed.corr.ck.distinct} & \Res{frag.mixed.corr.recon.distinct} \\
Adroit pseudo-source & \Res{frag.human.n} & \Res{frag.human.corr.ck.distinct} & \Res{frag.human.corr.recon.distinct} \\
\bottomrule
\end{tabular}
\end{table*}

\section{Boundary between the exact and deep settings}

The exact analysis freezes the representation, whereas the main empirical analysis retrains complete deep agents. The following scope checks examine that boundary. A frozen learned encoder can preserve useful control performance, but movement of a final linear head does not reliably predict end-to-end retained-data retraining.

\subsection{Frozen-representation check}

The first scope check asks whether freezing a learned encoder necessarily destroys control performance. A disjointly pretrained encoder retains much of the full-training return in most tested combinations, but that utility result does not make fixed-head repair equivalent to deletion for the complete deep agent.

This experiment measures policy return when the representation is frozen. It
does not test deletion equivalence. A random frozen encoder performs poorly.
An encoder pretrained on a pool disjoint from the later training data for the
head recovers between
\Res{frozen.pretr.retainlo} and \Res{frozen.pretr.retainhi}\%
of the return obtained by full training across six combinations. The main
exception is CQL on HalfCheetah, which reaches
\Res{frozen.cql.halfcheetah.pretrratio}\% (Table~\ref{tab:supp-frozen}).

The results show that a fixed representation can retain useful information
for control. They do not establish exact retraining for the complete IQL, CQL,
or TD3+BC training procedure.

\begin{table*}[t]
\caption{Normalized return with full training, a random frozen encoder, and
an encoder pretrained on a disjoint data pool. Entries report the mean and
95\% confidence interval over five seeds. The experiment measures the utility
of a frozen representation and does not verify deletion from an end-to-end
deep model.}
\label{tab:supp-frozen}
\centering
\begin{tabular}{@{}llccc@{}}
\toprule
Algorithm & Task & End-to-end & Frozen random & Frozen pretrained \\
\midrule
IQL & Hopper & \Res{frozen.iql.hopper.full.mean}$\pm$\Res{frozen.iql.hopper.full.ci} & \Res{frozen.iql.hopper.frozen.mean}$\pm$\Res{frozen.iql.hopper.frozen.ci} & \Res{frozen.iql.hopper.frozen_pretrained_disjoint.mean}$\pm$\Res{frozen.iql.hopper.frozen_pretrained_disjoint.ci} \\
IQL & HalfCheetah & \Res{frozen.iql.halfcheetah.full.mean}$\pm$\Res{frozen.iql.halfcheetah.full.ci} & \Res{frozen.iql.halfcheetah.frozen.mean}$\pm$\Res{frozen.iql.halfcheetah.frozen.ci} & \Res{frozen.iql.halfcheetah.frozen_pretrained_disjoint.mean}$\pm$\Res{frozen.iql.halfcheetah.frozen_pretrained_disjoint.ci} \\
CQL & Hopper & \Res{frozen.cql.hopper.full.mean}$\pm$\Res{frozen.cql.hopper.full.ci} & \Res{frozen.cql.hopper.frozen.mean}$\pm$\Res{frozen.cql.hopper.frozen.ci} & \Res{frozen.cql.hopper.frozen_pretrained_disjoint.mean}$\pm$\Res{frozen.cql.hopper.frozen_pretrained_disjoint.ci} \\
CQL & HalfCheetah & \Res{frozen.cql.halfcheetah.full.mean}$\pm$\Res{frozen.cql.halfcheetah.full.ci} & \Res{frozen.cql.halfcheetah.frozen.mean}$\pm$\Res{frozen.cql.halfcheetah.frozen.ci} & \Res{frozen.cql.halfcheetah.frozen_pretrained_disjoint.mean}$\pm$\Res{frozen.cql.halfcheetah.frozen_pretrained_disjoint.ci} \\
TD3+BC & Hopper & \Res{frozen.td3plusbc.hopper.full.mean}$\pm$\Res{frozen.td3plusbc.hopper.full.ci} & \Res{frozen.td3plusbc.hopper.frozen.mean}$\pm$\Res{frozen.td3plusbc.hopper.frozen.ci} & \Res{frozen.td3plusbc.hopper.frozen_pretrained_disjoint.mean}$\pm$\Res{frozen.td3plusbc.hopper.frozen_pretrained_disjoint.ci} \\
TD3+BC & HalfCheetah & \Res{frozen.td3plusbc.halfcheetah.full.mean}$\pm$\Res{frozen.td3plusbc.halfcheetah.full.ci} & \Res{frozen.td3plusbc.halfcheetah.frozen.mean}$\pm$\Res{frozen.td3plusbc.halfcheetah.frozen.ci} & \Res{frozen.td3plusbc.halfcheetah.frozen_pretrained_disjoint.mean}$\pm$\Res{frozen.td3plusbc.halfcheetah.frozen_pretrained_disjoint.ci} \\
\bottomrule
\end{tabular}
\end{table*}

An embedding norm attack based on EncoderMI \citep{liu2021encodermi} is also
applied to the frozen Hopper representations (Table~\ref{tab:supp-encodermi}). The confidence interval
contains chance performance for IQL, CQL, and TD3+BC. The chance-level intervals show that the tested embedding-norm statistic does not detect membership, but they do not establish that the representations contain no membership information.

\begin{table}[t]
\caption{EncoderMI embedding norm attack on frozen Hopper representations.
Every 95\% confidence interval contains the chance AUC of \ChanceAUC. The
residual AUC removes variation associated with the available trajectory
covariates.}
\label{tab:supp-encodermi}
\centering
\setlength{\tabcolsep}{6pt}
\begin{tabular}{lccc}
\toprule
Algorithm & AUC & 95\% interval & residual AUC \\
\midrule
IQL & \Res{encodermi.iql.auc} & [\Res{encodermi.iql.ci_lo}, \Res{encodermi.iql.ci_hi}] & \Res{encodermi.iql.resid_auc} \\
CQL & \Res{encodermi.cql.auc} & [\Res{encodermi.cql.ci_lo}, \Res{encodermi.cql.ci_hi}] & \Res{encodermi.cql.resid_auc} \\
TD3+BC & \Res{encodermi.td3plusbc.auc} & [\Res{encodermi.td3plusbc.ci_lo}, \Res{encodermi.td3plusbc.ci_hi}] & \Res{encodermi.td3plusbc.resid_auc} \\
\bottomrule
\end{tabular}
\end{table}

The displacement of the final layer does not reliably predict the displacement
produced by complete deep retraining across candidate Pen trajectory groups.
The correlations are
\Res{deep.certtransfer.corr.k6},
\Res{deep.certtransfer.corr.k12}, and
\Res{deep.certtransfer.corr.k20}
for 6, 12, and \Res{deep.certtransfer.n} sources. The exact diagnostic for a
fixed head therefore cannot replace retraining of the full deep model.

\section{Privacy diagnostics}
\label{app:privacy}

These experiments are deliberately separate from the main deletion-equivalence claim. They ask what information can still be inferred from a trained model or from a visible deletion update. The goal is to avoid a second conceptual shortcut. Matching retained-data retraining does not automatically imply privacy, and observing leakage does not by itself show that deletion equivalence failed.

We consider two threat models. A membership attack on the final model asks
whether a sample appears to have been used during training
\citep{shokri2017membership,carlini2022membership}. An attack on the visible
model update observes both the deployed and updated models. It also assumes
enough additional information to recover or estimate the matrix formed from
the retained data
\citep{salem2020updatesleak,chen2021jeopardizes,bertran2024reconstruction}.
For learned representations, the related threat model is studied by
\citet{liu2021encodermi}.

\subsection{Membership inference}

This subsection asks whether the tested model statistics reveal whether a trajectory or transition participated in training. The trajectory-level attack is the primary analysis. A transition-level experiment is reported separately because the two attacks use different deletion units and cannot be interpreted as the same test.

The primary attack operates at the trajectory level and uses 200 shadow
models. Its AUC is
\Res{priv.trajlira.pen.auc}
[\Res{priv.trajlira.pen.lo}, \Res{priv.trajlira.pen.hi}]
on Pen and
\Res{priv.trajlira.door.auc}
[\Res{priv.trajlira.door.lo}, \Res{priv.trajlira.door.hi}]
on Door. The corresponding AUC values are
\Res{priv.trajlira.halfcheetah.auc} for HalfCheetah and
\Res{priv.trajlira.hopper.auc} for Hopper. After regressing the attack
statistic on trajectory length and return, the Pen AUC becomes
\Res{priv.trajlira.pen.residauc} and the Door AUC becomes
\Res{priv.trajlira.door.residauc}.

A separate experiment measures membership at the transition level. Exact
deletion changes the Pen AUC from
\Res{priv.translevel.pen.deployed} to
\Res{priv.translevel.pen.exact}. The trajectory and transition experiments
operate at different granularities, so the transition result does not
establish the effect of deletion on the trajectory attack.

With fixed features, the norm of the gradient for one transition is a
rescaled TD residual. Standardizing each example against the same
out-of-training shadow models cancels the fixed feature norm. The gradient and
residual scores therefore produce identical rankings and AUC values in this
setting. They are not independent attacks.

\subsection{Reconstruction from a visible update}

Membership asks for a yes-or-no inference about training participation. Reconstruction asks a stronger question, namely what aggregate information about the deleted data an adversary can recover from both the deployed and updated weights. The calculation below recovers an aggregate TD-residual vector under strong knowledge assumptions, not every deleted record.

If the adversary knows the exact retained matrix, it can compute
\[
\hat g=\bar A_r(w_r-w)=g(F).
\]
This recovers the aggregate TD residual vector of the deleted data with cosine
similarity \Res{recon.whitebox.cosine}. Estimating \(\bar A_r\) from retained
samples produces cosine similarities between
\Res{recon.greybox.lo} and \Res{recon.greybox.hi}.

The white-box and estimated-matrix reconstructions recover an aggregate vector rather than every record in a deletion containing several transitions. In a separate construction with an
invertible feature map and a single deleted transition, the direction of the
state and action vector is recovered with cosine similarity
\Res{recon.invertible.sa.cosine}.

\subsection{Illustrative noise calibration}

The final privacy analysis is illustrative rather than a formal guarantee. It asks how the observed parameter displacement grows with deletion size and what value results if that empirical displacement is inserted into a standard Gaussian-mechanism calculation. Because the displacement is observed rather than a worst-case sensitivity bound, the resulting $\epsilon$ must not be read as a differential-privacy certificate.

At a fixed noise scale, the observed model change increases monotonically over
the tested deletion sizes (Table~\ref{tab:supp-mitigation}). Substituting this observed change into the standard
Gaussian mechanism formula gives an illustrative value of \(\epsilon\). It is
not a worst-case differential privacy guarantee. For Pen, deleting 20
trajectories at the largest tested noise standard deviation gives
\[
\epsilon
\approx
\Res{mitigation.penhuman.epsilon_at_sigma01_size20}.
\]
The 50-trajectory Pen setting removes the entire candidate pool and is
excluded.

\begin{table}[!t]
\caption{Observed parameter displacement
$\Delta_k=\|w-w_r\|$ as the number of deleted trajectories increases. The
displacement grows monotonically over the tested group sizes. The missing Pen
entry corresponds to deletion of the entire candidate pool and is excluded.}
\label{tab:supp-mitigation}
\centering
\setlength{\tabcolsep}{5pt}
\begin{tabular}{lcccc}
\toprule
Dataset & $k=1$ & $k=5$ & $k=20$ & $k=50$ \\
\midrule
HalfCheetah & \Res{mitigation.halfcheetah.delta_k.size1} & \Res{mitigation.halfcheetah.delta_k.size5} & \Res{mitigation.halfcheetah.delta_k.size20} & \Res{mitigation.halfcheetah.delta_k.size50} \\
Hopper & \Res{mitigation.hopper.delta_k.size1} & \Res{mitigation.hopper.delta_k.size5} & \Res{mitigation.hopper.delta_k.size20} & \Res{mitigation.hopper.delta_k.size50} \\
Maze2D & \Res{mitigation.maze2d.delta_k.size1} & \Res{mitigation.maze2d.delta_k.size5} & \Res{mitigation.maze2d.delta_k.size20} & \Res{mitigation.maze2d.delta_k.size50} \\
Pen & \Res{mitigation.pen_human.delta_k.size1} & \Res{mitigation.pen_human.delta_k.size5} & \Res{mitigation.pen_human.delta_k.size20} & - \\
\bottomrule
\end{tabular}
\end{table}

\end{document}